\pdfoutput=1
\documentclass[11pt]{article}

\usepackage[T1]{fontenc}
\usepackage[margin=1in]{geometry}
\usepackage{amsmath,amssymb,amsthm}
\usepackage{algorithm}
\usepackage{algorithmic}
\usepackage{array}
\usepackage{booktabs}
\usepackage{graphicx}
\usepackage{longtable}
\usepackage{microtype}
\usepackage{lmodern}
\usepackage{pdflscape}
\usepackage[section]{placeins}
\usepackage{tabularx}
\usepackage[numbers,sort]{natbib}
\usepackage[hyphens]{url}
\usepackage{xcolor}
\usepackage[hidelinks]{hyperref}

\hypersetup{
  pdftitle={QC PRISM Atlas: Budgeted Active Mapping of Dynamical Regimes and Transition Boundaries},
  pdfauthor={Harsh Milind Tirhekar and Chandrajit Bajaj},
  pdfsubject={Active learning for dynamical-regime maps with retained numerical evidence},
  pdfkeywords={active learning, dynamical systems, regime discovery, boundary localization, cross-regime interpolation, scientific machine learning}
}

\newtheorem{definition}{Definition}
\newtheorem{proposition}{Proposition}
\newtheorem{theorem}{Theorem}
\newtheorem{lemma}{Lemma}
\newtheorem{remark}{Remark}

\newcommand{\ThetaSpace}{\boldsymbol{\Theta}}
\newcommand{\Atlas}{\mathcal{A}}
\newcommand{\Labels}{\mathcal{L}}

\newcommand{\WitnessLedger}{\mathcal{W}}
\newcommand{\Measure}{\mu}
\newcommand{\Prob}{\mathbb{P}}
\newcommand{\E}{\mathbb{E}}
\newcommand{\R}{\mathbb{R}}

\newcommand{\qcprism}{QC PRISM}
\newcolumntype{Y}{>{\raggedright\arraybackslash}X}
\newcolumntype{L}[1]{>{\raggedright\arraybackslash}p{#1}}

\newcommand{\TotalCampaignFamilies}{15}
\newcommand{\TotalDeclaredConfigurations}{13,078}
\newcommand{\AtlasEvidenceConfigurations}{8,830}
\newcommand{\AuxiliaryConfigurations}{4,248}
\newcommand{\AcquisitionComponentAblationRuns}{630}
\newcommand{\AcquisitionComponentReferenceRuns}{640}
\newcommand{\AtlasTrainingRuns}{525}
\newcommand{\BrusselatorAtlasRuns}{120}
\newcommand{\BrusselatorReferenceRuns}{512}
\newcommand{\ContinuationRuns}{512}
\newcommand{\CrossSimulatorRuns}{720}
\newcommand{\HardwareSnapshotRuns}{1,080}
\newcommand{\LatentRuns}{1,152}
\newcommand{\MultistabilityRuns}{512}
\newcommand{\ObservationStressRuns}{540}
\newcommand{\QuantumRuns}{1,296}
\newcommand{\ReferenceRuns}{2,240}
\newcommand{\VerificationAblationRuns}{1,575}
\newcommand{\VerifierStabilityRuns}{1,024}
\newcommand{\TrainingDiscoveryMassRange}{0.861 to 0.864}

\newcommand{\AtlasGainHoldoutLocusCoverage}{0.065}
\newcommand{\AtlasGainHoldoutLocusInterval}{0.065 [0.026, 0.105]}
\newcommand{\AdaptiveRouterHoldoutLocusInterval}{0.032 [0.000, 0.076]}

\newcommand{\BestHoldoutSpatialCoverage}{0.166}

\newcommand{\SobolHoldoutLabelAgreement}{0.559}
\newcommand{\VerificationLowFraction}{1\%}
\newcommand{\VerificationHighFraction}{10\%}
\newcommand{\VerificationLowLabelRange}{0.568 to 0.617}
\newcommand{\VerificationHighLabelRange}{0.781 to 0.809}
\newcommand{\VerificationLowRuntimeRange}{8.0 to 9.1}
\newcommand{\VerificationHighRuntimeRange}{36.5 to 39.4}

\newcommand{\VerificationBestBoundaryRecall}{0.044}
\newcommand{\ExternalFixedSelectorRegret}{0.070}
\newcommand{\ExternalRidgeSelectorRegret}{0.110}

\newcommand{\FullAcquisitionSpatialLower}{0.024}
\newcommand{\FullAcquisitionLocusCoverage}{0.078}
\newcommand{\FullAcquisitionBoundaryPrecision}{0.067}
\newcommand{\UnresolvedAcquisitionSpatialLower}{0.106}
\newcommand{\UnresolvedAcquisitionLocusCoverage}{0.165}
\newcommand{\UnresolvedAcquisitionBoundaryPrecision}{0.033}
\newcommand{\BrusselatorVerifierHorizonAgreement}{0.685}
\newcommand{\FHNVerifierHorizonAgreement}{0.617}
\newcommand{\BrusselatorVerifierUnresolved}{0.422}

\newcommand{\LiveQPUBackend}{ibm\_fez}
\newcommand{\LiveQPUQubits}{3}
\newcommand{\LiveQPUShots}{1,024}
\newcommand{\LiveQPUSuccessProbability}{0.740}
\newcommand{\LiveQPUSuccessInterval}{[0.713, 0.766]}
\newcommand{\LiveQPUCircuitDepth}{138}
\newcommand{\LiveQPUTwoQubitGates}{37}

\newcommand{\IndependentEvidenceEvaluations}{14,016}
\newcommand{\IndependentResponseRows}{12,288}
\newcommand{\IndependentResponseCoordinates}{4,096}
\newcommand{\IndependentResponseReplicates}{3}
\newcommand{\IndependentResponseConsensusCoordinates}{3,662}
\newcommand{\IndependentResponseConsensusFraction}{0.894}

\newcommand{\IndependentResponseDistinctEdges}{517}
\newcommand{\IndependentResponseEvaluableEdges}{6,726}
\newcommand{\IndependentTransitionRuns}{864}
\newcommand{\IndependentBoundaryRuns}{864}
\newcommand{\IndependentBoundaryMaxReserve}{10\%}
\newcommand{\IndependentBoundaryBestLocusPolicy}{Atlas gain}

\newcommand{\IndependentBoundaryBestLocusInterval}{0.237 [0.167, 0.310]}
\newcommand{\IndependentBoundaryBestPrecisionPolicy}{Corroboration-aware transition atlas}

\newcommand{\IndependentBoundaryBestPrecisionInterval}{0.387 [0.226, 0.548]}

\newcommand{\BudgetedWitnessCountCurrent}{8.312}

\newcommand{\BudgetedUnresolvedCurrent}{75.031}

\newcommand{\HoldoutRejectionRange}{0.826 to 0.934}

\title{QC PRISM Atlas: Budgeted Active Mapping of Dynamical Regimes and
Transition Boundaries}

\author{%
\begin{minipage}[t]{0.46\textwidth}
\centering
Harsh Milind Tirhekar\\[3pt]
\small Department of Computer Science\\
\small College of Natural Sciences\\
\small The University of Texas at Austin\\
\small Austin, TX, USA\\
\small \href{mailto:harsh.tirhekar@utexas.edu}{harsh.tirhekar@utexas.edu}
\end{minipage}
\hfill
\begin{minipage}[t]{0.46\textwidth}
\centering
Chandrajit Bajaj\\[3pt]
\small Department of Computer Science\\
\small Oden Institute for Computational Engineering\\
\small and Sciences\\
\small The University of Texas at Austin\\
\small Austin, TX, USA\\
\small \href{mailto:bajaj@cs.utexas.edu}{bajaj@cs.utexas.edu}
\end{minipage}}

\date{}

\begin{document}
\maketitle

\begin{abstract}
Charting the phase map of a nonlinear dynamical system means finding its long-time behaviors across control parameters and locating the sharp boundaries between them.  Unlike our companion paper (\emph{QC PRISM Search}), which stops after one verified hit, mapping the full domain must certify broad interiors, narrow thin transitions, and bound unresolved regions.  Doing so under a tight compute budget is difficult when each black-box trajectory is seen only through partial or noisy sensors.  Short runs misclassify slow transients near bifurcations, longer confirmations are expensive, and splitting an adaptive grid separates opposite-regime points into different boxes.  Here we introduce \emph{QC PRISM Atlas} and the classical \emph{Budgeted Evidence Atlas} algorithm.  We prove that finding regime families, predicting interiors, and localizing boundaries are independent goals, so no single score can judge a map reliably.  Each step prices three actions per measured second: screening a new point, checking an uncertain one over longer horizons, or bisecting a boundary bracket.  An adaptive box tree maps interiors while a separate \emph{witness ledger} keeps confirmed opposite-regime pairs together across every split.  Once sampling stops, uniform holdout draws bound unresolved volume and prediction error on the frozen atlas.  Across eight nonlinear oscillators and a ten-policy comparison, interior-filling and boundary-tracking methods trade places across objectives.  Only our witness ledger keeps boundary brackets intact across splits.  Continued bisection then narrows transition bands, so separate smooth branches avoid artificial spikes near sharp jumps.
\end{abstract}

\section{Introduction}
\label{sec:introduction}

Nonlinear dynamical models in physics, neuroscience, chemistry, and engineering often stay smooth over wide parameter regions and then flip behavior abruptly across hidden thresholds.  Throughout our paper, a \emph{dynamical regime} is a region of parameter space where trajectories settle into the same qualitative long-time motion, such as stationary rest, periodic spiking, subharmonic locking, or deterministic chaos.  A \emph{transition boundary} (or bifurcation locus) is the sharp, lower-dimensional surface where a small parameter shift flips the system from one regime into another.  A \emph{parameterized phase map}, which we call a parameter-space \emph{atlas}, charts these behaviors across the entire control domain.  It records where each regime lives, brackets the transitions separating them, and flags where finite-time runs stay numerically undecided.

Mapping a full control domain solves a broader problem than finding one rare example.  In our companion study \emph{\qcprism{} Search}~\citep{tirhekar2026qcphastsearch},\footnote{\qcprism{} stands for \emph{Quantum-Classical Parameter-space Rare-regime Identification, Search, and Mapping}; \emph{\qcprism{} Search} (arXiv:2607.21995) supersedes the earlier version-1 title \emph{QC-PHAST Search}.} we studied \emph{first-hit rare-regime search} inside a finite candidate library.  There, blind pilot checks route problems across classical surrogates, space-filling designs, and quantum amplitude amplification to confirm a single target setting in as few queries as possible.  Stopping after that first verified hit leaves the surrounding domain uncharted.  It cannot tell engineers how wide a safe operating region is, show scientists where thin instability margins lie, or supply the sharp boundaries needed to stop surrogates from smearing incompatible waveforms across a jump.  Here we tackle that domain-level mapping problem under a strict budget when the simulator exposes only finite trajectories.

\paragraph{Primal state space, dual parameter space, and forward operators.}
Clear phase-map discovery begins by separating evolving physical states from the control parameters that shape their equations.  Consider a simple linear plane $a_1x_1+a_2x_2+a_3x_3=a_4$: the coordinates $x=(x_1,x_2,x_3)$ move inside \emph{primal space}, whereas the coefficients $a=(a_1,a_2,a_3,a_4)$ sit in \emph{dual space} and set the plane's geometry.  A nonlinear simulator splits the world the same way.  Its \emph{primal state space} holds the time-varying physical coordinates $z(t)\in\R^{d_z}$, paired with kinematic rates $(z(t),\dot z(t))$ (and $\ddot z(t)$ in second-order mechanics).  Its \emph{dual parameter space} $\ThetaSpace\subset\R^{d_\theta}$ holds external controls $\theta$ that remain constant during a run and reshape the vector field.  Keeping state dimension $d_z$ separate from parameter dimension $d_\theta$ also keeps model classes clean.  Our benchmarks are deterministic \emph{ordinary differential equations} (ODEs), which involve time derivatives alone.  Adding spatial diffusion such as $D_v\nabla^2 v$ turns an ODE into a \emph{partial differential equation} (PDE)~\citep{murray2002mathematical}; adding random temporal forcing yields a \emph{stochastic differential equation} (SDE); combining both produces a \emph{stochastic PDE} (SPDE).

\begin{figure*}[tp]
\centering
\includegraphics[width=\textwidth]{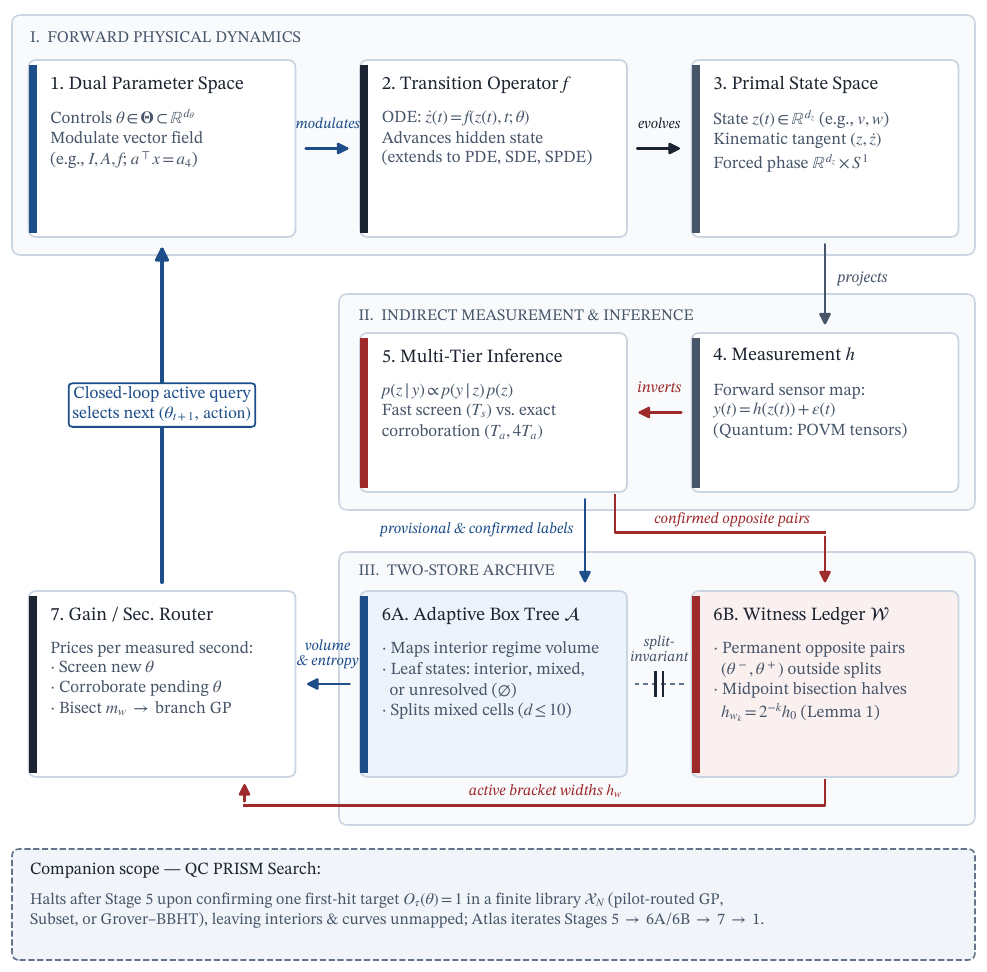}
\caption{\textbf{Connected mechanism interactome linking dual parameter controls, primal dynamics, indirect measurement, and our two-store active mapping loop \citep{stuart2010inverse,chaudhuri2021mfegra,tirhekar2026qcphastsearch}.}  \textbf{Zone~I (forward physical dynamics, Stages~1--3):} dual controls $\theta\in\ThetaSpace$ modulate the transition operator $\dot z=f(z,t;\theta)$ in primal state space $z(t)\in\R^{d_z}$ (tangent $(z,\dot z)$; forced phase $\R^{d_z}\times S^1$).  \textbf{Zone~II (indirect measurement and inference, Stages~4--5):} the sensor map $y=h(z)+\varepsilon$ yields indirect readings inverted by Bayesian and multi-horizon corroboration checks.  \textbf{Zone~III and active controller (Stages~6A--7):} \emph{\qcprism{} Atlas} couples an adaptive box tree $\Atlas$ to a split-invariant witness ledger $\WitnessLedger$ ($h_{w_k}=2^{-k}h_0$), feeding volume, entropy, and active bracket widths to a measured gain-per-second router that closes the left-hand query loop.  \textbf{Companion scope (bottom strip):} first-hit \emph{\qcprism{} Search} exits after Stage~5 upon confirming one target in $\mathcal{X}_N$, leaving global interiors and transition curves unmapped.}
\label{fig:primal-dual-interactome}
\end{figure*}

Figure~\ref{fig:primal-dual-interactome} links these spaces and operators inside one closed active-mapping loop.  In Zone~I (Stages~1 to~3), dual controls $\theta\in\ThetaSpace$ modulate a \emph{dynamical transition operator} $\dot z(t)=f(z(t),t;\theta)$ that evolves the hidden primal state $z(t)$ forward in time.  In Zone~II (Stages~4 and~5), a \emph{forward measurement operator} $y(t)=h(z(t))+\varepsilon(t)$ projects that trajectory onto partial or noisy sensor readings, much like a camera recording pixel brightness rather than an object's internal state.  Recovering hidden states or regime labels from indirect readings $y$ is therefore an inverse problem framed by Bayes' rule~\citep{stuart2010inverse},
\begin{equation}
  \label{eq:intro-bayes}
  p(z\mid y)=\frac{p(y\mid z)\,p(z)}{p(y)},
\end{equation}
which combines prior state belief $p(z)$ with sensor likelihood $p(y\mid z)$, normalized by marginal evidence $p(y)$, ahead of multi-horizon corroboration (Stage~5).  Classical sensors $h(z)$ return scalar or vector channels, whereas quantum experiments admit multi-basis Pauli tensor measurements that read out non-commuting spin and correlation observables~\citep{huang2020predicting}.  Whereas our companion first-hit workflow \emph{\qcprism{} Search} halts after Stage~5 once a single target is verified in a finite library (dashed footer strip), \emph{\qcprism{} Atlas} routes verified evidence into the two-store archive of Zone~III: an adaptive box tree $\Atlas$ charts regime interiors (Stage~6A), while a separate permanent witness ledger $\WitnessLedger$ preserves opposite-regime brackets across box splits (Stage~6B).  A gain-per-second router (Stage~7) closes the left-hand active loop by choosing the next dual parameter $\theta_{t+1}$ and action.

\paragraph{Motivating example: the driven FitzHugh-Nagumo neuron.}
To make phase-map discovery concrete before introducing our algorithm, consider a periodically forced neuronal membrane.  \citet{hodgkin1952quantitative} modeled nerve action potentials through four coupled ODEs tracking membrane voltage alongside three sodium and potassium ion-channel gates.  To expose the geometric heart of excitability without four-dimensional channel kinetics, \citet{fitzhugh1961} and \citet{nagumo1962} reduced that physiology to a canonical two-variable fast-slow oscillator.  We use this driven neuron as our opening visual example, and then test seven additional mechanical, chemical, and convective systems in Section~\ref{sec:benchmarks}.  In its polynomial form~\citep{cebrianlacasa2024sixdecades,hellen2025drivenfhn}, fast membrane voltage $v(t)$ and slow recovery current $w(t)$ obey
\begin{align}
  \label{eq:intro-fhn-v}
  \dot v &= (1-v)v(v-a)-w+I+A\cos(2\pi f t),\\
  \label{eq:intro-fhn-w}
  \dot w &= \epsilon(v-bw).
\end{align}
Here $z=(v,w)\in\R^2$ is the primal state, $(v,w,\dot v,\dot w)$ is its four-coordinate kinematic tangent vector, and adjoining the drive phase $2\pi f t \bmod 2\pi$ lifts forced orbits into the three-dimensional extended phase space $\R^2\times S^1$.  The six constants $(a,b,\epsilon,I,A,f)$ are dual controls: excitation threshold $a=0.25$, recovery coupling $b=1$, timescale ratio $\epsilon=0.01$, baseline current $I=0.1$, forcing amplitude $A\in[0,0.05]$, and forcing frequency $f\in[0.005,0.05]$ (written $\nu$ in Appendix~\ref{app:systems}).  An affine rescaling connects Eqs.~\eqref{eq:intro-fhn-v}--\eqref{eq:intro-fhn-w} to the standard cubic FitzHugh form $\dot v=v-v^3/3-w+I$ used for waveform interpolation in Subsection~\ref{sec:boundary-interpolation}.

\begin{figure*}[tp]
\centering
\includegraphics[width=\textwidth]{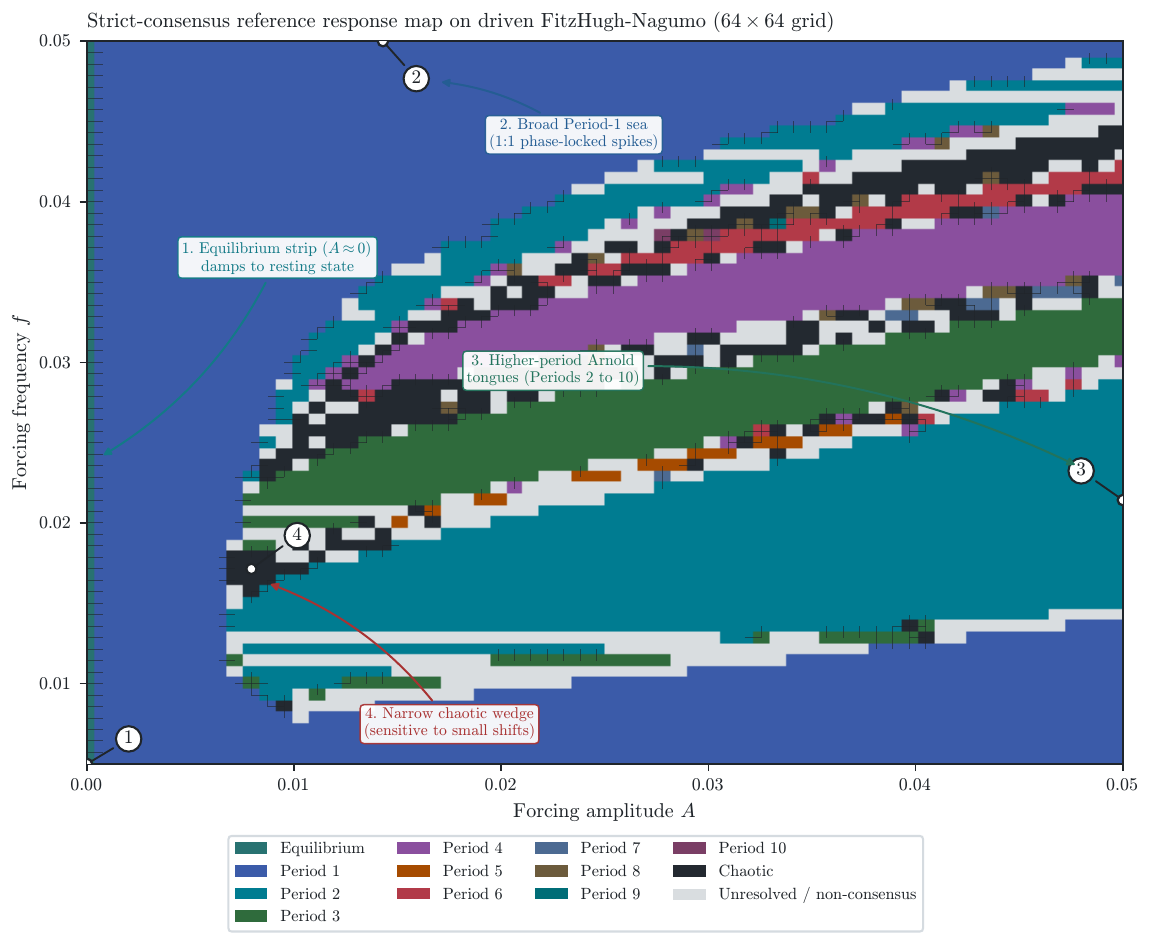}
\caption{\textbf{Sweeping drive amplitude $A$ and frequency $f$ divides the driven FitzHugh-Nagumo neuron (Eqs.~\eqref{eq:intro-fhn-v}--\eqref{eq:intro-fhn-w}) into twelve qualitative regimes \citep{hodgkin1952quantitative,fitzhugh1961,cebrianlacasa2024sixdecades,hellen2025drivenfhn}.}  Each pixel on this $64\times 64$ grid runs three starts perturbed by $10^{-6}$ (\IndependentResponseRows{} runs total).  Our verifier (Subsection~\ref{sec:evidence-rules}) colors a pixel only under unanimous agreement (\IndependentResponseConsensusCoordinates{}/\IndependentResponseCoordinates{}, or \IndependentResponseConsensusFraction{}): resting edge (teal, $A=0$), Period~1 (blue), Period~2 to~10 Arnold tongues~\citep{arnold1965small} (diagonal colored wedges; intermediate tongues detailed in Figure~\ref{fig:driven-fhn-phase-gallery-middle}), verified chaos~\citep{lyapunov1892general,benettin1980lyapunov} (black pockets), and unresolved slow borders (light gray, $10.6\%$).  Thin dark segments ($7.69\%$ of evaluable edges) mark transitions; direct regime callouts and circled pins~1 to~4 locate the four orbits in Figure~\ref{fig:linked-responses}.}
\label{fig:linked-atlas}
\end{figure*}

\begin{figure}[p]
\centering
\includegraphics[width=\textwidth]{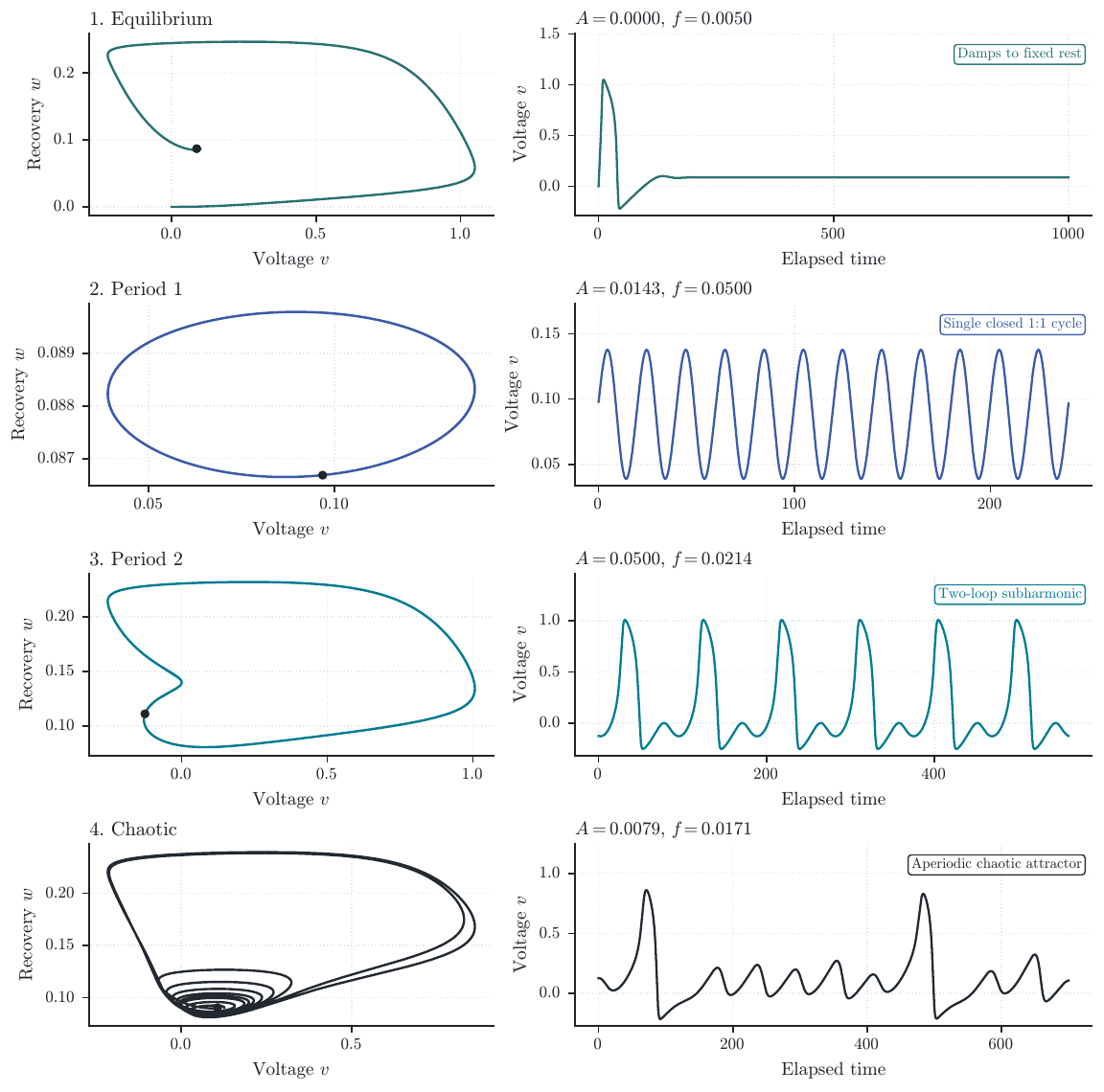}
\caption{\textbf{Four trajectories from Figure~\ref{fig:linked-atlas} link primal state orbits $(v,w)$ to dual parameters $(A,f)$ \citep{fitzhugh1961,nagumo1962,cebrianlacasa2024sixdecades,hellen2025drivenfhn}.}  Rows~1 to~4 match pins~1 to~4 in Figure~\ref{fig:linked-atlas}, plotting $(v,w)$ state-plane portraits (left) and final twelve-cycle voltage traces $v(t)$ (right; schedules in Appendix~\ref{app:systems}, Table~\ref{tab:numerical-schedules}).  \textbf{Row~1 (Equilibrium, $A=0, f=0.0050$):} one excursion decays flat to rest.  \textbf{Row~2 (Period~1, $A=0.0143, f=0.0500$):} steady wave repeating every cycle ($q=1$).  \textbf{Row~3 (Period~2, $A=0.0500, f=0.0214$):} full spike alternating with a small ripple ($q=2$).  \textbf{Row~4 (Chaotic, $A=0.0079, f=0.0171$):} aperiodic folded spikes with positive Lyapunov divergence ($\widehat\lambda_{\max}\approx 5.4\times 10^{-3}$ to $6.3\times 10^{-3}$)~\citep{lyapunov1892general,benettin1980lyapunov}.}
\label{fig:linked-responses}
\end{figure}

Equations~\eqref{eq:intro-fhn-v}--\eqref{eq:intro-fhn-w} fit on two lines, yet inspecting them by eye reveals neither how many qualitative regimes appear across $\ThetaSpace=[0,0.05]\times[0.005,0.05]$ nor where sharp transitions sit.  At every $(A,f)$ pixel on the $64\times 64$ grid in Figure~\ref{fig:linked-atlas}, we integrate Eqs.~\eqref{eq:intro-fhn-v}--\eqref{eq:intro-fhn-w} from three initial states perturbed by $10^{-6}$.  Each long-time trajectory is classified using stroboscopic return maps (snapshots once per drive cycle $1/f$), finite-time maximal Lyapunov exponents~\citep{lyapunov1892general,benettin1980lyapunov} (measuring exponential orbit separation), and the $0\text{--}1$ chaos test~\citep{gottwald2009implementation,gottwald2016review}.  Four numbered markers on Figure~\ref{fig:linked-atlas} link directly to the orbits and waveforms in Figure~\ref{fig:linked-responses}:
\begin{itemize}
\item \textbf{Equilibrium (thin teal left edge at $A=0$, marker~1):} without external drive, membrane excursions damp flat to stationary rest $(\dot v,\dot w)=(0,0)$ (Figure~\ref{fig:linked-responses}, Row~1).
\item \textbf{Period~1 (broad blue background, marker~2):} periodic forcing entrains the membrane into a closed rhythm repeating once every drive cycle $1/f$ (Row~2).
\item \textbf{Period~2 to Period~10 (diagonal colored wedges, marker~3):} inside wedge-shaped \emph{Arnold tongues}~\citep{arnold1965small} (frequency-locking zones tied to rational drive-to-natural frequency ratios), the neuron repeats once every $q\in\{2,\ldots,10\}$ forcing cycles.  In Row~3 ($q=2$), one full spike alternates with one subthreshold ripple every two cycles.
\item \textbf{Chaotic (narrow black pockets between tongues, marker~4):} where locking wedges overlap in $\R^2\times S^1$, spikes arrive aperiodically across a folded chaotic band (Row~4).  Cross-checks at marker~4 ($A=0.00794, f=0.01714$) across explicit eighth- and fifth-order Runge-Kutta solvers (\textrm{DOP853}, \textrm{RK45}) and an implicit stiff solver (\textrm{Radau}) all confirm positive Lyapunov divergence ($\widehat\lambda_{\max}\in[5.37\times 10^{-3},6.28\times 10^{-3}]$), $0\text{--}1$ chaos scores of $0.952$ to $0.974$, and $3/3$ start consensus (Appendix~\ref{app:diagnostics}).
\end{itemize}
Two visual features show why naive sampling fails.  First, higher-order Arnold tongues and the chaotic pocket at marker~4 occupy narrow parameter slivers that coarse grids miss outright.  Second, light-gray border pixels ($10.6\%$ of the grid) mark \emph{unresolved} points along thin dark \emph{transition boundaries}, where slow decay or start disagreement forces our verifier to abstain rather than guess.  Our goal is to map these interiors, bracket the thin transitions between them, and bound what stays unresolved using far fewer simulations than a dense grid.

\FloatBarrier

\begin{figure}[tp]
\centering
\includegraphics[width=\linewidth]{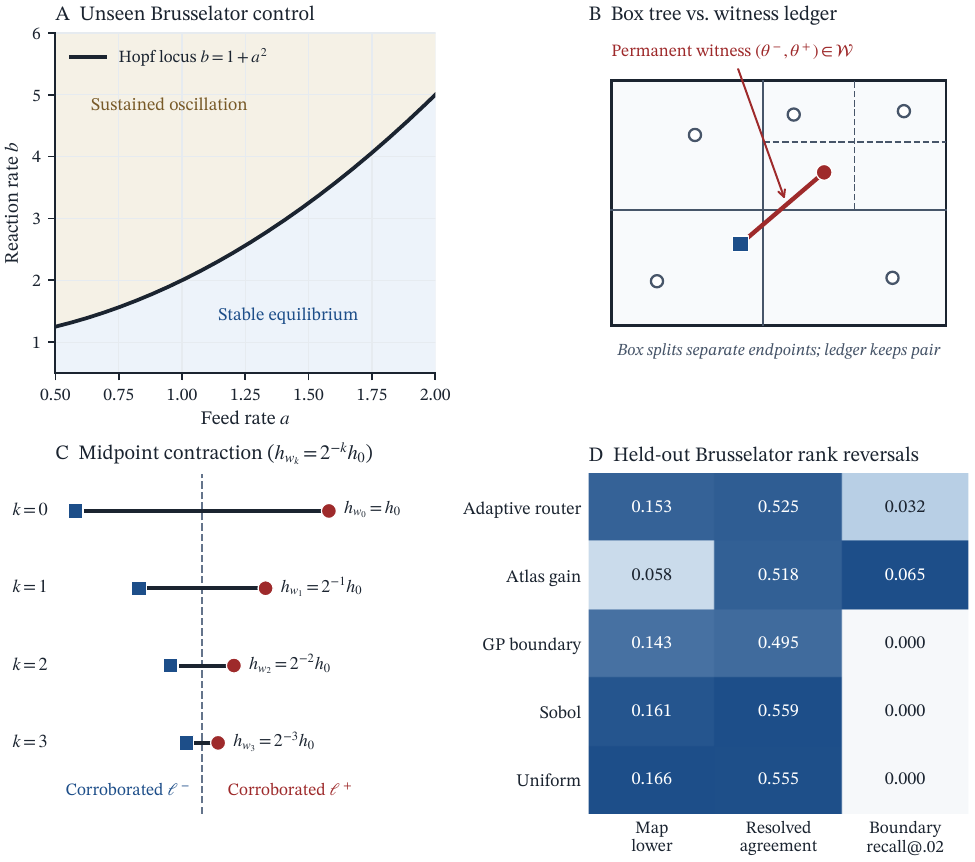}
\caption{\textbf{Decoupling permanent transition witnesses from adaptive boxes prevents boundary-memory loss during splits, while unseen holdouts expose multi-objective rank reversals \citep{prigogine1968brusselator,deabreu2026brusselator,sadinle2019setvalued}.}  \textbf{Panel~A (unseen chemical test):} on the Brusselator~\citep{prigogine1968brusselator} in $(a,b)$, the Hopf parabola $b=1+a^2$ divides damped equilibrium from sustained oscillation.  \textbf{Panel~B (memory loss under splits):} bisecting a mixed box separates its opposite-label points into single-label children, whereas our permanent ledger $\WitnessLedger$ keeps $(\theta^-,\theta^+)$ intact.  \textbf{Panel~C (bisection):} $k$ resolved midpoint checks shrink bracket width to $h_{w_k}=2^{-k}h_0$ (Lemma~\ref{lem:witness-contraction}).  \textbf{Panel~D (rank reversal):} raw seed means across 4,096 held-out Brusselator points (Table~\ref{tab:brusselator-holdout}).  Uniform leads the 95\% predictive map lower bound (\BestHoldoutSpatialCoverage{}), Sobol leads resolved-test agreement (\SobolHoldoutLabelAgreement{}), and Atlas gain leads boundary recall within distance $0.02$ (\AtlasGainHoldoutLocusCoverage{}).}
\label{fig:method-overview}
\end{figure}

Constructing Figure~\ref{fig:linked-atlas} by brute force took \IndependentResponseRows{} long corroboration runs.  Whenever closed-form equations, analytical Jacobians, and a smooth starting branch are available, predictor-corrector numerical continuation should be applied first to trace bifurcations directly~\citep{dhooge2003matcont}.  In the black-box trajectory setting where derivatives and starting branches are missing, three competing pressures pull active mapping apart:
\begin{enumerate}
    \item \textbf{Broad interiors versus thin boundaries.}  Spreading queries uniformly certifies broad interiors quickly, yet rarely lands inside narrow Arnold tongues or along thin transition curves.  Focusing purely on boundaries sharpens local curves while leaving wide interiors unmapped.
    \item \textbf{Fast screening versus expensive confirmation.}  Short, noisy trajectories (\emph{provisional screens}) guide exploration cheaply, whereas slow decay near bifurcations mimics sustained oscillation until longer multi-horizon reruns (\emph{corroborated labels}) separate true regimes from transient artifacts.
    \item \textbf{Spatial tree splits erase boundary memory.}  When an adaptive box tree bisects a mixed-regime cell to zoom in on a transition, its two confirmed opposite-regime points often land in separate single-label children, wiping out box-level boundary evidence (Figure~\ref{fig:method-overview}B).
\end{enumerate}

Prior method families each solve an important piece of this workflow while leaving the combined black-box problem open (Section~\ref{sec:related-work}).  Bayesian active search~\citep{garnett2012active}, multiclass diverse discovery~\citep{nguyen2023diverse}, and our first-hit study \emph{\qcprism{} Search}~\citep{tirhekar2026qcphastsearch} locate rare target examples efficiently, yet they maximize hit counts rather than mapping interiors or transition geometry.  Gaussian-process (GP) scalar level-set rules~\citep{gotovos2013levelset,bogunovic2016truvar,shekhar2019multiscale} locate where one clean scalar function crosses a threshold, whereas nonlinear oscillators produce hierarchical multi-regime outcomes where three or more behaviors meet and border runs stay undecided.  Active phase-diagram samplers in physics and materials science~\citep{zhu2024phasediagrams,fan2026balpi} chart multi-phase regions directly under single-fidelity labels, without pricing slow-transient corroboration against boundary contraction.  At the formal extreme, interval-arithmetic enclosures~\citep{arai2009database,chen2013flowstar} and numerical continuation~\citep{dhooge2003matcont} deliver rigorous proofs or smooth curves when explicit equations and derivatives exist, which black-box simulators withhold.

We address all three black-box obstacles in one coupled framework: \emph{\qcprism{} Atlas} and our classical \emph{Budgeted Evidence Atlas} algorithm (Section~\ref{sec:budgeted-evidence-atlas}).  To stop noisy screens from contaminating confirmed results, Section~\ref{sec:problem-formulation} keeps four evidence tiers strictly separate: provisional screens, multi-horizon corroborated labels, permanent \emph{transition witnesses} (confirmed opposite-regime endpoint pairs), and frozen holdout evaluations.  As illustrated in Stages~6A to~7 of Figure~\ref{fig:primal-dual-interactome}, we pair an adaptive box tree $\Atlas$ for regime interiors with a decoupled \emph{witness ledger} $\WitnessLedger$ outside the tree so box splits never erase a proven crossing.  At every step, we price screening, corroboration, and witness bisection by expected gain per measured wall-clock second~\citep{chaudhuri2021mfegra}.  Once sampling ends, we freeze $(\Atlas,\WitnessLedger)$ and score 4,096 fresh uniform holdout draws to compute exact binomial confidence bounds on undiscovered and mispredicted volume (Subsection~\ref{sec:mass-bounds}).  Finally, we fit separate per-regime waveform surrogates across our narrowed brackets to prevent cross-boundary blurring (Subsection~\ref{sec:boundary-interpolation}).

\paragraph{Contributions.}
In our paper, we make four contributions beyond prior active-search, scalar level-set, numerical-continuation, and smooth-surrogate methods:
\begin{enumerate}
    \item \textbf{Multi-objective formulation and proof that single-score evaluation fails.}  Extending hit-counting active search~\citep{garnett2012active,nguyen2023diverse,tirhekar2026qcphastsearch} and binary threshold rules~\citep{gotovos2013levelset}, Proposition~\ref{prop:noninterchangeable} (Section~\ref{sec:problem-formulation}) proves that finding every coarse regime family leaves spatial accuracy and boundary recall unconstrained.  Theorem~\ref{thm:risk-decomposition} then decomposes singleton prediction error into five measurable terms paired with exact Clopper-Pearson holdout bounds~\citep{clopper1934confidence}.
    \item \textbf{Runtime-budgeted active mapping with a split-invariant witness ledger.}  Unlike single-fidelity phase-diagram samplers~\citep{zhu2024phasediagrams,fan2026balpi} and adaptive trees that lose opposite-regime pairs during splits, \emph{Budgeted Evidence Atlas} (Section~\ref{sec:budgeted-evidence-atlas}) prices screening, corroboration, and witness bisection per measured wall-clock second.  Lemma~\ref{lem:witness-contraction} proves that archiving corroborated pairs in $\WitnessLedger$ shrinks bracket width geometrically as $2^{-k}$ after $k$ resolved halvings regardless of box splits in $\Atlas$ (Figure~\ref{fig:method-overview}B,C).
    \item \textbf{Multi-system phase-map gallery and 800-run ten-policy comparison.}  Across five 2D phase maps and three 1D bifurcation slices (Section~\ref{sec:benchmarks}, Figures~\ref{fig:multisystem-gallery}--\ref{fig:multisystem-waveforms}), we expose exactly where space-filling designs~\citep{sobol1967distribution,owen1997scrambled} and unbudgeted boundary rules miss narrow tongues or stall in slow-relaxation strips.  Across 800 head-to-head runs against nine published baselines, only our witness ledger preserves contracted brackets across splits while scaling boundary recall cleanly (Subsections~\ref{sec:interior-boundary-results}--\ref{sec:r2-phase-map-baselines}, Figures~\ref{fig:r2-phase-map-baselines} and~\ref{fig:r2-phase-map-metrics}).
    \item \textbf{Branch-separated waveform interpolation across narrowed brackets.}  Global Gaussian processes~\citep{rasmussen2006gpml}, Jump GP~\citep{park2022jumpgp}, Treed GP~\citep{gramacy2008treed}, and simulated projected quantum kernels (PQKs, built from local Pauli expectations of quantum circuits)~\citep{huang2021data} blur or misroute waveforms across sharp bifurcations.  Proposition~\ref{prop:chord-bracket} and Subsection~\ref{sec:boundary-interpolation} (Figure~\ref{fig:boundary-interpolation}) show that fitting separate smooth branches across our narrowed brackets removes artificial spikes and cuts 2D near-boundary prediction error by $2.44\times$.
\end{enumerate}

\paragraph{Paper organization.}
Figure~\ref{fig:method-overview} previews the core architecture and unseen-holdout tradeoffs.  Section~\ref{sec:related-work} reviews related work across active search, level-set estimation, phase-diagram mapping, rigorous verification, continuation, bandit routing, physics-structured forecasting, and quantum limits.  Section~\ref{sec:problem-formulation} formalizes our black-box mapping problem, four evaluation objectives, theoretical bounds, and holdout guarantees.  Section~\ref{sec:budgeted-evidence-atlas} specifies \emph{Budgeted Evidence Atlas}, its box tree, permanent witness ledger, and runtime-normalized action rule.  Section~\ref{sec:benchmarks} defines the eight dynamical benchmarks and controls, and Section~\ref{sec:results} presents all four experimental programs.  Section~\ref{sec:scientific-interpretation} provides a practical deployment guide alongside limitations, and Section~\ref{sec:conclusion} closes with open problems.  Appendices~\ref{app:evidence-semantics} through~\ref{app:extended-tables} cover companion task comparisons (Table~\ref{tab:qcphast-evolution}), benchmark equations, virtual sensors, algorithm specifics, statistical protocols, auxiliary checks (Appendix~\ref{app:auxiliary}), and full diagnostic tables.

\section{Related Work}
\label{sec:related-work}

Our framework connects six areas of prior research: active search and level-set estimation, scientific phase-diagram sampling and PDE active learning, rigorous dynamical verification, numerical continuation, bandit policy selection, and quantum query and measurement models.  For each area, we credit what existing methods accomplish, identify the concrete dynamical regimes or transition structures where their assumptions break down, and explain how our two-store evidence architecture addresses that gap.

\subsection{Active Search, Level Sets, and Phase-Map Discovery}

\paragraph{Active search and diverse discovery.}
\citet{garnett2012active} formulated Bayesian active search over finite pools with clean binary labels, sequentially querying points to maximize target hits or prevalence estimates.  \citet{nguyen2023diverse} generalized that goal to multiclass discovery with diminishing returns, steering samples toward rare classes instead of repeating common ones.  Both methods excel when the objective is collecting diverse positive examples, as in our companion first-hit study \emph{\qcprism{} Search}~\citep{tirhekar2026qcphastsearch}.  Finding every class, however, leaves spatial boundaries unconstrained.  As Proposition~\ref{prop:noninterchangeable} proves and Subsection~\ref{sec:interior-boundary-results} shows on the Brusselator, policies that uncover every coarse regime early can still leave zero contracted recall along the Hopf transition curve.

\paragraph{Scalar level-set and contour estimation.}
Scalar level-set estimators query an expensive function $g(\theta)$ to locate the contour $\{\theta:g(\theta)=\tau\}$ where a diagnostic crosses a threshold $\tau$.  In dynamical systems, scalar contours arise naturally whenever a single invariant marks stability loss, such as zero Jacobian trace along a planar Hopf curve.  Early designs sampled where high surrogate variance intersected the predicted contour~\citep{ranjan2008contour}.  \citet{gotovos2013levelset} added GP confidence bounds separating above-threshold, below-threshold, and ambiguous regions.  \citet{bogunovic2016truvar} unified optimization and level-set estimation in truncated variance reduction (TruVaR), and \citet{shekhar2019multiscale} refined hierarchical trees locally near the contour.  Recent work extends GP guarantees to continuous domains~\citep{ngo2024continuous}, high-dimensional trust regions~\citep{ngo2026trlse}, and randomized straddle multipliers drawn from a $\chi^2_2$ distribution~\citep{inatsu2024randomized}.  Black-box multi-regime ODEs break three assumptions shared by these scalar rules: trajectory outcomes form a multi-branch hierarchy (Eq.~\eqref{eq:descriptor}), three or more regimes meet along stacked Arnold tongues (Figures~\ref{fig:linked-atlas} and~\ref{fig:multisystem-gallery}C), and critical slowing down leaves short border runs unresolved.  As Subsections~\ref{sec:confirmatory-witness-suite} and~\ref{sec:r2-phase-map-baselines} show, fixed-kernel GP boundary rules accumulate over $100$ unresolved border runs on driven FHN without retaining persistent brackets.

\paragraph{Scientific phase diagrams, surrogate uncertainty, and PDE active learning.}
Several active samplers chart physical phase diagrams directly under clean single-fidelity evaluations.  In magnetic spin Hamiltonians, \citet{zhu2024phasediagrams} pair expected phase-impact scoring with GP classifiers to map skyrmion, spiral, and polarized phases to under $5\%$ error using $8\%$ of the grid.  In computational thermodynamics, \citet{fan2026balpi} introduce Bayesian active learning for phase-diagram exploration (BALPI), pairing GP uncertainty with CALPHAD (Calculation of Phase Diagrams, equilibrium Gibbs-free-energy solvers) to uncover disconnected alloy stability pockets.  Related samplers separate quantitative and qualitative inputs~\citep{shahrokhian2025adaptive} or weight sampling by local phase gradients~\citep{vadhavkar2026gradient}.  All of these excel when each solver call returns an equilibrium label immediately, whereas short ODE integrations near Hopf or homoclinic borders misclassify slow spirals unless corroborated over extended horizons (Subsection~\ref{sec:evidence-rules}).

Recent surrogate analyses also explain why tree ensembles and smooth GPs explore phase maps differently.  \citet{lan2026bootstrap} proved that small-sample bootstrap ensembles overestimate uncertainty near sharp discontinuities, pulling random-forest queries onto transitions while smooth GPs spread samples globally.  \citet{park2026piecewise} showed that piecewise Jump-GP surrogates must model cross-jump bias rather than variance alone, motivating our explicit witness-bracket branch splitting in Subsection~\ref{sec:boundary-interpolation}.  The same boundary bottleneck appears in active learning for partial differential equations (PDEs)~\citep{kim2025selectivesteps,musekamp2025al4pde,wang2025papqs}.  When neural PDE operators train across parameterized fluid or reaction-diffusion domains with sharp regime switches, smooth global kernels blend incompatible solution branches across the bifurcation manifold.  Bounding surrogate uncertainty across parameterized ODE or PDE families therefore requires localizing transition brackets explicitly and abstaining inside unresolved collars, as quantified in Theorem~\ref{thm:risk-decomposition} and Figure~\ref{fig:boundary-interpolation}.

\paragraph{Fundamental limits of learning dynamics from finite data.}
Two theoretical results show why empirical phase maps must state their exact regularity and simulator-access assumptions.  \citet{berry2025limits} showed that approximating a vector field, reconstructing an invariant set, and estimating a Koopman operator live in distinct mathematical spaces, so accuracy in one does not transfer automatically to another.  \citet{colbrook2026adversarial} constructed adversarial dynamical systems proving that without explicit structural assumptions, no single-sequence limiting procedure can guarantee spectral learning regardless of data quality.  These limits, together with recent calls for explicit verification and validation in scientific machine learning~\citep{jakeman2025trustworthy}, motivate our protocol-relative risk bounds in Section~\ref{sec:problem-formulation} instead of distribution-free infinite-time claims.

\subsection{Dynamical Atlases, Verification, and Multi-Fidelity Surrogates}

\paragraph{Rigorous dynamical databases and topological guarantees.}
When explicit governing equations are available, rigorous computational dynamics builds multiparameter databases backed by mathematical proofs.  \citet{arai2009database} and \citet{bush2012framework} compute outer box enclosures over phase space, decompose dynamics into recurrent and gradient-like components with Conley-Morse graphs (topological graphs representing invariant sets and transitions between them), and classify invariant sets via cubical homology.  \citet{matsue2011rigorous} verifies bifurcations directly through Conley-index computations, Flow* computes validated Taylor-model flowpipes containing all true trajectories~\citep{chen2013flowstar}, and CAPD provides a C++ toolbox for interval-arithmetic ODE proofs~\citep{kapela2021capd}.

Related results in computational topology establish global structure guarantees from discrete samples.  \citet{cohensteiner2007stability} proved persistence-diagram stability under small perturbations, while \citet{vankreveld1997contour} showed via contour trees that disconnected level-set components need separate seed witnesses.  \citet{niyogi2008homology} bounded the random-sample density needed to recover manifold Betti numbers $(\beta_0,\beta_1,\dots)$, which count connected components, loops, and higher-dimensional voids.  Working from noisy vector-field derivatives, \citet{psarellis2025active} use Bayesian optimization to pinpoint saddle-node and Hopf points.  Because \qcprism{} Atlas sees only black-box trajectories, it does not compute interval enclosures or global Betti numbers.  Instead, it builds a finite box-and-witness map with explicit unresolved flags (Sections~\ref{sec:problem-formulation} and~\ref{sec:budgeted-evidence-atlas}) and frames certified homology recovery as an open frontier problem in Section~\ref{sec:conclusion}.

\paragraph{Multi-fidelity experimental design.}
Multi-fidelity experimental design balances fast approximations against expensive high-fidelity runs.  \citet{kennedy2000predicting} introduced autoregressive co-kriging to combine low- and high-fidelity Gaussian models, and \citet{kandasamy2016multifidelity} extended GP bandits to query lower-cost approximations whenever they reduce uncertainty enough to justify their cost.  In reliability engineering, \citet{bect2012failure} sequentially reduced uncertainty in failure-probability estimates, and \citet{chaudhuri2021mfegra} introduced mfEGRA to pick both query location and simulator fidelity by expected information gain per unit cost.  Our Budgeted Evidence rule (Subsection~\ref{sec:three-actions}) brings this gain-per-second principle to dynamical regimes, pricing three actions per measured wall-clock second: screening a new parameter, corroborating a pending label, or halving a boundary witness.

\paragraph{Piecewise-smooth surrogates, abstention, and projected quantum kernels.}
Standard smooth GPs~\citep{rasmussen2006gpml} work well inside uniform regimes, yet blur incompatible attractors across bifurcations where observables jump or form square-root kinks~\citep{seydel2010}, much like switching in piecewise-smooth systems~\citep{dibernardo2008piecewise}.  Earlier discontinuous surrogates handle jumps implicitly by pairing GPs with online change-point detection~\citep{saatci2010changepoint}, fitting separate GPs inside axis-aligned tree leaves~\citep{gramacy2008treed}, or inferring a local separating hyperplane around each test query in Jump GP~\citep{park2022jumpgp}.  Periodic waveforms add two further requirements: aligning oscillation phase before averaging so peaks do not smear~\citep{marron2015amplitude}, and abstaining inside ambiguous transition zones via selective prediction~\citep{geifman2017selective}.  In Subsection~\ref{sec:boundary-interpolation}, we show that bracketing transitions explicitly before fitting per-regime branches outperforms global GP, Jump GP, and Treed GP along curved boundaries under tight budgets.

We also test projected quantum kernels (PQKs) as nonlinear feature baselines.  \citet{huang2021data} showed that classical learners with data can match quantum models on classically hard tasks and introduced PQKs, which measure local Pauli expectations rather than full state overlaps.  Re-uploading classical inputs across circuit layers builds expressive Fourier features even on few qubits~\citep{perezsalinas2020reuploading,schuld2021encoding}.  Even so, \citet{thanasilp2024concentration} proved that excessive expressivity, global measurements, entanglement, or noise concentrate quantum kernel entries exponentially toward input-independent constants, while \citet{shaydulin2022bandwidth} showed that tuning input bandwidth avoids that collapse.  Even with tuned bandwidths and 17 local Pauli expectation measurements, Subsection~\ref{sec:boundary-interpolation} shows that a single global PQK still blurs across sharp jumps unless routed through narrowed transition brackets.

\subsection{Adaptive Partitions, Bifurcations, and Data-Driven Continuation}

\citet{dellnitz1997subdivision} introduced box subdivision in \emph{state space} to enclose global attractors and unstable manifolds.  Our tree in Subsection~\ref{sec:adaptive-partition} adapts that box subdivision to \emph{parameter space} as a spatial index for active querying, paired with a permanent witness ledger so splitting a box never erases confirmed transition brackets (Lemma~\ref{lem:witness-contraction}).

When explicit equations, derivatives, and a starting branch are available, predictor-corrector continuation traces equilibria, limit cycles, and bifurcations directly~\citep{dhooge2003matcont,kuznetsov2023bifurcation}.  Recent MatCont extensions add pseudospectral delay-equation importers, Lyapunov exponents, and Poincar\'e-map events~\citep{liessi2025matcont}.  Data-driven methods also aim to detect bifurcations without closed-form equations.  \citet{tang2024homeomorphism} flags a bifurcation when regularized regression fails to map dynamics smoothly onto a reference linear or Koopman model, while \citet{zhao2025datacontinuation} applies continuation to Wasserstein ridges (smooth distributional distances between randomized trajectories).  Black-box ODE trajectories across folded chaotic tongues offer neither Jacobians nor smooth Wasserstein ridges.  We therefore use recurrence statistics strictly as finite-window verification checks~\citep{marwan2007recurrence}.  We also keep root-corrected continuation as a stronger-access benchmark in Table~\ref{tab:continuation-control} and advise users to run continuation first whenever equations are known (Figure~\ref{fig:access-routing}).

\subsection{Policy Selection, Bandits, and Post-Selection Calibration}

Selecting among multiple sampling heuristics online connects directly to master bandits (meta-learners that allocate budget across base policies) and contextual bandits (learners that condition policy choices on current state features).  \citet{agarwal2017corral} showed in CORRAL how log-barrier mirror descent combines base learners without starving the best arm (candidate sampling policy).  In contextual bandits, \citet{bietti2021bakeoff} compared practical exploration rules across supervised benchmarks, while \citet{ban2026neuralexploration} replaced analytical upper-confidence-bound (UCB) and Thompson-sampling bonuses with a learned Exploration network (EE-Net) achieving sublinear regret.  Even in stochastic settings, \citet{krishnamurthy2024modelselection} showed that costless bandit model selection requires benign bias-variance scaling, and \citet{sambharya2025optimizerguarantees} relied on fixed task distributions for PAC-Bayes guarantees on learned optimizers.

Adaptive querying also breaks standard statistical calibration.  \citet{bao2025cap} showed that online sample selection biases prediction intervals unless calibration adjusts for the selection rule (CAP), and \citet{wu2025errorquantified} used continuous error feedback (ECI) to preserve valid time-series intervals under dependence and distribution shift.  During an atlas run, box splits, newly discovered regimes, and budget quotas change which arms are valid at every step.  We therefore treat our contextual linear UCB (LinUCB) router and pilot selector strictly as empirical controls (Subsection~\ref{sec:diagnostic-policies}, Table~\ref{tab:selector-controls}) and freeze the atlas before scoring it on fresh independent and identically distributed (i.i.d.) holdout draws (Subsection~\ref{sec:mass-bounds}).

\subsection{Physics-Structured Trajectory Learning}

Many scientific machine-learning methods embed physical laws to forecast a single trajectory forward in time~\citep{karniadakis2021,willard2023}.  \citet{greydanus2019hamiltonian} built symplectic Hamiltonian structure into neural networks to enforce exact energy conservation ($\dot H=0$, where $H$ is the system Hamiltonian).  Because physical systems dissipate energy and receive external forcing, \citet{desai2021porthamiltonian} generalized this bias to dissipative, time-dependent port-Hamiltonian networks, and \citet{neary2023compositional} bounded the error when composing learned subsystems.  Two recent works extend these structured priors to partial observations.  \citet{meltzer2026nhode} pair Hamiltonian priors with Neural ODEs to infer latent coordinates on conservative benchmarks.  For dissipative systems, \citet{bhardwaj2026phast} introduce PHAST for position-only ($q$-only) forecasting via low-rank port-Hamiltonian Strang splitting (a structure-preserving time-stepping split), showing that physical parameters cannot be identified uniquely without structural anchors.

\qcprism{} Atlas addresses the complementary parameter-space problem: charting \emph{where} parameter changes flip qualitative behavior rather than rolling out one fixed-parameter trajectory.  As a standalone check on corrupted histories, Appendix~\ref{app:auxiliary} tests unstructured and physics-structured rollout models directly and confirms why strict energy conservation clashes with our damped, forced oscillators (Table~\ref{tab:latent-models}).

\subsection{Quantum Search, Measurement Operators, and Circuit Resource Limits}

In our companion study \emph{\qcprism{} Search}~\citep{tirhekar2026qcphastsearch}, we analyzed quantum query schedules and superconducting hardware runs for first-hit rare-regime discovery.  Here we separate quantum query complexity from quantum measurement operators and explain why full-domain ODE mapping remains classical.  Under ideal fault-tolerant phase oracles, Grover search~\citep{grover1997}, unknown-count Boyer-Brassard-H\o yer-Tapp (BBHT) search~\citep{boyer1998}, and amplitude amplification~\citep{brassard2002} provide quadratic query speedups over unstructured binary pools.  On current noisy processors, however, gate errors and data-loading costs severely restrict circuit depth~\citep{shenvi2003noisyoracle,regev2012faultyoracle,babbush2021beyondquadratic}, while quantum random-access memory (QRAM)~\citep{dimatteo2019qram} and reversible fixed-point ODE arithmetic~\citep{haener2018arithmetic} require thousands of logical qubits despite recent compiler reductions in oracle depth and $T$-gate count~\citep{li2026oracles,liu2026statepreparation}.  A distinct quantum role arises in the measurement operator $h$ of Eq.~\eqref{eq:simulator}.  When the physical system is a parameterized quantum Hamiltonian rather than a classical ODE, positive operator-valued measures (POVMs), multi-basis Pauli tensor observables, and randomized classical shadows~\citep{huang2020predicting} extract non-commuting spin, momentum, and string-order correlations with no single-basis classical analogue.  For black-box classical ODE simulators, \qcprism{} Atlas remains strictly classical: planted-index Grover circuits serve solely as a standalone hardware and noise benchmark in Appendix~\ref{app:auxiliary}, and our PQK comparators in Subsection~\ref{sec:boundary-interpolation} are classically simulated four-qubit statevector feature maps.

\section{Problem Formulation and Theoretical Guarantees}
\label{sec:problem-formulation}

We now define the black-box simulator interface, the three-tier verification rules, our two-part atlas output, and the four evaluation metrics used throughout our paper.  We also prove why interior accuracy and boundary localization cannot substitute for one another, decompose singleton prediction error into five measurable terms, and derive our finite-sample holdout bounds.

\subsection{Simulator, Observations, and Regime Descriptors}

We model the simulator as a parameterized ODE with $d_z$-dimensional internal state $z(t)\in\R^{d_z}$ and $d_\theta$-dimensional control parameters $\theta\in\ThetaSpace\subset\R^{d_\theta}$:
\begin{equation}
    \label{eq:simulator}
    \dot z(t)=f(z(t),t;\theta), \qquad
    y(t)=h(z(t))+\varepsilon(t).
\end{equation}
Here $d_z$ is the state dimension, $d_\theta$ is the parameter dimension, and $\ThetaSpace$ is the parameter search domain.  The function $f(z(t),t;\theta)$ denotes the state-space vector field (distinct from the scalar forcing frequency $f$ in Figure~\ref{fig:linked-atlas}), and $h(\cdot)$ is the observation map producing the measured trajectory $y(t)$.  In practice, $y(t)$ may omit state channels, drop time samples, or carry measurement noise $\varepsilon(t)$.  A probability measure $\Measure$ over $\ThetaSpace$ (the uniform box measure across our benchmarks) defines both the region of interest and the volume of any subset.  We query this simulator across three fidelity tiers, which we formalize next in Subsection~\ref{sec:evidence-rules}.

A single coarse label such as ``oscillating'' cannot distinguish a forced phase lock from a free limit cycle, or transient chaos from sustained chaos.  Every corroborated parameter $\theta$ therefore receives an eight-field hierarchical descriptor:
\begin{equation}
 \label{eq:descriptor}
 D(\theta)=
 (\ell_\mathrm{core},\ell_\mathrm{attractor},\ell_\mathrm{persistence},
  \ell_\mathrm{topology},\ell_\mathrm{lock},\ell_\mathrm{sync},
  \ell_\mathrm{transient},q).
\end{equation}
Each entry records one qualitative property of the simulated trajectory.  Here $\ell_\mathrm{core}$ gives the broad behavior class (equilibrium, periodic, or chaotic), and $\ell_\mathrm{attractor}$ specifies the finer attractor type (such as free limit cycle versus driven response).  The field $\ell_\mathrm{persistence}$ records whether the behavior persists through the full integration window, while $\ell_\mathrm{topology}$ classifies linearized equilibrium stability (separating spiral sinks from non-oscillatory nodes).  For driven or coupled systems, $\ell_\mathrm{lock}$ indicates subharmonic locking to external forcing, and $\ell_\mathrm{sync}$ records synchronization across coupled units.  The entry $\ell_\mathrm{transient}$ flags regular motion preceded by a chaotic transient, while $q$ gives the integer forcing lock period (drive cycles per repeat).

From these fields, we form a canonical regime tag $\widetilde\ell$ summarizing attractor family, persistence, forcing lock, and transient origin up to the extended horizon $T_{\max}=4T_a$, where $T_a$ is the baseline corroboration horizon.  Appendix~\ref{app:diagnostics} specifies how exact equality on $\widetilde\ell$ defines corroboration consensus.  Because nonlinear systems can exhibit \emph{multistability}, where distinct attractors coexist at the same parameters with separate \emph{basins of attraction}, every label $\ell(\theta;z_0)$ depends on a fixed baseline starting state $z_0$.  A separate multistart sweep probes sensitivity across a box of starting states without claiming full basin-volume estimation~\citep{menck2013basin}.

\subsection{Verification Tiers and Simulator Access}
\label{sec:evidence-rules}

To prevent tentative estimates from contaminating confirmed evidence, we separate three simulation tiers:
\begin{enumerate}
\item \textbf{Screening query:} runs a short, partial, or noisy simulation with screening integration horizon $T_s$ and time-sample count $n_s$ (Table~\ref{tab:numerical-schedules}) solely to update surrogate rankings.
\item \textbf{Numerical-corroboration query:} reruns the full noiseless simulator at tighter solver tolerances across a baseline corroboration horizon $T_a$, an extended horizon $4T_a$, and both the baseline initial state $z_0$ and a $10^{-6}$-perturbed initial state $z_0'$ (Appendix~\ref{app:diagnostics}).  An exact regime tag $\widetilde\ell(\theta)$ in the set of valid exact labels $\Labels_{\mathrm{exact}}$ is accepted only when these checks agree unanimously; otherwise the point stays unresolved ($\bot$).
\item \textbf{Independent reference query:} evaluates $4{,}096$ fresh i.i.d.\ uniform holdout draws after the atlas is frozen (Subsection~\ref{sec:mass-bounds}).  These points are never visible during mapping.
\end{enumerate}

At step $t$, the active policy decides which parameter $\theta_t$ to screen, corroborate, or bisect next.  Budgeted Evidence Atlas (Algorithm~\ref{alg:atlas}, Subsection~\ref{sec:three-actions}) scores all three actions by expected gain per measured wall-clock second.  Our comparator baselines span space-filling, boundary-focused, rare-regime, and adaptive bandit policies (Subsections~\ref{sec:surrogates-scores} and~\ref{sec:diagnostic-policies}, Appendix~\ref{app:algorithms}).  Equation-aware continuation, which requires explicit governing equations, Jacobians, and branch seeds, is tested separately as a stronger-access control (Table~\ref{tab:continuation-control}).

One distinction keeps scientific claims precise throughout our paper: \emph{high-fidelity numerical corroboration} means multi-horizon, perturbed-start floating-point consensus, not a computer-assisted interval-arithmetic or Conley-index proof~\citep{matsue2011rigorous}.  Write $\widetilde\ell(\theta)$ for the output of our numerical verifier and $\ell^\star(\theta)$ for the true infinite-time regime.  Let $q_\mathrm{atlas}$ be any atlas failure probability measured against $\widetilde\ell$ (formalized in Subsection~\ref{sec:objectives}), and let $q_\mathrm{scientific}$ be the corresponding failure probability against the true infinite-time regime $\ell^\star$.  If an external proof bounds the verifier discrepancy by $\Prob(\widetilde\ell\ne\ell^\star)\le\epsilon_\mathrm{ver}$ and the numerical solver error by $\epsilon_\mathrm{num}$, a union bound yields $q_\mathrm{scientific}\le q_\mathrm{atlas}+\epsilon_\mathrm{ver}+\epsilon_\mathrm{num}$.  Because our solver, tolerance, horizon, and perturbation sweeps measure empirical stability rather than proving analytical bounds on $\epsilon_\mathrm{ver}$ or $\epsilon_\mathrm{num}$, every risk estimate and upper bound on $q_\mathrm{atlas}$ reported here is protocol-relative to $\widetilde\ell$.

Pool-based screeners draw candidates from a scrambled Sobol sequence fixed before each run, Uniform sampling draws continuously from $\Measure$, and witness contraction evaluates exact continuous midpoints.  If a discrete-pool application snaps midpoints to a grid of normalized radius $\delta_{\mathrm{snap}}$, bracket width and distance bounds add at most $\delta_{\mathrm{snap}}$ by the triangle inequality.  To keep every query trace reproducible and make all feedback channels explicit, each simulator call at step $t$ writes one structured log record:
\begin{equation}
 \label{eq:event-record}
 e_t=(\theta_t,\pi,t_\mathrm{screen},t_\mathrm{ver},D_\mathrm{screen},
 D_\mathrm{ver},r_\mathrm{accept}).
\end{equation}
This tuple records the queried parameter $\theta_t$, the proposing policy $\pi$, and the measured screen and corroboration runtimes $(t_\mathrm{screen},t_\mathrm{ver})$.  It also stores the provisional screening descriptor $D_\mathrm{screen}$, the high-fidelity corroborated descriptor $D_\mathrm{ver}$, and the acceptance trigger $r_\mathrm{accept}$ explaining why confirmation was requested.  Logging these seven fields keeps every comparator's feedback signal (such as GP variance, box geometry, neighboring labels, or auxiliary binary checks) explicit.

\subsection{Representing the Atlas and Boundary Witnesses}

\begin{definition}[Parameter atlas with retained evidence]
An atlas with retained evidence is a two-part structure $(\Atlas,\WitnessLedger)$.  The first part, $\Atlas=\{C_j\}_{j=1}^J$, is a finite axis-aligned box partition of $\ThetaSpace$ tracking per-box tentative and corroborated labels, uncertainty, sample count, status, and evidence IDs.  The second part, $\WitnessLedger$, is a permanent ledger of corroborated opposite-label endpoint pairs and their midpoint refinement trees.  Splitting any box in $\Atlas$ never alters or deletes any record in $\WitnessLedger$.
\end{definition}

In this structure, $\Atlas$ tracks regional regime coverage at adaptive spatial resolution, while $\WitnessLedger$ stores a permanent forest of corroborated opposite-label crossing brackets.  Each bracket bisects cleanly into half-width child brackets without losing confirmed endpoints (Subsection~\ref{sec:witness-ledger} gives the exact update rules, and Lemma~\ref{lem:witness-contraction} proves the contraction guarantee).

Every leaf box $C_j\in\Atlas$ sits in exactly one of three states:
\begin{itemize}
    \item \emph{unresolved}: evidence is missing, conflicting, or above the uncertainty cutoff;
    \item \emph{predicted interior}: provisional screens agree on a single regime family with low uncertainty; or
    \item \emph{finite-resolution mixed-label cell}: at least two distinct corroborated labels lie inside the same box, linked to their evidence IDs.
\end{itemize}
Predicted interiors guide future sampling without being treated as corroborated facts.  Mixed-label cells identify parameter boxes straddling a transition alongside the permanent crossing pairs anchored in $\WitnessLedger$.

\subsection{Four Distinct Mapping Objectives}
\label{sec:objectives}

To evaluate a frozen atlas, we separate four quantities: coarse regime discovery, local spatial accuracy, uncertainty abstention, and transition-boundary geometry.  Let $\Labels_{\mathrm{family}}$ denote the set of coarse regime family labels (such as equilibrium, limit cycle, or chaos), and let $\phi:\Labels_{\mathrm{exact}}\to\Labels_{\mathrm{family}}$ map each detailed exact tag to its coarse family.  On a held-out reference draw $\theta$, the high-fidelity verifier returns an exact tag $\widetilde\ell(\theta)\in\Labels_{\mathrm{exact}}\cup\{\bot\}$ and a canonical family $R(\theta)=\phi(\widetilde\ell(\theta))\in\Labels_{\mathrm{family}}\cup\{\bot\}$, where $\bot$ denotes unresolved.  Let $D_{\Atlas}\subseteq\Labels_{\mathrm{family}}$ be the set of corroborated families observed anywhere in the frozen atlas.

Next, let $C=C(\theta)\in\Atlas$ be the leaf cell containing $\theta$, holding corroborated exact labels $L_C^{\mathrm{acc}}\subseteq\Labels_{\mathrm{exact}}$ and provisional family labels $\widehat L_C^{\mathrm{prov}}\subseteq\Labels_{\mathrm{family}}$.  Writing $\land$ for logical ``and'', the frozen atlas assigns the set-valued prediction
\begin{equation}
 \label{eq:pred-set}
 P_{\Atlas}(\theta)=
 \begin{cases}
  \varnothing, & \mathrm{status}(C)=\text{unresolved},\\
  \phi(L_C^{\mathrm{acc}}), & \mathrm{status}(C)\ne\text{unresolved}\ \land\ L_C^{\mathrm{acc}}\ne\varnothing,\\
  \widehat L_C^{\mathrm{prov}}, & \mathrm{status}(C)=\text{predicted interior}\ \land\ L_C^{\mathrm{acc}}=\varnothing.
 \end{cases}
\end{equation}
In words, an unresolved cell abstains by returning the empty set $\varnothing$.  A resolved cell that contains corroborated points outputs their confirmed families $\phi(L_C^{\mathrm{acc}})$, and a predicted interior cell without corroborated points outputs its provisional family $\widehat L_C^{\mathrm{prov}}$.

From $D_{\Atlas}$ and $P_{\Atlas}$, we track four domain-mass probabilities separately instead of collapsing them into one composite score.  Writing $\lor$ for logical ``or'', we define them below.
\begin{align}
 \label{eq:q-novel}
 q_\mathrm{novel}
   &= \Prob_{\theta\sim\Measure}
      [R(\theta)=\bot\ \lor\ R(\theta)\notin D_{\Atlas}],\\
 \label{eq:q-map}
 q_\mathrm{map}
   &= \Prob_{\theta\sim\Measure}
      [R(\theta)=\bot\ \lor\ R(\theta)\notin P_{\Atlas}(\theta)],\\
 \label{eq:q-amb}
 q_\mathrm{amb}
   &= \Prob_{\theta\sim\Measure}
      [|P_{\Atlas}(\theta)|>1],\\
 \label{eq:q-reject}
 q_\mathrm{reject}
   &= \Prob_{\theta\sim\Measure}
      [P_{\Atlas}(\theta)=\varnothing].
\end{align}
Here $q_\mathrm{novel}$ (Eq.~\eqref{eq:q-novel}) is the probability of drawing a parameter whose family is either undiscovered or unresolved, while $q_\mathrm{map}$ (Eq.~\eqref{eq:q-map}) is the probability that the local cell prediction misses or the reference fails to resolve.  The remaining two probabilities measure set size: $q_\mathrm{amb}$ (Eq.~\eqref{eq:q-amb}) is the domain share carrying multi-label ambiguity, and $q_\mathrm{reject}$ (Eq.~\eqref{eq:q-reject}) is the abstention volume.  Following set-valued classification risk frameworks~\citep{sadinle2019setvalued}, we report conservative lower bounds $R_\mathrm{discovery}=1-U_\mathrm{novel}$ on discovered regime mass and $R_\mathrm{map}=1-U_\mathrm{map}$ on spatial map coverage.  Here $U_\mathrm{novel}$ and $U_\mathrm{map}$ are the one-sided Clopper-Pearson upper confidence bounds on $q_\mathrm{novel}$ and $q_\mathrm{map}$, derived in Subsection~\ref{sec:mass-bounds}.  We report these alongside set coverage, singleton accuracy, ambiguity $q_\mathrm{amb}$, and abstention $q_\mathrm{reject}$.  Counting unresolved reference draws ($R(\theta)=\bot$) conservatively as misses prevents numerical ambiguity from inflating accuracy.

Evaluating $P_{\Atlas}$ on resolved cells measures predictive quality without promoting provisional guesses to confirmed evidence.  Separately, resolved-test agreement restricts attention to resolved references ($\widetilde\ell(\theta)\ne\bot$) and checks exact-label containment $\widetilde\ell(\theta)\in L_{C(\theta)}^{\mathrm{acc}}$ alongside $q_\mathrm{amb}$ (Appendix~\ref{app:evaluation}).

Because domain-mass bounds do not measure how accurately thin transition curves are traced, we also score boundary geometry directly.  In normalized box coordinates $[0,1]^{d_\theta}$, let $\Gamma_s=\{\gamma_j\}_{j=1}^m$ be a discretized analytical transition curve of $m$ points.  Let $B_{\Atlas}$ be the union of all $r$ mixed-label cells in $\Atlas$, with cell centers $\{c_k\}_{k=1}^r$.  At distance tolerance $\varepsilon>0$, resolution-specific locus coverage (boundary recall) $\mathrm{LC}_{\varepsilon}$ and boundary precision $\mathrm{BP}_{\varepsilon}$ are
\begin{equation}
 \label{eq:boundary-metrics}
 \mathrm{LC}_{\varepsilon}=\frac1m\sum_{j=1}^{m}
 \mathbf 1\!\left\{d\bigl(\gamma_j,B_{\Atlas}\bigr)\le\varepsilon\right\},
 \qquad
 \mathrm{BP}_{\varepsilon}=\frac1r\sum_{k=1}^{r}
 \mathbf 1\!\left\{d\bigl(c_k,\Gamma_s\bigr)\le\varepsilon\right\}.
\end{equation}
Here $\mathbf 1\{\cdot\}$ is the $0/1$ indicator function and $d(\cdot,\cdot)$ is normalized Euclidean distance.  When no mixed-label cells exist ($r=0$), $\mathrm{BP}_\varepsilon$ is logged as not measurable (\textit{n.m.}).  We report boundary availability (the fraction of runs forming at least one mixed-label cell, $r>0$) alongside precision conditioned on $r>0$, cell diameters, and directed miss distances.  Directed miss distance measures the one-way distance from points on $\Gamma_s$ to the nearest mixed cell, whereas symmetric Hausdorff distance takes the worst mismatch in either direction.  Replacing $B_{\Atlas}$ with active witness segments in $\WitnessLedger$ and $\{c_k\}$ with their midpoints yields the matching witness-level metrics, paired with witness counts, median bracket widths, and unresolved midpoints.

Keeping these four objectives separate is essential because two policies can discover identical coarse regime families and tie on $R_\mathrm{discovery}$ while one concentrates samples along a Hopf curve and the other samples uniformly.  Conversely, following a single curve closely can leave a separate regime island undiscovered elsewhere.  Three concise formal results make these geometric tradeoffs explicit.

\begin{proposition}[Independence of regime-mass discovery and boundary localization]
\label{prop:noninterchangeable}
No distribution-free implication guarantees high analytic-locus coverage from
high discovered-label-set mass or high spatial-map agreement; conversely, exact
localization of one transition component does not imply high discovered-label
mass across the domain.
\end{proposition}

\begin{proof}
Under the uniform measure on $[0,1]$, suppose a rare regime fills a narrow interval of length $\varepsilon>0$ around $1/2$.  Labeling all of $[0,1]$ as the background regime achieves spatial agreement and discovered mass $1-\varepsilon\to 1$ as $\varepsilon\to 0$, yet yields zero recall on both transition endpoints.  Conversely, suppose regimes $\ell_1,\ell_2$ meet at $x=1/4$ while a third regime $\ell_3\notin\{\ell_1,\ell_2\}$ fills a separate interval of length $\eta>0$.  Pinpointing $x=1/4$ with samples in $\ell_1\cup\ell_2$ yields $100\%$ boundary recall on that crossing while leaving $\ell_3$ (at least $\eta$ of the domain) undiscovered.
\end{proof}

High interior accuracy therefore gives no assurance that thin boundaries are localized, and tracing one boundary accurately gives no assurance that distant regime islands are found.  We observe this three-way separation empirically on the unseen Brusselator in Figure~\ref{fig:brusselator-tradeoff} and Table~\ref{tab:brusselator-holdout}.  Because discovery, mapping, and boundary localization can diverge, we next decompose the full-domain singleton prediction error into its exact failure sources.

\begin{theorem}[Protocol-relative singleton-risk upper bound]
\label{thm:risk-decomposition}
Fix the numerical reference protocol with transition set $\Gamma$.  Define the
full-domain singleton failure probability (requiring both a resolved reference
and a correct singleton prediction $P_{\Atlas}(\theta)=\{R(\theta)\}$) as
\begin{equation}
 q_\mathrm{singleton}=\Prob\!\left[
 R(\theta)=\bot\ \lor\ |P_{\Atlas}(\theta)|\ne1\ \lor\
 P_{\Atlas}(\theta)\ne\{R(\theta)\}\right].
\end{equation}
For any boundary-tube half-width $h>0$, define the boundary tube
$T_h(\Gamma)=\{\theta:d(\theta,\Gamma)\le h\}$.  Let
$q_\mathrm{int}$ denote the wrong-singleton probability outside $T_h(\Gamma)$ on
resolved references, let $q_\mathrm{ref}=\Prob[R(\theta)=\bot]$, and retain
$q_\mathrm{reject}$ and $q_\mathrm{amb}$ from Eqs.~\eqref{eq:q-amb} and~\eqref{eq:q-reject}.  Then
\begin{equation}
 q_\mathrm{singleton}
 \le q_\mathrm{int}+q_\mathrm{ref}+q_\mathrm{reject}+q_\mathrm{amb}
       +\Measure\!\left(T_h(\Gamma)\right),
\end{equation}
and $\Measure(T_h(\Gamma))\le Ch^\alpha$ whenever the boundary tube satisfies
a volume growth bound with constant prefactor $C>0$ and growth exponent $\alpha>0$.
\end{theorem}

\begin{proof}
Every singleton failure falls into at least one of five possibly overlapping events: an unresolved reference ($R(\theta)=\bot$), an empty prediction ($P_{\Atlas}(\theta)=\varnothing$), a multi-label prediction ($|P_{\Atlas}(\theta)|>1$), a wrong singleton outside $T_h(\Gamma)$, or a point falling inside the tube $T_h(\Gamma)$.  Applying a union bound and substituting $\Measure(T_h(\Gamma))\le Ch^\alpha$ yields the inequality without assuming disjointness or independence.
\end{proof}

Theorem~\ref{thm:risk-decomposition} decomposes map error into five measurable terms: interior mistakes ($q_\mathrm{int}$), verifier non-resolution ($q_\mathrm{ref}$), abstention ($q_\mathrm{reject}$), multi-label ambiguity ($q_\mathrm{amb}$), and the boundary-tube measure $\Measure(T_h(\Gamma))$.  This decomposition explains why a map can look accurate in the interior while failing near transitions, and why Figure~\ref{fig:holdout-prediction-sets} and Table~\ref{tab:brusselator-holdout-diagnostics} report abstention and ambiguity alongside coverage.  On a smooth compact codimension-$k$ set (a manifold of dimension $d_\theta-k$, such as a curve in 2D with $k=1$) under bounded sampling density, $\Measure(T_h(\Gamma))=O(h^k)$.  Singularities such as cusps, self-crossings, or stacked Arnold tongues can alter the growth exponent $\alpha$.  Shrinking that boundary-tube error requires contracting transition brackets without losing confirmed endpoints during box splits, which our third result guarantees.

\begin{lemma}[Persistence and midpoint contraction]
\label{lem:witness-contraction}
Let $w_0=[\theta^-_0,\theta^+_0]$ denote the closed line segment connecting two
corroborated opposite-label endpoints $\theta^-_0$ and $\theta^+_0$.  In
normalized box coordinates $[0,1]^{d_\theta}$, define bracket width by
$\operatorname{width}(w_k)=\|\theta^+_k-\theta^-_k\|_2$ for
$w_k=[\theta^-_k,\theta^+_k]$.  After $k$ midpoint bisections in which each
corroborated midpoint matches one of the two endpoint labels, the retained
bracket $w_k$ satisfies
\begin{equation}
 \operatorname{width}(w_k)=2^{-k}\operatorname{width}(w_0).
\end{equation}
Whenever $\Gamma\cap w_k\ne\varnothing$ (for instance, when labels track a
continuous scalar diagnostic with opposite signs on the endpoints of $w_k$), its
midpoint $m_k$ satisfies $d(m_k,\Gamma)\le 2^{-k-1}\operatorname{width}(w_0)$.
Splitting any cell in $\Atlas$ leaves the witness count in
$\WitnessLedger$ unchanged.
\end{lemma}

\begin{proof}
Because each corroborated midpoint matches one endpoint, replacing that matching endpoint with the midpoint halves the Euclidean segment length at each step by induction.  Any boundary point inside $w_k$ therefore lies within half of $\operatorname{width}(w_k)$ of the midpoint $m_k$.  Because $\WitnessLedger$ stores witness brackets independently of the box tree $\Atlas$, bisecting a cell in $\Atlas$ never alters or deletes records from $\WitnessLedger$.
\end{proof}

Each resolved midpoint check halves bracket width and doubles spatial resolution along the chord, while keeping confirmed brackets intact during cell subdivision.  We verify this persistent contraction across \IndependentEvidenceEvaluations{} confirmatory evaluations in Subsection~\ref{sec:confirmatory-witness-suite} and Figure~\ref{fig:independent-transition-evidence}.

\subsection{Holdout Confidence Bounds and Local Boundary Guarantees}
\label{sec:mass-bounds}

Once mapping finishes, we freeze $(\Atlas,\WitnessLedger)$ so no further updates occur.  We then draw $n$ fresh independent reference points $X_1,\ldots,X_n\overset{\mathrm{iid}}{\sim}\Measure$ and run the high-fidelity verifier on each one.  Every point that fails to resolve or reveals a regime family missing from $D_{\Atlas}$ counts conservatively as a failure ($F$ failures in total).

\paragraph{Exact binomial mass bound.}
Let $q$ be the true probability under $\Measure$ of hitting an unresolved or undiscovered point.  Inverting the exact finite-sample upper binomial tail (the Clopper-Pearson bound, which requires no normal approximation)~\citep{clopper1934confidence} gives
\begin{equation}
 \label{eq:mass-cp}
 U_\delta =
 \begin{cases}
 1, & F=n,\\
 \operatorname{Beta}^{-1}(1-\delta;F+1,n-F),&F<n,
 \end{cases}
\end{equation}
where $\operatorname{Beta}^{-1}(1-\delta;\alpha,\beta)$ is the $(1-\delta)$-quantile of the Beta distribution with shape parameters $\alpha,\beta>0$, and $\delta\in(0,1)$ sets the confidence level $1-\delta$ (here $\delta=0.05$ for 95\% confidence).  Thus $\Prob(q\le U_\delta)\ge 1-\delta$ whenever fresh i.i.d.\ draws evaluate a frozen atlas once.  Applying Eq.~\eqref{eq:mass-cp} with $q=q_\mathrm{novel}$ (discovery failures) yields $U_\mathrm{novel}$, and applying it with $q=q_\mathrm{map}$ (local cell misses) yields $U_\mathrm{map}$.  The complement $1-U_\delta$ gives a conservative lower bound on the domain volume mapped reliably, and counting unresolved draws as misses prevents solver failures from inflating coverage.  When all $n$ held-out points resolve inside $D_{\Atlas}$ ($F=0$), Eq.~\eqref{eq:mass-cp} reduces to
\begin{equation}
 \label{eq:zero-failure}
 U_\delta=1-\delta^{1/n},
 \qquad
 n\ge \left\lceil\frac{\log\delta}{\log(1-\varepsilon)}\right\rceil
\end{equation}
for certifying $q\le\varepsilon$ at confidence $1-\delta$, where $\varepsilon\in(0,1)$ is the target failure-rate threshold.

\begin{remark}
Because $U_\delta$ measures probability mass under $\Measure$, zero-volume bifurcation curves, behavior outside $\ThetaSpace$, and dynamics emerging past $T_{\max}$ require separate geometric or analytical tools.
\end{remark}

We compute $U_\delta$ separately on each frozen seed atlas from $4{,}096$ fresh uniform draws ($64$ deterministic shards $\times$ $64$ draws, isolated from the fixed $64\times 64$ driven-FHN lattice in Figure~\ref{fig:linked-atlas}) and report across-seed means with cluster-bootstrap intervals.  Repeatedly peeking at the holdout during training would break this fixed-sample bound and require fresh draws or time-uniform confidence sequences~\citep{howard2021confidence}.

\begin{figure}[tp]
\centering
\includegraphics[width=\linewidth]{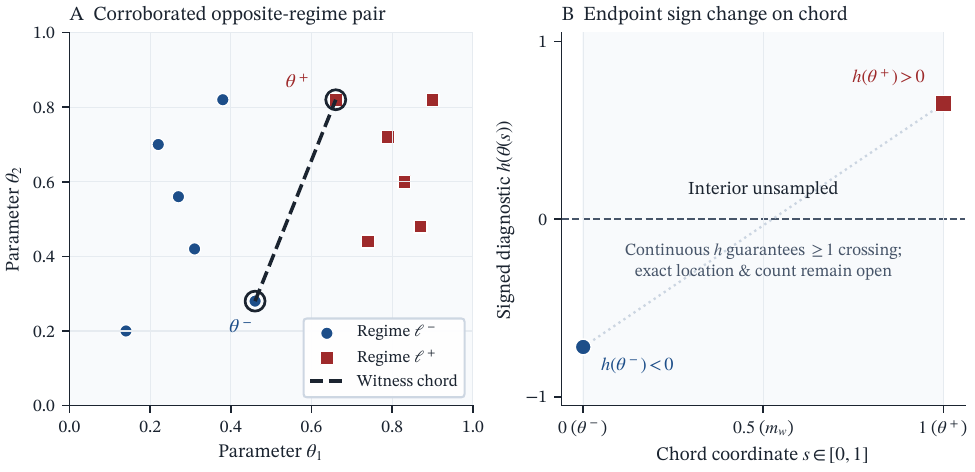}
\caption{\textbf{Each corroborated midpoint check halves a boundary bracket while preserving prior evidence \citep{kapela2021capd}.}  \textbf{Panel~A (parameter chord):} a 1D line segment $\theta(s)=(1-s)\theta^-+s\theta^+$ ($s\in[0,1]$) connects two confirmed opposite-regime endpoints $\theta^-$ and $\theta^+$.  \textbf{Panel~B (signed diagnostic):} suppose labels track the sign of a continuous finite-horizon signed scalar score $h(\theta(s))$ (distinct from the observation map $h(\cdot)$ in Eq.~\eqref{eq:simulator}) with opposite endpoint signs $h(\theta^-)<0<h(\theta^+)$.  By the intermediate value theorem, at least one zero crossing must lie in $(0,1)$.  After $k$ resolved midpoint halvings, the bracket shrinks to width $2^{-k}$ in chord coordinate $s$, placing its midpoint within $2^{-(k+1)}$ of a crossing (and of the unique crossing when only one root lies in $(0,1)$).  If a midpoint check fails to resolve, the current bracket stays intact.}
\label{fig:local-transition-witness}
\end{figure}

\begin{figure}[tp]
\centering
\includegraphics[width=\linewidth]{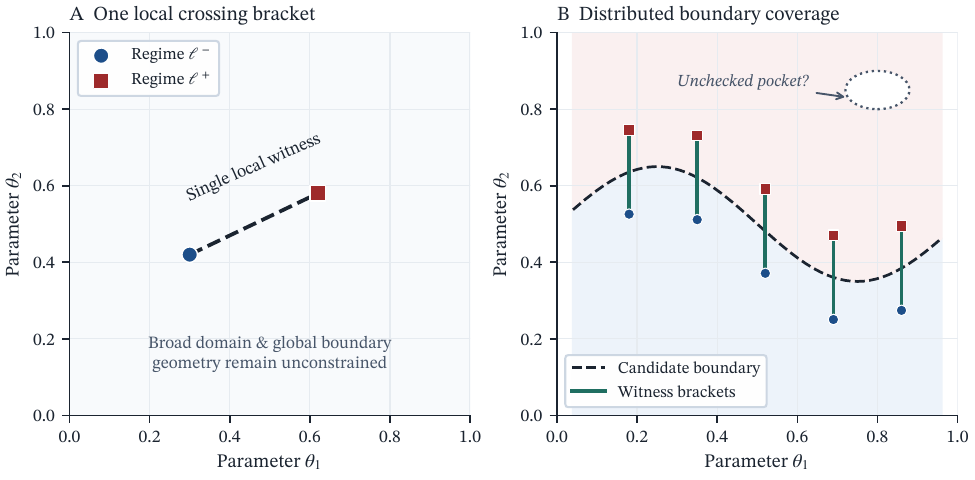}
\caption{\textbf{Local chord brackets localize individual crossings accurately, yet cannot certify global boundary topology on their own.}  \textbf{Panel~A (single local witness):} one opposite-label witness anchors a local crossing along its chord while leaving the rest of the parameter domain $\ThetaSpace$ unsampled.  \textbf{Panel~B (global limits):} distributing witnesses along a curve anchors verified crossing spans (solid segments), while unsampled gaps between them (dashed curves) leave global smoothness and connectivity unverified.  An isolated regime pocket (dotted loop) can also sit undetected between coarse samples~\citep{vankreveld1997contour}.  Likewise, a folded regime tongue can cross a single parameter chord multiple times, as observed on Driven-FHN chord~12 in Subsection~\ref{sec:boundary-interpolation}.}
\label{fig:atlas-boundary-coverage}
\end{figure}

\paragraph{Scope of local boundary brackets.}
Evaluating Eq.~\eqref{eq:boundary-metrics} (paired with an eight-nearest-neighbor proxy when no closed-form curve exists; Appendix~\ref{app:evaluation}) alongside conditional precision and box width prevents one oversized mixed box from appearing to localize a curve accurately.  Figures~\ref{fig:local-transition-witness} and~\ref{fig:atlas-boundary-coverage} summarize what a local chord bracket guarantees and which global properties, such as overall curve connectivity or isolated pockets, remain open~\citep{vankreveld1997contour}.

\section{Budgeted Evidence Atlas}
\label{sec:budgeted-evidence-atlas}

Section~\ref{sec:problem-formulation} defined the two-part atlas $(\Atlas,\WitnessLedger)$ and its evaluation objectives.  We now specify how \qcprism{} Atlas builds $(\Atlas,\WitnessLedger)$ under a fixed simulation budget by closing the active feedback loop of Figure~\ref{fig:primal-dual-interactome} (Stages~6A, 6B, and~7).  Starting from a shared 16-point Sobol pilot, each iteration updates an adaptive box tree and a permanent witness ledger from trajectory diagnostics.  We then allocate the next evaluation to whichever action (screening, corroboration, or bracket bisection) offers the highest expected gain per measured wall-clock second.  Subsections~\ref{sec:adaptive-partition} through~\ref{sec:budgets-costs} detail each component and assemble the complete loop in Algorithm~\ref{alg:atlas}.

\subsection{Adaptive Box Partition and Sample History}
\label{sec:adaptive-partition}

Budgeted Evidence Atlas maintains two coupled records: an adaptive partition of parameter boxes for regime interiors and a persistent boundary ledger that retains every confirmed transition.  To explore $\ThetaSpace$ without repeating queries, the algorithm tracks a six-part state at iteration $t$:
\begin{equation}
  \label{eq:maintenance-state}
  \mathcal M_t =
  \bigl(\mathcal X_{\mathrm{vis}}^{(t)},\,
  \mathcal X_{\mathrm{rem}}^{(t)},\,
  \Atlas_t,\,
  \mathcal P_{\mathrm{pend}}^{(t)},\,
  \WitnessLedger_t,\,
  \mathcal H_{\mathrm{cost}}^{(t)}\bigr),
\end{equation}
whose six components are defined as follows:
\begin{itemize}
\item \textbf{Visited and unvisited pools ($\mathcal X_{\mathrm{vis}}^{(t)}, \mathcal X_{\mathrm{rem}}^{(t)}$):} Let $\mathcal X_{\mathrm{pool}}\subset\ThetaSpace$ denote a pre-generated scrambled Sobol candidate pool~\citep{owen1997scrambled}, and let $\mathcal X_{\mathrm{vis}}^{(t)}$ record all parameter vectors tested through step $t$ (indexed to 14 decimal places).  Because scrambled Sobol points exhibit lower discrepancy than uniform random draws, new screens select only from the remaining unvisited pool $\mathcal X_{\mathrm{rem}}^{(t)}=\mathcal X_{\mathrm{pool}}\setminus\mathcal X_{\mathrm{vis}}^{(t)}$.
\item \textbf{Adaptive box tree ($\Atlas_t=\{C_j\}_{j=1}^{J_t}$):} The partition contains $J_t$ leaf cells and starts as one normalized root box $[0,1]^{d_\theta}$ (half-open intervals with an inclusive upper edge; Figure~\ref{fig:brusselator-discovery}).  Each leaf cell $C_j$ stores
\[
  C_j=\bigl([\ell_{C_j},u_{C_j}],\,d_j,\,\mathrm{status}_j,\,
  \widehat L_j^{\mathrm{prov}},\,L_j^{\mathrm{acc}},\,
  U_j,\,n_j,\,\mathrm{id}_j\bigr).
\]
Here $[\ell_{C_j},u_{C_j}]$ gives the lower and upper coordinate corners of $C_j$, $d_j\le 10$ is its tree depth, and $\mathrm{status}_j$ is \emph{unresolved}, \emph{predicted interior}, or \emph{mixed-label}.  The remaining fields track provisional family labels $\widehat L_j^{\mathrm{prov}}$, corroborated exact labels $L_j^{\mathrm{acc}}$, mean surrogate uncertainty $U_j$, sample count $n_j$, and evidence IDs $\mathrm{id}_j$.  Let $L_j^{\mathrm{res}}$ denote the set of distinct resolved labels (screened or corroborated) inside $C_j$.  Once $C_j$ holds $n_j\ge 4$ points and $|L_j^{\mathrm{res}}|\ge 2$ resolved labels, it bisects along its longest coordinate axis.  To stay conservative, \emph{mixed-label} status still requires at least two corroborated labels ($|L_j^{\mathrm{acc}}|\ge 2$).  Because splitting a box can separate opposite-label endpoints into different children (Figure~\ref{fig:method-overview}B), permanent boundary brackets reside in $\WitnessLedger_t$ rather than leaf boxes alone.  Once a cell leaves the unresolved state, Atlas gain lowers its weight from $w(C_j)=1$ to $1/4$, whereas Budgeted Evidence weights screening by the indicator $\mathbf{1}\{C_j\text{ unresolved}\}$ (Appendix~\ref{app:algorithms}).
\item \textbf{Pending queue, witness ledger, and cost memory ($\mathcal P_{\mathrm{pend}}^{(t)}, \WitnessLedger_t, \mathcal H_{\mathrm{cost}}^{(t)}$):} The queue $\mathcal P_{\mathrm{pend}}^{(t)}$ holds screened points awaiting corroboration, $\WitnessLedger_t$ stores the permanent boundary-witness forest (Subsection~\ref{sec:witness-ledger}), and $\mathcal H_{\mathrm{cost}}^{(t)}$ tracks rolling 32-call median wall times for each action.
\end{itemize}

\subsection{Virtual Sensors and Screening}
\label{sec:virtual-sensors}

To populate the box tree $\Atlas_t$ and pending queue $\mathcal P_{\mathrm{pend}}^{(t)}$ from raw trajectories, every simulation passes through nine trajectory diagnostics (``virtual sensors'') $\mathbf s(\theta)$ (exact formulas in Appendix~\ref{app:diagnostics}):
\begin{enumerate}
\item \textbf{Rest sensors:} terminal vector-field speed $\|f(z_T)\|_2$ at terminal state $z_T$ and median tail speed $v_{\mathrm{tail}}$, testing convergence to a stationary equilibrium.
\item \textbf{Local stability:} local Jacobian spectral abscissa $\alpha_T=\max\operatorname{Re}\lambda(J_T)$, where $J_T$ is the local Jacobian matrix at $z_T$ and $\lambda(J_T)$ denotes its eigenvalues, indicating whether small perturbations grow ($\alpha_T>0$) or decay ($\alpha_T<0$) near equilibria.
\item \textbf{Periodicity:} post-burn-in amplitude $A_{\mathrm{tail}}$ and return error $e_{\mathrm{return}}$ across a Poincar\'e section (a transverse hypersurface crossed in one direction) or stroboscopic return map.
\item \textbf{Phase locking and synchrony:} subharmonic lock period $q\in\{1,\ldots,16\}$ and coupled-unit root-mean-square (RMS) synchronization error $e_{\mathrm{sync}}$.
\item \textbf{Chaos and transient guards:} detrended spectral entropy $H_{\mathrm{spec}}$ (low for periodic orbits, high for irregular motion) paired with a guarded $0\text{--}1$ chaos test~\citep{gottwald2009implementation,toker2020detectingchaos}.  The $0\text{--}1$ test returns values near $0$ for regular motion and near $1$ for chaos.  To avoid oversampling bias, we downsample the series by repeatedly halving its sampling rate until its range-to-mean-increment ratio is at most $10$.  Together, these nine virtual sensors populate $\mathbf s(\theta)$ during screening and corroboration.  During high-fidelity corroboration, we pair them with a variational finite-time Lyapunov exponent $\widehat\lambda_{\max}$ (from tangent perturbations) and $4T_a$ horizon checks to separate brief transients from chaos persisting up to $T_{\max}=4T_a$~\citep{kuznetsov2020lorenz,valle2025transientchaos}.
\end{enumerate}

We scale all sensor readings by each system's natural state and time units before fitting surrogates.  Whenever a solver fails, residuals stay large, recurrences are sparse, or chaos tests conflict, the verifier outputs explicit unresolved ($\bot$) instead of guessing.  We also enforce a topological admissibility check from the Poincar\'e-Bendixson theorem: smooth autonomous planar flows on $\R^2$ admit no chaotic attractors, so any chaos flag on an autonomous 2D ODE is marked unresolved.  Periodically forced 2D oscillators, by contrast, evolve in a three-dimensional extended phase space with forcing phase $\phi\in S^1$, where trajectories can fold into chaos.  This check prevents numerical-stiffness artifacts from being misclassified as chaos.

\subsection{Surrogates and Candidate Scores}
\label{sec:surrogates-scores}

Using the resolved regime labels derived from scaled sensors on all non-unresolved points in $\mathcal X_{\mathrm{vis}}^{(t)}$, we fit a 128-tree random forest to score unvisited candidates in $\mathcal X_{\mathrm{rem}}^{(t)}$.  For each candidate $\theta\in\mathcal X_{\mathrm{rem}}^{(t)}$, the forest outputs class vote fractions $\widehat p(\ell\mid \theta)$, with $\widehat p_{(1)}(\theta)\ge\widehat p_{(2)}(\theta)$ denoting the largest and second-largest vote fractions across classes.  From these votes we compute Shannon entropy $H\{\widehat p(\ell\mid \theta)\}$ (overall tree disagreement) and the top-two margin $\widehat p_\partial(\theta)=1-\widehat p_{(1)}(\theta)+\widehat p_{(2)}(\theta)$ (how close the top two classes are to a tie).  As a smooth boundary comparator, we also fit an independent one-versus-rest radial-basis-function (RBF) Gaussian process (GP) with fixed length scale $\ell=0.2$~\citep{rasmussen2006gpml} (Appendix~\ref{app:algorithms}).  Inside leaf box $C(\theta)\in\Atlas_t$, the scalarized Atlas-gain score is
\begin{equation}
 \label{eq:atlas-gain-score}
 a_\mathrm{atlas}(\theta)=
 \frac{\Measure(C(\theta))\,w(C(\theta))}
 {\widehat c(\theta)}
 \left[
 H\{\widehat p(\ell\mid \theta)\}
 +\widehat p_{\partial}(\theta)
 \right],
\end{equation}
where $\Measure(C(\theta))$ is the box volume, $\widehat c(\theta)$ is the estimated evaluation cost (set to $1$ in primary and ablation runs), and $w(C(\theta))=1$ on unresolved boxes ($w(C(\theta))=1/4$ once resolved).  Atlas gain therefore favors large unresolved cells with high class entropy or a narrow top-two margin.

\subsection{Permanent Witness Ledger for Boundary Brackets}
\label{sec:witness-ledger}

While $\Atlas_t$ and the random forest guide interior exploration, the witness ledger $\WitnessLedger_t$ archives confirmed transition crossings independently of box splits.  Each witness $w\in\WitnessLedger_t$ is a structured bracket record:
\[
  w=\bigl(\theta^-,\theta^+,\ell^-,\ell^+,\mathrm{id}^-,\mathrm{id}^+,
  \mathrm{root}_w,\mathrm{parent}_w,d_w,m_w,h_w,\mathrm{state}_w\bigr).
\]
Here $(\theta^-,\theta^+)$ are two corroborated opposite-label endpoints with exact labels $\ell^-\ne\ell^+$ and evidence IDs $(\mathrm{id}^-,\mathrm{id}^+)$.  The lineage fields store the initial bracket ID $\mathrm{root}_w$, the immediate parent bracket ID $\mathrm{parent}_w$, and the bisection depth $d_w$.  Each record also stores the exact midpoint $m_w=\tfrac12(\theta^-+\theta^+)$, the normalized Euclidean width $h_w=\|\theta^+-\theta^-\|_2$, and the bracket status $\mathrm{state}_w$ (\emph{active}, \emph{retired}, \emph{midpoint-already-queried}, or \emph{midpoint-unresolved}; Figures~\ref{fig:method-overview}B,C and~\ref{fig:local-transition-witness}).

Corroborating the midpoint $m_w$ triggers one of three deterministic updates:
\begin{itemize}
\item if the corroborated label at $m_w$ matches $\ell^-$ or $\ell^+$, we retire $w$ and create one active half-width child;
\item if a third confirmed regime appears at $m_w$, we retire $w$ and create two active half-width children $[\theta^-,m_w]$ and $[m_w,\theta^+]$; or
\item if $m_w$ remains unresolved, we set $\mathrm{state}_w$ to \emph{midpoint-unresolved} so both confirmed endpoints remain intact.
\end{itemize}
After every run, an automated check verifies every endpoint label, exact midpoint, width halving, and lineage pointer.  Keeping $\WitnessLedger_t$ separate from $\Atlas_t$ ensures that bisecting boxes never erases confirmed boundary brackets (Lemma~\ref{lem:witness-contraction}).

\subsection{Gain-per-Second Action Selection}
\label{sec:three-actions}

After each query updates $\Atlas_t$, the surrogates, and $\WitnessLedger_t$, Budgeted Evidence chooses the action maximizing expected gain per measured wall-clock second~\citep{chaudhuri2021mfegra}.
\begin{equation}
 \label{eq:three-action-choice}
 a_t^*=\arg\max_{a\in\{\mathrm{screen},\mathrm{corroborate},\mathrm{contract}\}}
 \frac{\widehat g_t(a)}{\widehat c_t(a)}.
\end{equation}
Each numerator $\widehat g_t(a)\in[0,1]$ targets one mapping objective using the $[0,1]$-normalized entropy $\widetilde H$, top-two margin $\widetilde p_\partial$, and surrogate uncertainty $\widetilde U$ (exact formulas in Appendix~\ref{app:algorithms}):
\begin{itemize}
\item \textbf{Screen ($\widehat g_t(\mathrm{screen})$):} scores unvisited candidates $\theta\in\mathcal X_{\mathrm{rem}}^{(t)}$ by
\[
  \operatorname{diam}(C(\theta))\,\mathbf{1}\{C(\theta)\text{ unresolved}\}\,\tfrac12(\widetilde H+\widetilde p_\partial).
\]
Here $\operatorname{diam}(C(\theta))$ is the box Euclidean diameter divided by $\sqrt{d_\theta}$ (the maximum diameter of $[0,1]^{d_\theta}$), whereas Atlas gain in Eq.~\eqref{eq:atlas-gain-score} weights by box volume $\Measure(C(\theta))$.
\item \textbf{Corroborate ($\widehat g_t(\mathrm{corroborate})$):} ranks pending screened points in $\mathcal P_{\mathrm{pend}}^{(t)}$ by the maximum of normalized uncertainty $\widetilde U$, a novel-class indicator, neighbor conflict ($0.9$), and unresolved-box status ($0.75$).
\item \textbf{Contract ($\widehat g_t(\mathrm{contract})$):} targets wide active brackets $w\in\WitnessLedger_t$ whose midpoints retain strong combined probability on $(\ell^-,\ell^+)$, maximizing $\tfrac{h_w}{2\sqrt{d_\theta}}\bigl[\widehat p(\ell^-\mid m_w)+\widehat p(\ell^+\mid m_w)\bigr]$.  Dividing $h_w$ by $\sqrt{d_\theta}$ scales bracket width to $[0,1]$ across parameter dimensions.
\end{itemize}
The denominators $\widehat c_t(a)$ hold rolling median wall times from $\mathcal H_{\mathrm{cost}}^{(t)}$, with \texttt{contract} summing both screening and corroboration durations.  Dividing expected gain by measured wall-clock seconds balances fast interior screening against expensive verification and bracket halving.

\subsection{Comparison Policies and Adaptive Routing}
\label{sec:diagnostic-policies}

To isolate what each piece of Budgeted Evidence contributes (space filling, surrogate uncertainty, witness bisection, and wall-time pricing), we compare it against eight fixed policies and one online adaptive router grouped into three families (Appendix~\ref{app:algorithms}):
\begin{itemize}
\item \textbf{Space-filling baselines:} scrambled Sobol~\citep{owen1997scrambled} and Uniform random sampling.
\item \textbf{Score- and boundary-guided baselines:} scalarized Atlas gain (Eq.~\eqref{eq:atlas-gain-score}), Rare-regime search (prioritizing the least frequently observed class), and fixed-kernel GP boundary search~\citep{gotovos2013levelset}.  We also evaluate Cross-label midpoint refinement (picking the pool point closest to the nearest screened opposite pair), Boundary bracketing (bisecting the widest opposite-label neighbor pair), and Corroboration-aware transition atlas (fixed witness bisection without runtime-normalized three-action pricing).
\item \textbf{Online contextual UCB router:} a linear upper-confidence-bound (LinUCB) bandit~\citep{bietti2021bakeoff} that scores each candidate policy arm $k$ using a seven-feature run-state vector $\psi_t\in\R^7$.  The state $\psi_t$ records budget fraction, unresolved volume, label entropy, mean uncertainty, boundary margin, observation quality, and scaled parameter dimension.  Arm $k$ receives the score
\begin{equation}
 \label{eq:router-ucb}
 U_{t,k}=\frac{\widehat\beta_{t,k}^{\top}\psi_t+
 \alpha\sqrt{\psi_t^{\top}A_{t,k}^{-1}\psi_t}}
 {\widehat c_{t,k}}.
\end{equation}
Here $\widehat\beta_{t,k}$ is arm $k$'s ridge-regression weight vector, $A_{t,k}$ is its regularized feature-precision matrix (so $\sqrt{\psi_t^{\top}A_{t,k}^{-1}\psi_t}$ measures contextual uncertainty with exploration weight $\alpha=0.75$), and $\widehat c_{t,k}$ is arm $k$'s rolling median wall time.  After each step, the router updates $A_{t,k}$ and $\widehat\beta_{t,k}$ from nonnegative gains in resolved volume, mixed cells, and newly confirmed classes (exact updates in Appendix~\ref{app:algorithms}).
\end{itemize}

\subsection{Query, Corroboration, and Runtime Budgets}
\label{sec:budgets-costs}

Returning from these comparator baselines to Budgeted Evidence Atlas, we enforce limits on both high-fidelity query count and measured wall time.  Given a decision budget $B_\mathrm{dec}$ and high-fidelity reserve $\rho_\mathrm{HF}$, at most $B_\mathrm{HF}=\max\{1,\lceil\rho_\mathrm{HF}B_\mathrm{dec}\rceil\}$ corroborations (at baseline horizon $T_a$, extended horizon $4T_a$, and sample count $n_a$; Subsection~\ref{sec:evidence-rules}) may run.  Every query and wall-clock second is logged in the cost vector $\mathbf C=(N_\mathrm{screen},\allowbreak N_\mathrm{HF},\allowbreak T_\mathrm{screen},\allowbreak T_\mathrm{HF},\allowbreak T_\mathrm{select},\allowbreak T_\mathrm{wall})$.  Its six entries record screening count $N_\mathrm{screen}$, high-fidelity corroboration count $N_\mathrm{HF}$, screening time $T_\mathrm{screen}$, corroboration time $T_\mathrm{HF}$, selection overhead $T_\mathrm{select}$, and total wall time $T_\mathrm{wall}$.  During the first three quarters of $B_\mathrm{dec}$, we reserve at least $\lceil B_\mathrm{HF}/4\rceil$ corroboration slots for provisionally novel classes so boundary bisection cannot starve late discoveries.  Algorithm~\ref{alg:atlas} summarizes the full mapping loop (exact quota and gain formulas in Appendix~\ref{app:algorithms}).

\begin{algorithm}[t]
\caption{Budgeted Evidence Atlas}
\label{alg:atlas}
\begin{algorithmic}[1]
\REQUIRE Parameter domain $\ThetaSpace\subset\R^{d_\theta}$ with measure $\Measure$, simulator $(f,h)$, baseline state $z_0$, schedules $(T_s,n_s)$ and $(T_a,4T_a,n_a)$, scrambled Sobol pool $\mathcal X_{\mathrm{pool}}$, budget $B_\mathrm{dec}$, reserve $\rho_\mathrm{HF}$ ($B_\mathrm{HF}=\max\{1,\lceil\rho_\mathrm{HF}B_\mathrm{dec}\rceil\}$)
\ENSURE Frozen partition $\Atlas$, permanent witness ledger $\WitnessLedger$, cost vector $\mathbf C$, and holdout metrics
\STATE Initialize root box $\Atlas_0=\{[0,1]^{d_\theta}\}$, $\mathcal X_{\mathrm{vis}}=\varnothing$, $\mathcal X_{\mathrm{rem}}=\mathcal X_{\mathrm{pool}}$, pending queue $\mathcal P_{\mathrm{pend}}=\varnothing$, ledger $\WitnessLedger=\varnothing$, and cost medians $\mathcal H_{\mathrm{cost}}$
\STATE Run shared 16-point Sobol pilot ($t=1,\ldots,16$): screen each point, run triggered corroborations within $B_\mathrm{HF}$, update $(\mathcal X_{\mathrm{vis}},\mathcal P_{\mathrm{pend}},\Atlas)$, and fit surrogates at $t=17$
\FOR{$t=17,\ldots,B_\mathrm{dec}$}
    \STATE Seed any newly formed nearest-opposite corroborated pairs into $\WitnessLedger$
    \STATE Choose $a_t^*=\arg\max_{a}\widehat g_t(a)/\widehat c_t(a)$ over quota-eligible actions in $\{\mathrm{screen},\mathrm{corroborate},\mathrm{contract}\}$ (defaulting to $\mathrm{screen}$)
    \IF{$a_t^*=\mathrm{corroborate}$}
        \STATE Pop top $\theta_t\in\mathcal P_{\mathrm{pend}}$ and run full-state $(z_0,z_0',T_a,4T_a)$ corroboration
    \ELSIF{$a_t^*=\mathrm{contract}$}
        \STATE Set $\theta_t=m_w=\tfrac12(\theta^-+\theta^+)$ for top active witness $w\in\WitnessLedger$; add $\theta_t$ to $\mathcal X_{\mathrm{vis}}$ and run screen plus $(z_0,z_0',T_a,4T_a)$ corroboration
    \ELSE
        \STATE Screen top $\theta_t\in\mathcal X_{\mathrm{rem}}$ at $(T_s,n_s)$, add $\theta_t$ to $\mathcal X_{\mathrm{vis}}$, and either corroborate immediately on novelty, conflict, unresolved, or scheduled triggers or add non-unresolved screened $\theta_t$ to $\mathcal P_{\mathrm{pend}}$
    \ENDIF
    \STATE On corroboration consensus, store exact label $\widetilde\ell(\theta_t)$; if $a_t^*=\mathrm{contract}$, retire $w$ into one or two half-width children or mark $w$ midpoint-unresolved
    \STATE Update cell $C(\theta_t)\in\Atlas$, lower $w(C)$ to $1/4$ once resolved, and bisect $C$ along its widest axis if $n_C\ge 4$ and $|L_C^\mathrm{res}|\ge 2$ (depth $\le 10$)
    \STATE Append log tuple $e_t$, update $(\mathbf C,\mathcal H_{\mathrm{cost}})$, and refit surrogates every 32 steps
\ENDFOR
\STATE Verify $\WitnessLedger$ lineage, freeze $(\Atlas,\WitnessLedger)$, and evaluate 4,096 fresh uniform holdout draws
\RETURN Frozen $(\Atlas,\WitnessLedger)$, cost vector $\mathbf C$, and holdout metrics
\end{algorithmic}
\end{algorithm}

\section{Benchmarks and Experimental Design}
\label{sec:benchmarks}

Section~\ref{sec:budgeted-evidence-atlas} specified how \qcprism{} Atlas explores parameter space and prices verification actions.  We now evaluate \qcprism{} Atlas and its baselines on eight nonlinear oscillators that test slow transients, narrow phase-locking tongues, multistability, and sharp amplitude jumps.  Seven oscillators form our training suite, while the eighth (the chemical Brusselator) stays hidden until final evaluation.

\subsection{Eight Nonlinear Benchmarks}

\begin{figure*}[p]
\centering
\includegraphics[width=\textwidth]{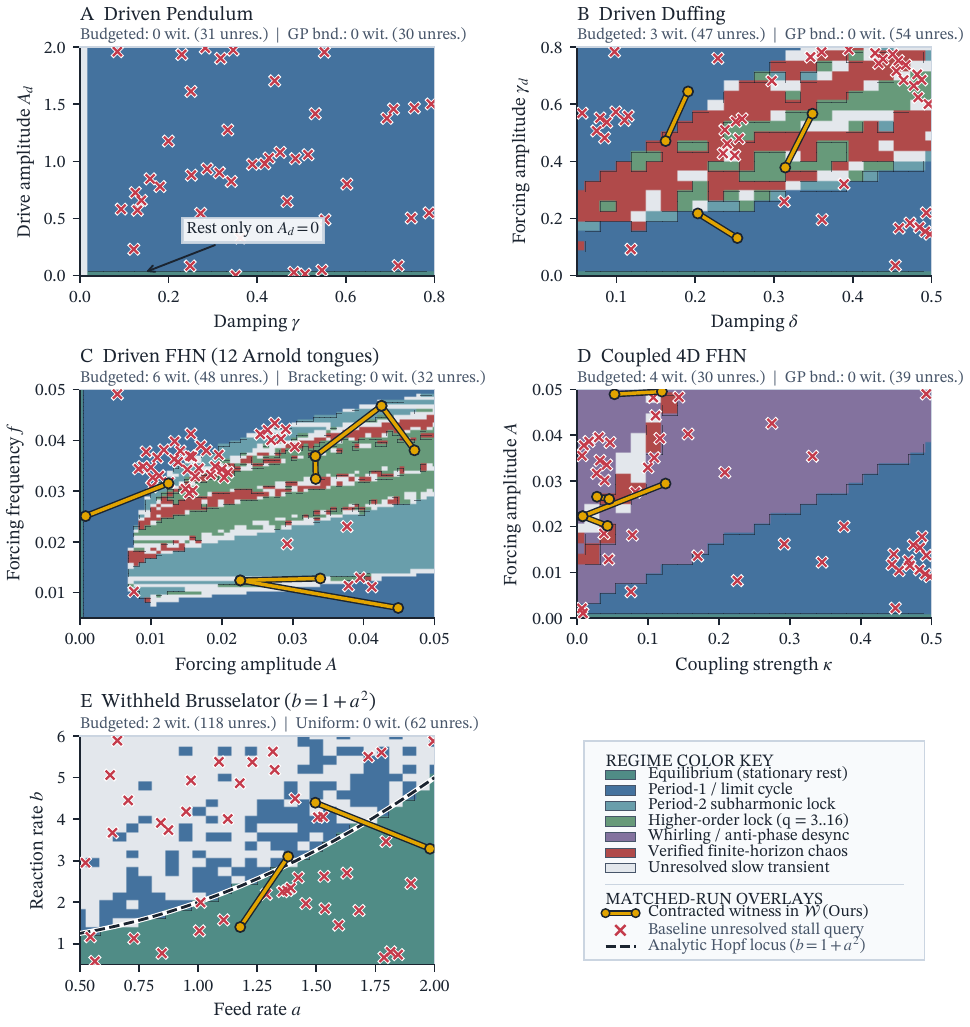}
\caption{\textbf{Two-dimensional corroborated phase maps and baseline failure locations across all five 2D benchmarks \citep{duffing1918,prigogine1968brusselator,hellen2025drivenfhn}.}  Dimensions appear in Table~\ref{tab:benchmark-anatomy} and quantitative comparisons follow in Section~\ref{sec:results}.  \textbf{Panels~A to~E:} background colors show multi-horizon corroborated regimes across Driven Pendulum (callout notes rest confined to the measure-zero $A_d=0$ edge), Driven Duffing, Driven FHN, Coupled 4D FHN, and Withheld Brusselator (dashed Hopf parabola $b=1+a^2$).  Subtitles above each panel report witness and unresolved counts; crimson crosses ($\times$) locate unresolved stalls under matched 128-step baselines ($0$ persistent witnesses), while gold-and-charcoal segments show contracted witnesses retained in $\WitnessLedger$ by Budgeted Evidence ($10\%$ reserve).  The bottom-right key defines all regime colors and overlays.}
\label{fig:multisystem-gallery}
\end{figure*}

\begin{figure*}[tp]
\centering
\includegraphics[width=\textwidth]{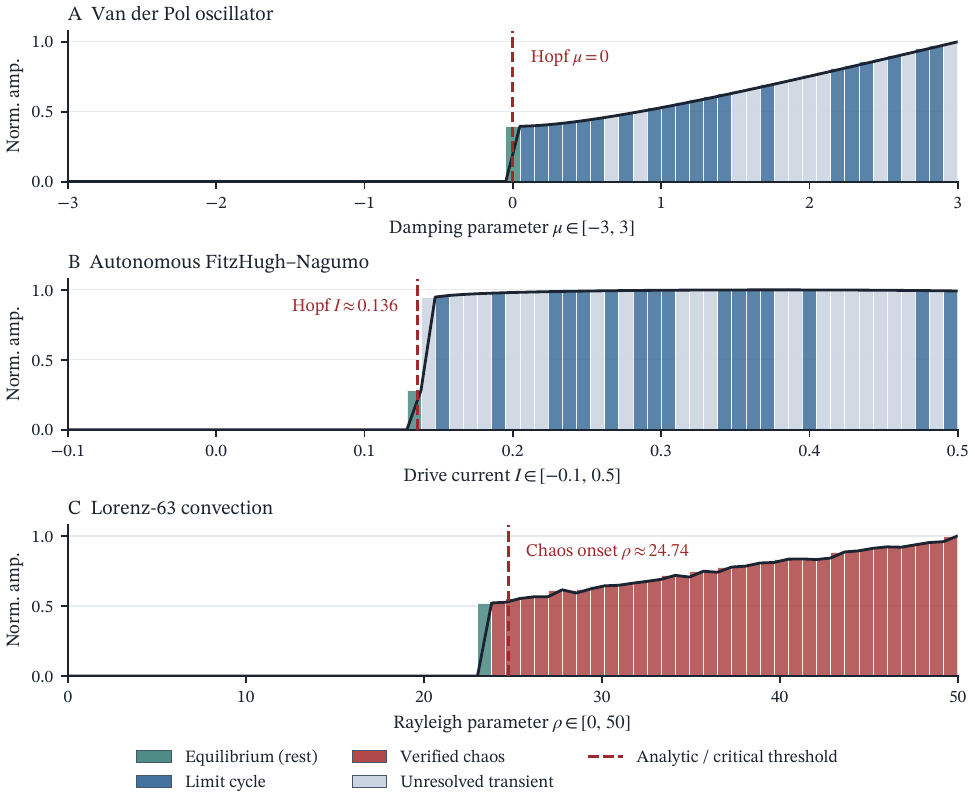}
\caption{\textbf{One-dimensional bifurcation amplitude profiles and critical thresholds across our three 1D benchmark controls \citep{vanderpol1926,fitzhugh1961,lorenz1963}.}  Normalized oscillation amplitude (black curves) and multi-horizon corroborated regime bars across \textbf{Panel~A} (planar Van der Pol, $\mu\in[-3,3]$, Hopf at $\mu=0$), \textbf{Panel~B} (autonomous FitzHugh-Nagumo, $I\in[-0.1,0.5]$, excitable Hopf near $I\approx 0.136$), and \textbf{Panel~C} (Lorenz-63 convection, $\rho\in[0,50]$, strange-attractor onset near $\rho\approx 24.74$).  Crimson dashed verticals mark analytical or critical thresholds; light slate bars highlight slow-relaxation pockets where finite-time checks abstain rather than misclassify.}
\label{fig:multisystem-1d-profiles}
\end{figure*}

\begin{figure*}[tp]
\centering
\includegraphics[width=\textwidth]{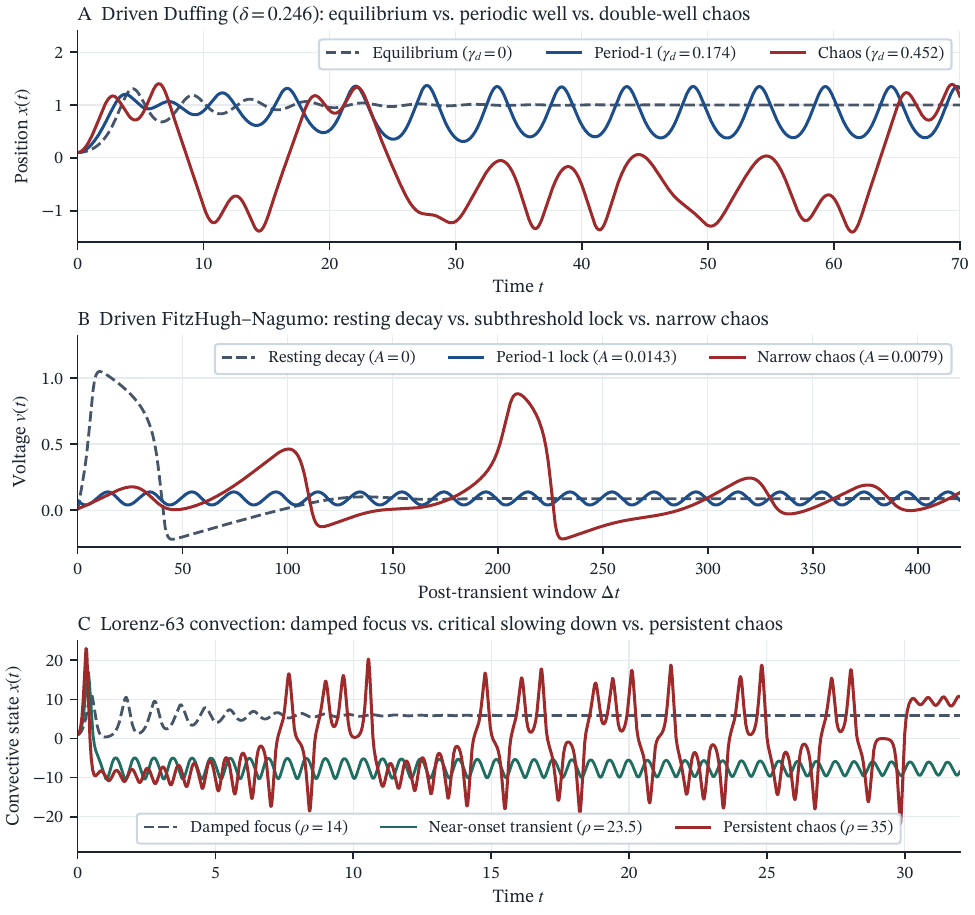}
\caption{\textbf{Representative primal-state waveforms across qualitative regime transitions \citep{duffing1918,lorenz1963,hellen2025drivenfhn}.}  \textbf{Panel~A (Driven Duffing, $\delta=0.246$):} equilibrium rest ($\gamma_d=0$, slate dashed), single-well Period-1 motion ($\gamma_d=0.174$, navy), and cross-well chaos ($\gamma_d=0.452$, crimson).  \textbf{Panel~B (Driven FHN):} resting decay ($A=0$, slate dashed), Period-1 phase lock ($A=0.0143$, navy), and Marker~4 narrow chaos ($A=0.0079$, crimson).  \textbf{Panel~C (Lorenz-63):} damped focus ($\rho=14$, slate dashed), slow near-onset transient ($\rho=23.5$, teal), and persistent strange-attractor chaos ($\rho=35$, crimson).}
\label{fig:multisystem-waveforms}
\end{figure*}

Table~\ref{tab:benchmark-anatomy} and Figures~\ref{fig:multisystem-gallery} through~\ref{fig:multisystem-waveforms} map all eight nonlinear benchmarks across five two-dimensional phase-map domains (Figure~\ref{fig:multisystem-gallery}A--E), three one-dimensional bifurcation slices (Figure~\ref{fig:multisystem-1d-profiles}), and representative primal-state waveforms (Figure~\ref{fig:multisystem-waveforms}; governing equations and schedules in Appendix~\ref{app:systems}).  Rather than assembling an arbitrary testbed, we chose each system to isolate a distinct physical geometry and baseline failure mode:
\begin{itemize}
\item \textbf{Driven pendulum ($d_z=2, d_\theta=2$, Figure~\ref{fig:multisystem-gallery}A):} sweeps damping $\gamma\in[0,0.8]$ and drive amplitude $A_d\in[0,2.0]$ at $g=9.81, \ell=1$.  Resting equilibrium lives strictly on the zero-drive edge ($A_d=0$) against interior libration, with zero rotational cells.  Because no transition crosses the open interior, every policy ties at zero interior witnesses and $0.969$ spatial accuracy, giving a clean edge-only control.
\item \textbf{Driven Duffing oscillator ($d_z=2, d_\theta=2$, Figures~\ref{fig:multisystem-gallery}B and~\ref{fig:multisystem-waveforms}A):} models a forced elastic beam in a double-well potential~\citep{duffing1918}.  It introduces intrawell versus cross-well orbits, $11.7\%$ multi-attractor coexistence across fractal basin borders~\citep{menck2013basin}, and homoclinic chaos (illustrated in Figure~\ref{fig:multisystem-waveforms}A across equilibrium rest, single-well Period-1 motion, and double-well chaos at $\widehat\lambda_{\max}=+0.154$).
\item \textbf{Driven FitzHugh-Nagumo ($d_z=2$ lifted to $\R^2\times S^1$, $d_\theta=2$, Figures~\ref{fig:linked-atlas}, \ref{fig:multisystem-gallery}C, and~\ref{fig:multisystem-waveforms}B):} tests excitable phase locking across twelve classes, from rest and Period~1 to~10 Arnold tongues to narrow chaotic pockets (Figure~\ref{fig:multisystem-waveforms}B).  Unbudgeted boundary rules stall in $100$ to $112$ unresolved border runs with zero retained witnesses, whereas Budgeted Evidence anchors contracted brackets directly across narrow tongue interfaces.
\item \textbf{Coupled four-dimensional FitzHugh-Nagumo ($d_z=4, d_\theta=2$, Figure~\ref{fig:multisystem-gallery}D):} couples two anti-phase-driven neurons across coupling strength $\kappa$ and drive amplitude $A$, probing higher-dimensional synchronization switches under partial channel observation.
\item \textbf{Withheld chemical Brusselator ($d_z=2, d_\theta=2$, Figure~\ref{fig:multisystem-gallery}E):} models autocatalytic chemical oscillations~\citep{prigogine1968brusselator} held out completely during design and tuning.  Its steady state $(a,b/a)$ loses stability along the exact analytical Hopf parabola
\begin{equation}
    b=1+a^2,
\end{equation}
surrounded by a broad critical-slowing-down strip ($\tau_{\mathrm{relax}}\sim 2/|b-1-a^2|$)~\citep{deabreu2026brusselator}.  Space-filling designs map both interiors yet leave $b=1+a^2$ uncontracted, whereas Budgeted Evidence places contracted brackets across the curve.
\item \textbf{Three one-dimensional bifurcation controls (Figures~\ref{fig:multisystem-1d-profiles} and~\ref{fig:multisystem-waveforms}C):} planar Van der Pol ($\mu\in[-3,3]$, Figure~\ref{fig:multisystem-1d-profiles}A) validates our Poincar\'e-Bendixson planar no-chaos guard across $\mu=0$~\citep{vanderpol1926}, while autonomous FHN ($I\in[-0.1,0.5]$, Figure~\ref{fig:multisystem-1d-profiles}B) tests excitable Hopf onset near $I\approx 0.1355$.  Convective Lorenz-63 ($\rho\in[0,50]$, Figures~\ref{fig:multisystem-1d-profiles}C and~\ref{fig:multisystem-waveforms}C) tests pitchfork symmetry breaking at $\rho=1$, transient chaos, and persistent strange-attractor onset near $\rho\approx 24.74$~\citep{lorenz1963}.
\end{itemize}

\begin{table}[t]
\centering
\normalsize
\caption{Primal state dimension $d_z$, searched dual parameter dimension $d_\theta$, and qualitative dynamical phenomena mapped across our seven training systems and the withheld chemical Brusselator ($b=1+a^2$).  Complete equations, domains, and schedules appear in Appendix~\ref{app:systems} (Tables~\ref{tab:system-domains} and~\ref{tab:numerical-schedules}), and all phase maps, bifurcation profiles, and waveforms are plotted in Figures~\ref{fig:linked-atlas}, \ref{fig:multisystem-gallery}--\ref{fig:multisystem-waveforms}, \ref{fig:fhn-verified-regimes}, and~\ref{fig:brusselator-discovery}.}
\label{tab:benchmark-anatomy}
\begin{tabular}{@{}lccp{3.35in}@{}}
\toprule
System & \shortstack[c]{State\\dim.\ $d_z$} & \shortstack[c]{Param.\\dim.\ $d_\theta$} & Scientific phenomenon and baseline mapping difficulty \\
\midrule
Driven pendulum & 2 & 2 & Resting equilibrium ($A_d=0$ edge) vs.\ periodic libration ($A_d>0$); undamped edge ($\gamma=0$) \\
Duffing & 2 & 2 & Forced double-well coexistence ($11.7\%$), subharmonics, and homoclinic chaos \\
Van der Pol & 2 & 1 & Damped rest ($\mu<0$) vs.\ relaxation cycle ($\mu>0$); planar no-chaos guard \\
FHN & 2 & 1 & Autonomous excitable neuron rest-to-spiking Hopf transition ($I\approx 0.1355$) \\
Driven FHN & 2 & 2 & Twelve forced neuron regimes: rest, Period 1--10 Arnold tongues, narrow chaos \\
Coupled FHN & 4 & 2 & Two-neuron anti-phase vs.\ in-phase synchronization under partial sensors \\
Lorenz-63 & 3 & 1 & Convective equilibria, preturbulent transient chaos, and strange attractor \\
Brusselator & 2 & 2 & Withheld autocatalytic chemical Hopf parabola $b=1+a^2$ with slow strip \\
\bottomrule
\end{tabular}
\end{table}

\subsection{Autonomous versus Driven FitzHugh-Nagumo Dynamics}

Our primary and confirmatory mapping suites integrate the polynomial FitzHugh-Nagumo equations introduced in Section~\ref{sec:introduction} (Eqs.~\eqref{eq:intro-fhn-v}--\eqref{eq:intro-fhn-w}), whereas our cross-regime waveform interpolation suite in Subsection~\ref{sec:boundary-interpolation} tests the standard cubic FitzHugh parameterization (both derived and compared in Appendix~\ref{app:systems}).  In Eqs.~\eqref{eq:intro-fhn-v}--\eqref{eq:intro-fhn-w}, the S-shaped cubic voltage nullcline ($\dot v=0$) and linear recovery nullcline ($\dot w=0$) generate resting equilibria, excitable spikes, forcing locks, and chaotic windows~\citep{hodgkin1952quantitative,fitzhugh1961,cebrianlacasa2024sixdecades,hellen2025drivenfhn}.  Without external forcing ($A=0$), steady states $(v^\star,w^\star)$ satisfy $w^\star=(1-v^\star)v^\star(v^\star-a)+I=v^\star/b$, and a Hopf bifurcation occurs where the $2\times 2$ Jacobian trace crosses zero with positive determinant (at $I\approx 0.1355$ inside our autonomous search interval $I\in[-0.1,0.5]$).  Because linearized Jacobian eigenvalues at $(v^\star,w^\star)$ cannot distinguish gradual supercritical limit-cycle growth from abrupt subcritical coexistence between rest and full-amplitude spiking, nonlinear trajectory integration is indispensable.  On the standard cubic FHN parameterization in Subsection~\ref{app:interp-specs}, a positive first Lyapunov coefficient ($a_H > 0$) analytically confirms subcritical onset.

\begin{figure}[tp]
\centering
\includegraphics[width=\linewidth]{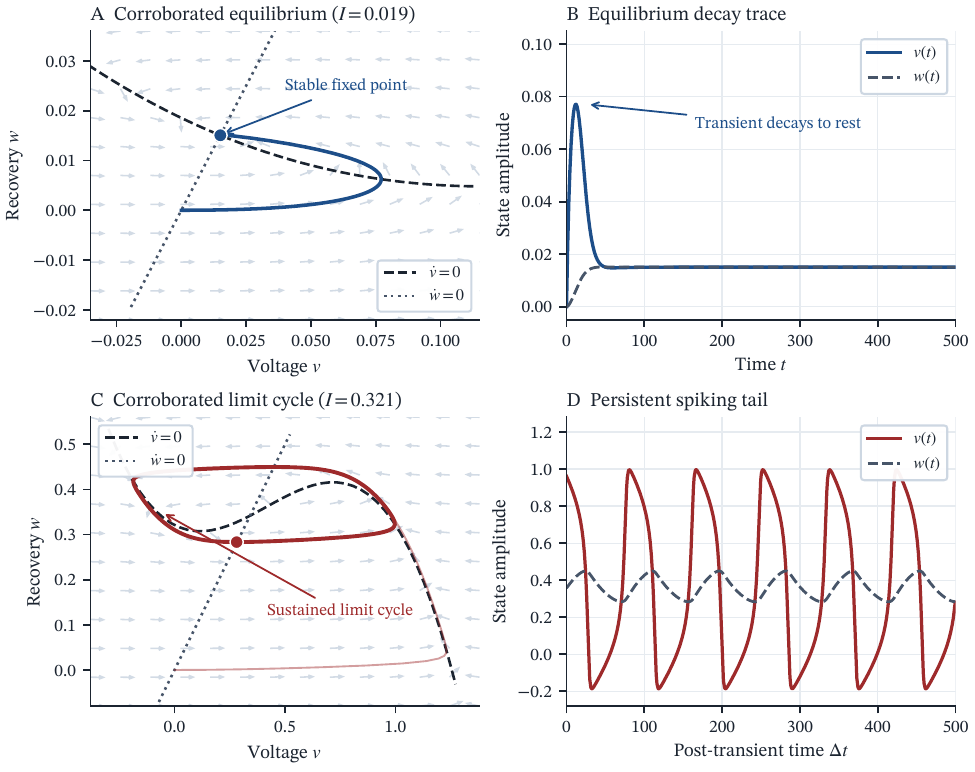}
\caption{\textbf{Corroborated autonomous FHN orbits contrast inward decay to rest against sustained relaxation spiking \citep{fitzhugh1961,nagumo1962,cebrianlacasa2024sixdecades}.}  Each row evaluates the model at the median-current corroborated parameter of its class from the held-out uniform sample.  Left panels (\textbf{A, C}) show phase-plane orbits in $(v,w)$ over the direction field alongside the cubic voltage nullcline ($\dot v=0$, dark charcoal dashed) and linear recovery nullcline ($\dot w=0$, slate dotted), while right panels (\textbf{B, D}) plot voltage $v(t)$ and recovery $w(t)$ (slate dashed) over time.  \textbf{Panels~A and~B (resting equilibrium, $I=0.019$, deep navy):} a single transient excursion settles smoothly onto the stable fixed point on the outer cubic branch.  \textbf{Panels~C and~D (relaxation spiking, $I=0.321$, crimson):} trajectories converge onto a closed relaxation limit cycle and repeating periodic spikes encircling the unstable middle-branch equilibrium.}
\label{fig:fhn-verified-regimes}
\end{figure}

Figure~\ref{fig:fhn-verified-regimes} illustrates the state-space meaning of corroborated labels: rest decays onto a stable focus or node, whereas relaxation spiking orbits an unstable equilibrium.  Mapping these labels across $(A,f)$ in Figure~\ref{fig:linked-atlas} (with the 12-class orbit catalog in Figures~\ref{fig:driven-fhn-phase-gallery-low} through~\ref{fig:driven-fhn-phase-gallery-high}, Appendix~\ref{app:systems}) links each parameter island to a concrete equilibrium, phase lock, or chaotic band, complementing fixed-parameter trajectory networks~\citep{desai2021porthamiltonian,bhardwaj2026phast}.

\subsection{Experimental Protocol and Statistical Evaluation}
\label{sec:experimental-design}

Our empirical study spans four experimental programs (full ledger in Appendix~\ref{app:evaluation}), together with an equation-aware continuation control and standalone auxiliary benchmarks:
\begin{enumerate}
\item \textbf{Primary atlas campaign (\TotalCampaignFamilies{} suites, \TotalDeclaredConfigurations{} runs):} In the core mapping benchmark, \AtlasEvidenceConfigurations{} runs compare the contextual router, Atlas gain, GP boundary, Sobol, and Uniform across seven-system training (\AtlasTrainingRuns{} runs plus \ReferenceRuns{} reference grids), FHN observation stress (\ObservationStressRuns{} runs), and corroboration reserves ($\rho_{\mathrm{HF}}\in\{1\%,2.5\%,10\%\}$; \VerificationAblationRuns{} runs).  The same campaign evaluates the unseen Brusselator holdout (8 seeds; \BrusselatorAtlasRuns{} runs plus \BrusselatorReferenceRuns{} shards), leave-one-system-out (LOSO) pilot selectors, score ablations (\AcquisitionComponentAblationRuns{} plus \AcquisitionComponentReferenceRuns{} runs), verifier stability (\VerifierStabilityRuns{} runs), multistability (\MultistabilityRuns{} runs), and continuation (\ContinuationRuns{} runs).  Another \AuxiliaryConfigurations{} standalone runs evaluate latent forecasting and small marked-index quantum circuits (Appendix~\ref{app:auxiliary}).
\item \textbf{Confirmatory witness suite (\IndependentEvidenceEvaluations{} evaluations):} This suite independently evaluates Budgeted Evidence Atlas and its permanent witness ledger on multi-tongue driven FHN and the unseen Brusselator across $2.5\%$, $5.0\%$, and $10.0\%$ reserves (Subsection~\ref{sec:confirmatory-witness-suite}).
\item \textbf{Head-to-head 2D phase-map baseline suite (800 runs):} Across all five 2D systems (Driven Pendulum, Driven Duffing, Driven FHN, Coupled 4D FHN, and Withheld Brusselator) and 16 seeds, this suite benchmarks 10 executable active-learning policies at matched budget $B=256$ (16-point Sobol pilot and 10\% verification reserve) against $32\times 32$ corroborated reference grids (Subsection~\ref{sec:r2-phase-map-baselines}).
\item \textbf{Cross-regime interpolation suite (1,776 runs):} Over query budgets $B=48, 96, 144, 192$ and 32 seeds on Autonomous FHN, Brusselator, and Driven FHN, this suite runs 912 baseline, 720 chord and branch-split, and 144 identical-mask control evaluations.  Predictions are scored at 320 test points along parameter chords that never overlap training queries, as well as inside narrow 2D collar strips ($\operatorname{dist}(\theta,\Sigma)\le 0.08$) around the transition set $\Sigma$ (Subsection~\ref{sec:boundary-interpolation}).
\end{enumerate}

\paragraph{Pairing, leakage prevention, and resampling.}
Under every matched experimental condition, competing policies share identical tolerances, noise seeds, query caps, reserves, domains, and frozen 4,096-point holdouts (Subsection~\ref{sec:mass-bounds}).  The withheld Brusselator stays excluded from training, pilot scaling, selector fitting, and tuning, while latent-forecasting test trajectories remain disjoint from training and calibration splits.  All 95\% bootstrap intervals cluster at the independent experimental unit (system in seven-system training, design seed in Brusselator and confirmatory runs, and system-seed pair under observation stress; Appendix~\ref{app:evaluation}).  Because the initial seven-system training sweep logged discovered families without point-to-cell maps, spatial map and boundary metrics are scored on the Brusselator holdout, score ablations, and confirmatory suites.

\section{Results}
\label{sec:results}

We present all four experimental programs in sequence: interior-versus-boundary rank reversals in the primary campaign, persistent witness scaling in the confirmatory suite, the 800-run ten-policy baseline comparison, and branch-separated waveform prediction in the cross-regime interpolation suite.

\subsection{Multi-Objective Tradeoffs on the Unseen Brusselator}
\label{sec:interior-boundary-results}

Every mapping policy faces an intrinsic geometric tradeoff.  Space-filling samplers distribute queries evenly across broad interiors, boundary-focused samplers concentrate queries along thin codimension-1 transition curves, and the contextual router adapts between them as domain geometry and sensor noise vary.

\begin{table}[tbp]
\centering
\caption{Regime discovery lower bounds across the seven primary training systems (higher is better, $\uparrow$; means and 95\% bootstrap intervals clustered by system; Figure~\ref{fig:verification-budget}, Subsection~\ref{sec:interior-boundary-results}). Each entry averages per-seed one-sided 95\% Clopper-Pearson lower bounds on the parameter-domain fraction whose regime family enters the discovered set $D_{\Atlas}$, counting unresolved holdouts as misses. Because every policy visits all broad regimes early and saturates near $0.86$, spatial accuracy and boundary recall are separated on the unseen Brusselator holdout (Table~\ref{tab:brusselator-holdout}).}
\label{tab:atlas-training}
{\small
\begin{tabular}{@{}lc@{}}
\toprule
Sampling policy & Regime discovery lower bound ($\uparrow$) \\
\midrule
Adaptive router & 0.863 [0.753, 0.951] \\
Atlas gain & 0.861 [0.757, 0.948] \\
GP boundary & 0.863 [0.755, 0.952] \\
Sobol & 0.864 [0.758, 0.950] \\
Uniform & 0.861 [0.756, 0.952] \\
\bottomrule
\end{tabular}}
\end{table}

Across the seven training systems (Table~\ref{tab:atlas-training}), mean discovered-family lower bounds fall in the \TrainingDiscoveryMassRange{} range ($0.861$ for Atlas gain and Uniform up to $0.864$ for Sobol, with overlapping intervals near $[0.753, 0.952]$).  Once every policy visits each broad interior regime at least once, coarse discovery $D_{\Atlas}$ saturates.  The remaining $\approx 0.14$ shortfall below $1.0$ comes mainly from held-out points that stay unresolved inside slow-relaxation strips (counted as failures in the discovery bound $1 - U_\mathrm{novel}$; Appendix~\ref{app:evaluation}).  Coarse family discovery alone therefore cannot separate interior-filling from boundary-focused policies.  We next examine the withheld Brusselator holdout and component ablations, where complete point-to-cell predictions are saved.

\begin{table}[tbp]
\centering
\caption{Performance on the unseen Brusselator holdout ($n=4{,}096$ test points per seed), pooled across all three observation modes (higher is better in every column, $\uparrow$; means and 95\% seed-clustered bootstrap intervals; Figures~\ref{fig:method-overview}D and~\ref{fig:brusselator-tradeoff}). \textbf{Regime discovery lower bound} estimates the domain fraction whose regime family appears in $D_{\Atlas}$, while \textbf{Spatial map lower bound} estimates the fraction where the local box prediction set $P_{\Atlas}(\theta)$ contains the true family. Both columns average per-seed one-sided 95\% Clopper-Pearson lower bounds, counting abstentions and unresolved holdout draws as misses. \textbf{Resolved-test agreement} evaluates exact-label containment $\widetilde\ell\in L_{C(\theta)}^{\mathrm{acc}}$ solely on resolved holdouts ($\widetilde\ell\ne\bot$), and \textbf{Boundary recall within $0.02$} gives the fraction of $b=1+a^2$ within normalized distance $0.02$ of mixed-label boxes. Full abstention, ambiguity, and box-width diagnostics appear in Table~\ref{tab:brusselator-holdout-diagnostics} (Appendix~\ref{app:extended-tables}).}
\label{tab:brusselator-holdout}
{\footnotesize\setlength{\tabcolsep}{3.5pt}\renewcommand{\arraystretch}{1.14}
\begin{tabularx}{\linewidth}{@{}l*{4}{>{\centering\arraybackslash}X}@{}}
\toprule
Policy & \shortstack[c]{Regime discovery\\lower bound ($\uparrow$)} & \shortstack[c]{Spatial map\\lower bound ($\uparrow$)} & \shortstack[c]{Resolved-test\\agreement ($\uparrow$)} & \shortstack[c]{Boundary recall\\within $0.02$ ($\uparrow$)} \\
\midrule
Adaptive router & 0.547 [0.541, 0.553] & 0.153 [0.131, 0.172] & 0.525 [0.484, 0.561] & 0.032 [0.000, 0.076] \\
Atlas gain & 0.547 [0.541, 0.553] & 0.058 [0.034, 0.079] & 0.518 [0.475, 0.563] & 0.065 [0.026, 0.105] \\
GP boundary & 0.547 [0.541, 0.553] & 0.143 [0.133, 0.152] & 0.495 [0.451, 0.542] & 0.000 [0.000, 0.000] \\
Sobol & 0.547 [0.541, 0.553] & 0.161 [0.149, 0.173] & 0.559 [0.505, 0.617] & 0.000 [0.000, 0.000] \\
Uniform & 0.547 [0.541, 0.553] & 0.166 [0.150, 0.180] & 0.555 [0.501, 0.610] & 0.000 [0.000, 0.000] \\
\bottomrule
\end{tabularx}}
\end{table}

\begin{figure*}[tp]
\centering
\includegraphics[width=\textwidth]{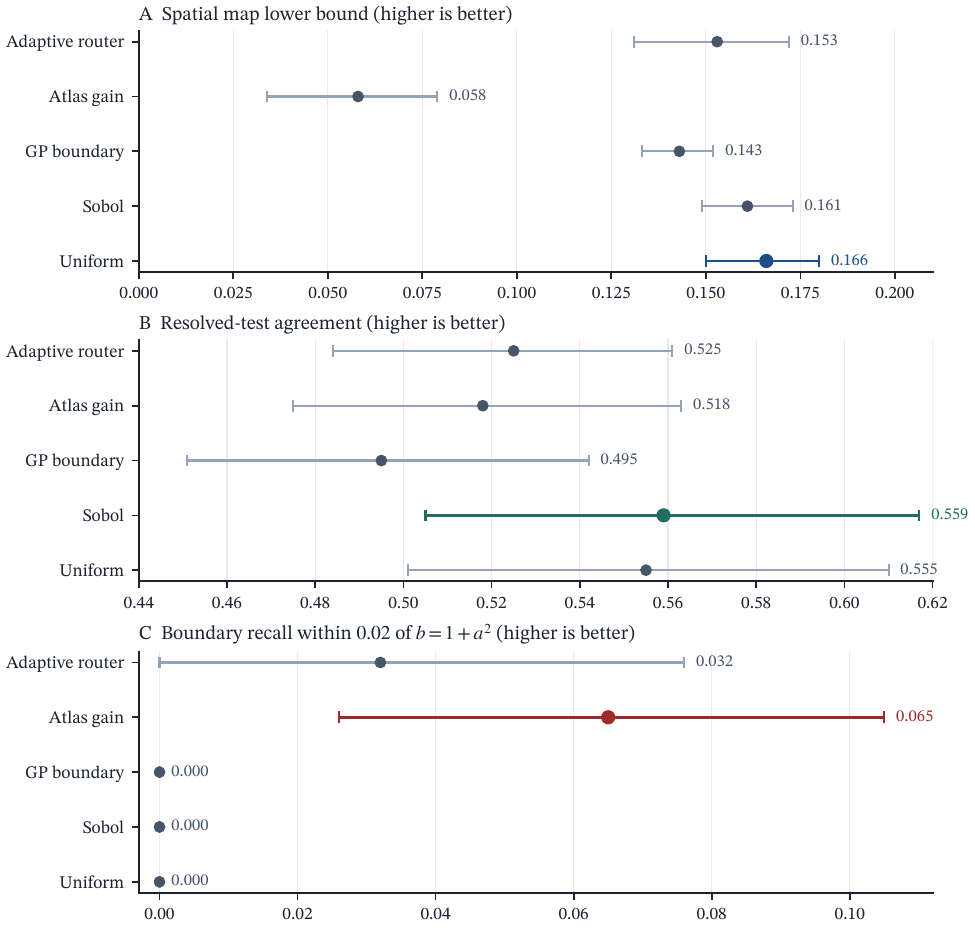}
\caption{\textbf{No single policy dominates all three objectives on the unseen Brusselator holdout \citep{prigogine1968brusselator,deabreu2026brusselator,sadinle2019setvalued}.}  Seed-clustered means and 95\% bootstrap intervals from Tables~\ref{tab:brusselator-holdout} and~\ref{tab:brusselator-holdout-diagnostics} (higher is better in every panel; panel leaders highlighted in accent color).  \textbf{Panel~A (spatial map lower bound):} space-filling Uniform ($0.166$, navy) and Sobol ($0.161$) cover broad interiors, whereas boundary-focused Atlas gain trails at $0.058$.  \textbf{Panel~B (resolved-test agreement):} restricting evaluation to resolved reference points places all five policies between $0.495$ and $0.559$ (Sobol highlighted in teal), ignoring abstention and therefore needing to be read beside Figure~\ref{fig:holdout-prediction-sets}.  \textbf{Panel~C (legacy mixed-cell boundary recall within normalized distance $0.02$ of $b=1+a^2$):} rankings reverse, as Atlas gain ($0.065$, crimson) and Adaptive router ($0.032$) outperform Sobol and Uniform ($0.000$).}
\label{fig:brusselator-tradeoff}
\end{figure*}

\begin{figure}[tp]
\centering
\includegraphics[width=\linewidth]{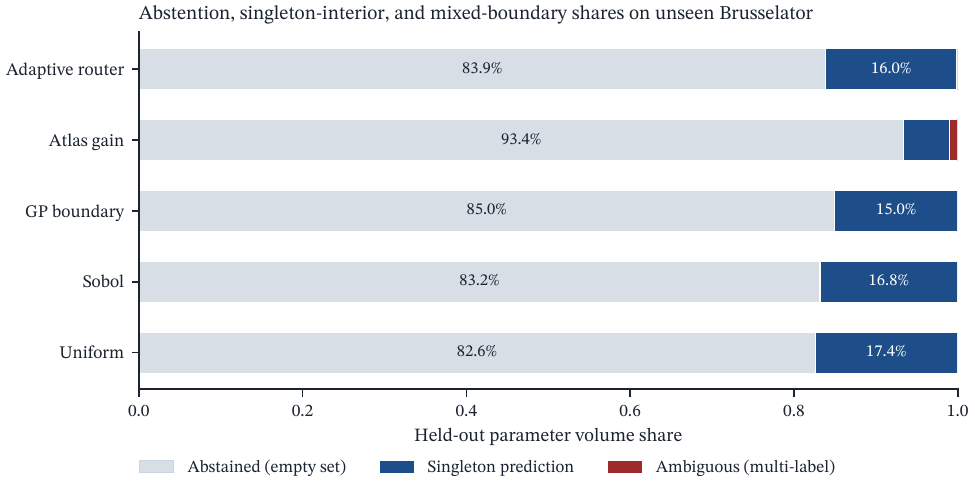}
\caption{\textbf{Boundary-focused Atlas gain abstains on $93.4\%$ of Brusselator volume while concentrating on mixed boundary cells \citep{sadinle2019setvalued,geifman2017selective}.}  Held-out parameter volume is partitioned by frozen prediction-set size $|P_{\Atlas}(\theta)|$ across the five primary policies (Table~\ref{tab:brusselator-holdout-diagnostics}).  Light-slate abstention bars ($|P_{\Atlas}(\theta)|=0$, percentages labeled inside bars) show that Uniform ($82.6\%$) and Sobol ($83.2\%$) abstain least while certifying the largest navy singleton interiors ($|P_{\Atlas}(\theta)|=1$, shares $17.4\%$ and $16.8\%$).  In contrast, Atlas gain abstains on $93.4\%$ of volume while retaining the largest crimson ambiguous mixed-cell band ($|P_{\Atlas}(\theta)|>1$, share $1.0\%$ versus $0.1\%$ for Adaptive router and $0.0\%$ for GP boundary, Sobol, and Uniform).}
\label{fig:holdout-prediction-sets}
\end{figure}

Tables~\ref{tab:brusselator-holdout} and~\ref{tab:brusselator-holdout-diagnostics}, together with Figures~\ref{fig:brusselator-tradeoff} and~\ref{fig:holdout-prediction-sets}, show three structural patterns on the unseen Brusselator holdout, confirming Proposition~\ref{prop:noninterchangeable} and Theorem~\ref{thm:risk-decomposition} empirically.

\paragraph{Critical slowing down near the Hopf curve.}
Every policy attains the identical mean discovery lower bound of $0.547$ $[0.541, 0.553]$.  Both equilibria ($b<1+a^2$) and limit cycles ($b>1+a^2$) are discovered early, yet inside the gray slow-relaxation strip visible in Figure~\ref{fig:multisystem-gallery}E oscillations decay so slowly that trajectories stay undecided within a finite horizon~\citep{prigogine1968brusselator,deabreu2026brusselator}.  Near $b=1+a^2$, the real part of the Jacobian eigenvalue vanishes ($\operatorname{Re}\lambda=(b-1-a^2)/2$), producing \emph{critical slowing down} with relaxation timescale $\tau_{\mathrm{relax}}\sim 2/|b-1-a^2|$~\citep{kuznetsov2023bifurcation}.

Across the eight 4,096-point uniform holdouts at baseline horizon $T_a=400$, the $T_a$-versus-$4T_a$ and perturbed-$z_0$ consensus check resolves 2,228 to 2,353 points per seed (mean 2,292.9, or $56.0\%$).  The remaining 1,803.1 points ($44.0\%$) stay unresolved inside the slow-relaxation strip straddling $b=1+a^2$.  Applying the exact binomial bound in Eq.~\eqref{eq:mass-cp} \citep{clopper1934confidence} caps one-sided 95\% discovery intervals at $0.531$ to $0.562$ per seed (mean $0.547$).  An independent single-trajectory amplitude check without the $4T_a$ consensus filter (512 draws per seed at $T_a=400$; $95.5\%$ resolved) estimates the limit-cycle area fraction at $0.571$ ($0.540$ to $0.644$), near the $0.591$ analytical area above $b=1+a^2$.

\paragraph{Interior coverage and abstention.}
Across all five policies in Table~\ref{tab:brusselator-holdout-diagnostics} (Appendix~\ref{app:extended-tables}), spatial-map lower bounds and abstention shares sum to roughly $0.99$.  Uniform (\BestHoldoutSpatialCoverage{} lower bound, $0.826$ abstention) and Sobol ($0.161$ lower bound, $0.832$ abstention) distribute queries across wide boxes to certify singleton interiors with $0.000$ ambiguity.  Adaptive router ($0.153$ lower bound, $0.839$ abstention, $0.001$ ambiguity) and GP boundary ($0.143$ lower bound, $0.850$ abstention) fall between these extremes.  Atlas gain ($0.058$ lower bound, $0.934$ abstention, $0.010$ ambiguity) abstains on $93.4\%$ of the domain because it concentrates queries inside subdivided boundary cells.  Evaluating only on the $56.0\%$ resolved references removes the slow-strip penalty and places resolved-test agreement within a narrow $0.495$ to \SobolHoldoutLabelAgreement{} band, tracking the $0.571$ limit-cycle majority where coarse boxes overlap $b=1+a^2$.

\paragraph{Boundary-memory loss during box splits.}
Under tight corroboration reserves, Sobol, Uniform, and GP boundary never place two opposite corroborated points inside the same leaf box ($0.000$ boundary found and $0.000$ boundary recall within $0.02$; Table~\ref{tab:brusselator-holdout-diagnostics} in Appendix~\ref{app:extended-tables}).  Atlas gain leads mixed-box availability ($0.375$, the fraction of runs forming at least one mixed-label box) and unconditional boundary recall (\AtlasGainHoldoutLocusInterval{}).  Adaptive router trades recall for higher conditional precision ($0.750$ at smaller max box width $0.129$, versus $0.333$ at width $0.332$ for Atlas gain; unconditional boundary recall \AdaptiveRouterHoldoutLocusInterval{}).  Yet even Atlas gain achieves modest box-level recall ($0.065$) because splitting a mixed cell separates its opposing endpoints into single-label children until fresh corroborations arrive (Figure~\ref{fig:method-overview}B).  This structural loss motivates the permanent witness ledger tested in Subsection~\ref{sec:confirmatory-witness-suite}.

\begin{figure*}[tp]
\centering
\includegraphics[width=\textwidth]{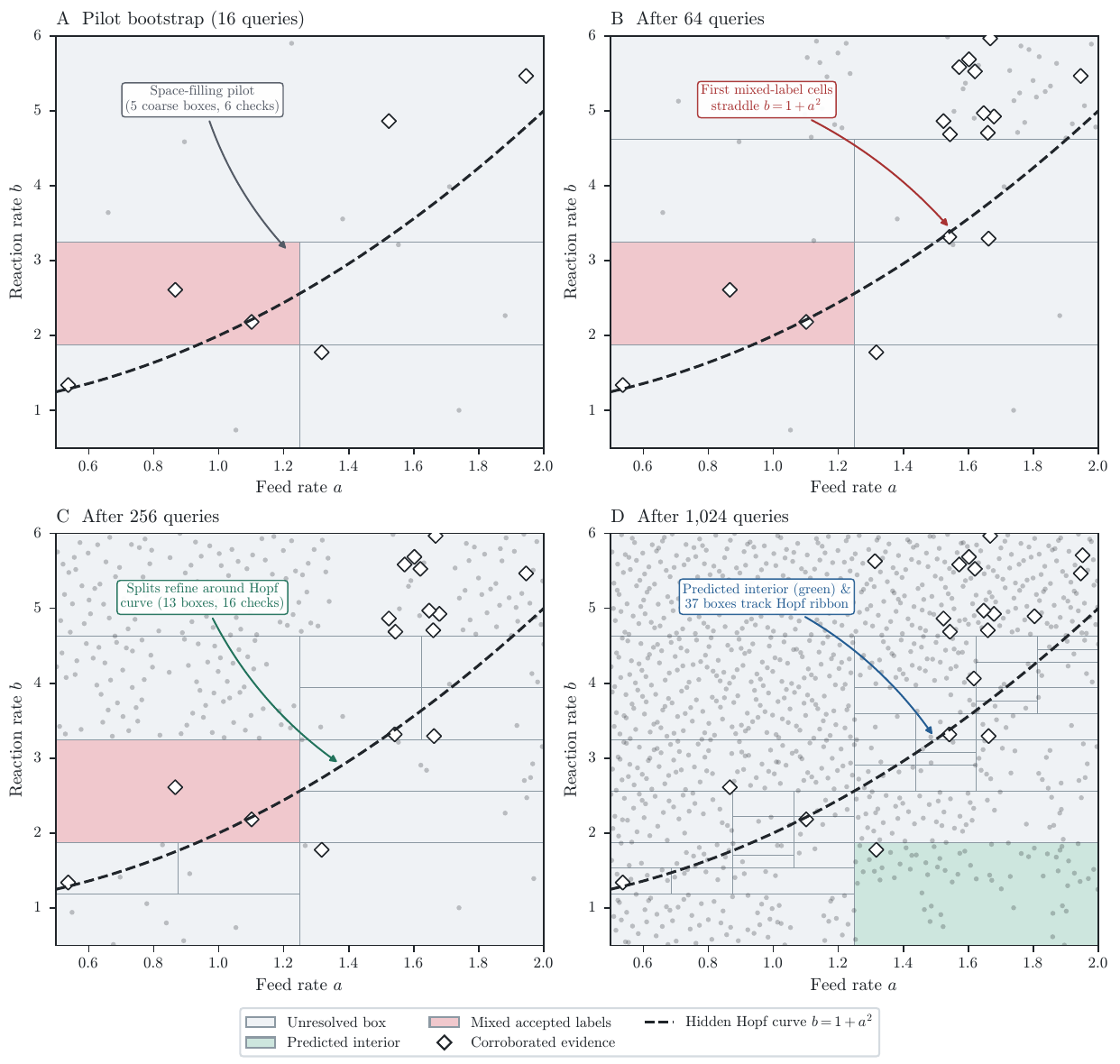}
\caption{\textbf{Atlas gain concentrates refinement along the hidden Hopf curve $b=1+a^2$ early while leaving broad interiors coarse \citep{prigogine1968brusselator,deabreu2026brusselator}.}  Snapshots trace partition evolution on the median-index full-state Brusselator seed (matching the corroboration cadence in Figure~\ref{fig:sampling-timeline}).  \textbf{Panel~A (16 pilot queries):} the space-filling Sobol pilot builds 5 coarse boxes with 6 corroborated checks (gray callout).  \textbf{Panel~B (64 queries):} the first mixed-label cells straddle $b=1+a^2$ (red callout).  \textbf{Panel~C (256 queries):} recursive splits grow to 13 boxes and 16 corroborated checks around the curve (green callout).  \textbf{Panel~D (1,024 queries):} screened gray dots, green predicted-interior cells, corroborated open diamonds, and 37 subdivided boxes trace the dashed Hopf parabola $b=1+a^2$ tightly while broad interiors remain coarse (blue callout).}
\label{fig:brusselator-discovery}
\end{figure*}

\begin{figure}[tp]
\centering
\includegraphics[width=\linewidth]{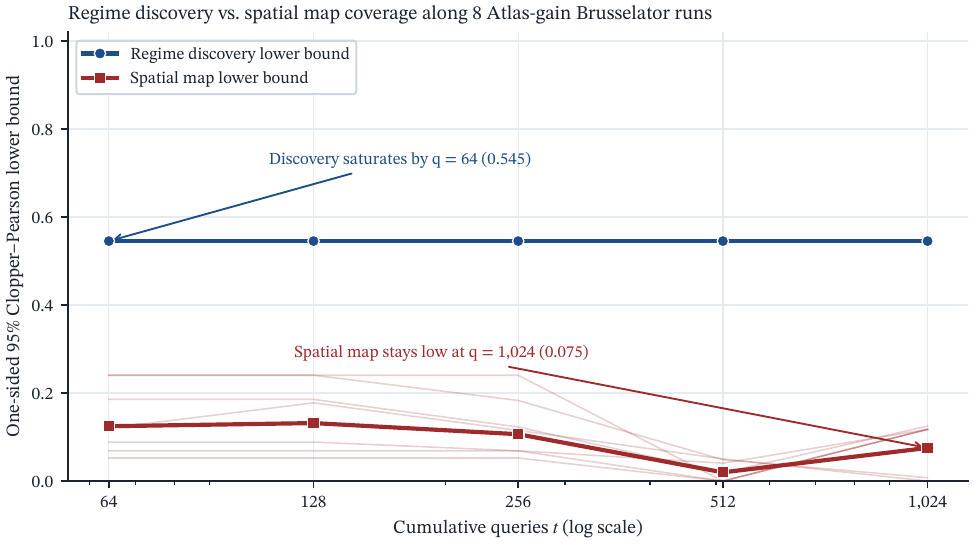}
\caption{\textbf{Under boundary-focused Atlas gain, family discovery saturates by query 64 while interior map coverage stays low as boundary boxes split \citep{clopper1934confidence}.}  Pointwise one-sided 95\% Clopper-Pearson lower bounds are evaluated at fixed query checkpoints across the eight full-state Brusselator holdout seeds (faint lines show individual seeds; bold curves show across-seed means on 4,096 holdout points).  Coarse two-regime discovery (navy curve) stays steady at $0.545$ from query 64 through query 1,024 (consistent with $0.547$ pooled across all three observation modes in Table~\ref{tab:brusselator-holdout}).  The spatial-map lower bound (crimson curve) moves from $0.125$ ($B=64$) and $0.132$ ($B=128$) down to $0.020$ at $B=512$ as fresh child splits briefly abstain near $b=1+a^2$, before recovering to $0.075$ at $B=1{,}024$.}
\label{fig:discovery-map-curves}
\end{figure}

Figures~\ref{fig:brusselator-discovery} and~\ref{fig:discovery-map-curves} trace these sampling dynamics over time, complemented by the log-scale query schedule in Figure~\ref{fig:sampling-timeline} (Appendix~\ref{app:extended-tables}).  Immediately after the shared 16-point Sobol pilot (6 corroborated checks in Figure~\ref{fig:sampling-timeline}), Atlas gain concentrates all remaining queries and 14 active corroborations along $b=1+a^2$ while leaving broad interior rectangles coarse.  Across the eight full-state Brusselator runs under Atlas gain (Figure~\ref{fig:discovery-map-curves}), coarse family discovery remains steady at $0.545$ from query 64 onward (consistent with the $0.547$ mean pooled across all three observation modes in Table~\ref{tab:brusselator-holdout}).  Over those same full-state runs, the spatial-map lower bound spans $0.020$ to $0.132$, dipping to $0.020$ at query 512 as fresh boundary splits await corroboration before recovering to $0.075$ at query 1,024 (versus $0.058$ pooled across all observation modes in Table~\ref{tab:brusselator-holdout}).

\subsection{Observation Noise and Corroboration Reserves}

The holdout results above pooled all three observation modes under one corroboration reserve; we now test how sensor noise and verification budget shift policy rankings.

\begin{figure}[tp]
\centering
\includegraphics[width=\textwidth]{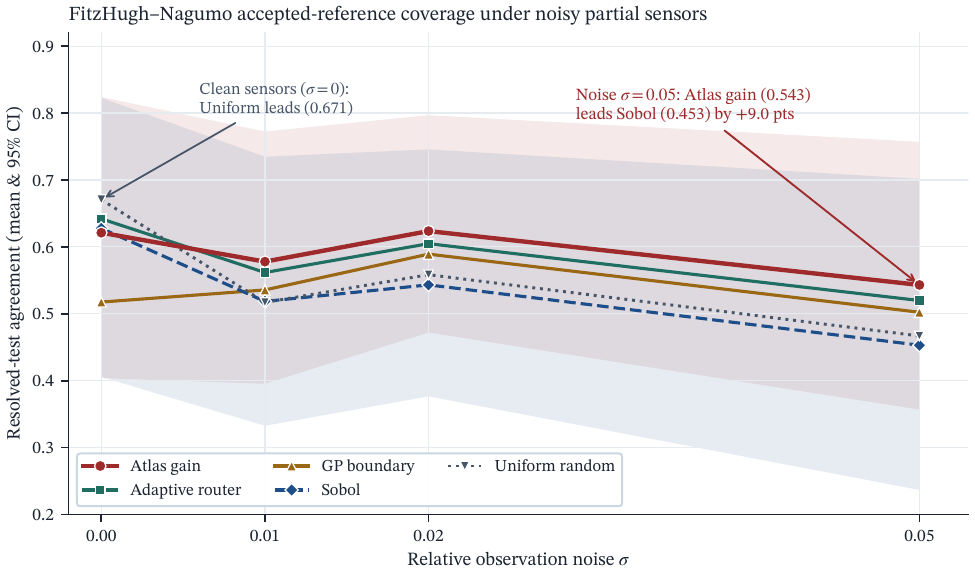}
\caption{\textbf{Rising sensor noise shifts advantage from space-filling rules toward uncertainty-driven policies while corroboration protects $D_{\Atlas}$ \citep{jakeman2025trustworthy}.}  FHN-family partial-observation stress test across Gaussian channel noise standard deviation $\sigma$ (resolved-test agreement averaged over missingness rates $p_{\mathrm{miss}}$; higher is better; shaded 95\% system-seed bootstrap bands shown for Atlas gain and Sobol for visual clarity).  Under clean screens ($\sigma=0$), Uniform random (slate dotted curve) starts highest at $0.671$.  By $\sigma=0.05$, uncertainty-driven Atlas gain (crimson solid curve) leads at $0.543$, opening a $+9.0$-percentage-point margin over Sobol (navy dashed, $0.453$) and outperforming Uniform ($0.467$), Adaptive router (teal, $0.520$), and GP boundary (amber, $0.502$), while full-state corroboration keeps noisy false classes out of $D_{\Atlas}$.}
\label{fig:observation-stress}
\end{figure}

When partial-channel screens are noise-free, space-filling rules resolve regime interiors reliably because single trajectories rarely misclassify deep interior attractors.  As Gaussian observation noise $\sigma$ increases (Figure~\ref{fig:observation-stress}), finite-difference speed and recurrence sensors degrade near transition curves.  Uncertainty-driven policies then gain ground on resolved-test agreement, while corroborated family sets $D_{\Atlas}$ remain uncorrupted because noisy screens cannot enter $D_{\Atlas}$ without a full-state corroboration rerun.

\begin{figure}[tp]
\centering
\includegraphics[width=\textwidth]{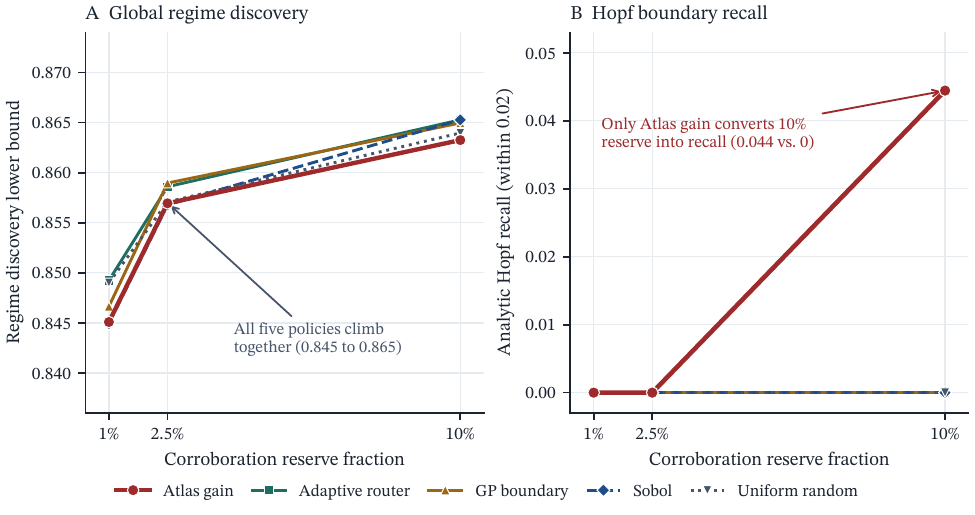}
\caption{\textbf{Larger corroboration reserves increase boundary recall under Atlas gain while raising runtime fourfold \citep{chaudhuri2021mfegra}.}  Sweep of high-fidelity corroboration reserves (\VerificationLowFraction{}, $2.5\%$, and \VerificationHighFraction{}) across all five primary policies (Atlas gain in crimson, Adaptive router in teal, GP boundary in amber, Sobol in navy dashed, and Uniform random in slate dotted).  \textbf{Panel~A (global regime discovery):} all five policies climb together from $0.845$ at $1\%$ to $0.865$ at $10\%$.  \textbf{Panel~B (analytic Hopf recall within normalized distance $0.02$):} only Atlas gain converts the $10\%$ reserve into nonzero boundary recall ($0.044$ versus $0.000$ for the four other policies; resolved-test agreement and wall times in text).}
\label{fig:verification-budget}
\end{figure}

Raising the corroboration reserve from \VerificationLowFraction{} to \VerificationHighFraction{} increases regime-discovery lower bounds modestly (Figure~\ref{fig:verification-budget}A) and lifts policy-mean resolved-test agreement from \VerificationLowLabelRange{} up to \VerificationHighLabelRange{}.  On boundary geometry, peak mixed-box boundary recall reaches \VerificationBestBoundaryRecall{} under Atlas gain (Figure~\ref{fig:verification-budget}B).  That improvement carries a clear runtime cost: simulator wall time increases roughly fourfold from \VerificationLowRuntimeRange{} minutes up to \VerificationHighRuntimeRange{} minutes per run under our multi-horizon, perturbed-start corroboration protocol (Subsection~\ref{sec:evidence-rules}).

\subsection{Ablations, Verifier Stability, and Continuation Controls}

Five diagnostic controls isolate what drives and limits black-box mapping before we evaluate the permanent witness ledger.  First, Table~\ref{tab:selector-controls} (full control and ablation tables appear in Appendix~\ref{app:extended-tables}) tests whether 14 summary features computed from the shared 16-point pilot can reliably select the best policy on an unseen dynamical system.  Performance is measured by regret, meaning how far a selector trails the best single policy on each held-out system.  In leave-one-system-out cross-validation across the seven training systems, ridge regression ($0.023$ regret), fixed training-best ($0.024$), decision trees ($0.027$), and random forests ($0.029$) all outperform uniformly random policy selection ($0.038$).  On the unseen chemical Brusselator, however, cross-physics transfer breaks down.  Linear ridge regression incurs \ExternalRidgeSelectorRegret{} regret (worse than random choice at $0.099$ and random forest at $0.085$), while shallow trees ($0.068$) merely match fixed training-best (\ExternalFixedSelectorRegret{}).  Sixteen pilot queries drawn on mechanical and excitable oscillators cannot anticipate quadratic chemical kinetics and a wide Hopf slow-relaxation strip, giving a clear negative result for naive pilot meta-learning.

\begin{table}[tbp]
\centering
\caption{Equation-aware predictor-corrector continuation along the Brusselator Hopf curve $b-1-a^2=0$ (means and 95\% bootstrap intervals; Figure~\ref{fig:access-routing}, Section~\ref{sec:results}). \textbf{Step acceptance} ($\uparrow$) gives the fraction of accepted Newton steps, \textbf{Evaluations per step} ($\downarrow$) counts vector-field and Jacobian calls per step, and \textbf{90th-percentile error} ($\downarrow$) measures distance to $b=1+a^2$. Because continuation uses explicit governing equations, Jacobians, and branch initialization, it serves as an upper-bound reference rather than a black-box trajectory policy.}
\label{tab:continuation-control}
{\small
\begin{tabular}{@{}lccc@{}}
\toprule
Continuation predictor & Step acceptance ($\uparrow$) & Evaluations per step ($\downarrow$) & 90th-percentile error ($\downarrow$) \\
\midrule
Secant & 1.000 [1.000, 1.000] & 6.7 [6.5, 6.9] & 0.000000 [0.000000, 0.000000] \\
Warm start & 1.000 [1.000, 1.000] & 7.5 [7.3, 7.8] & 0.000000 [0.000000, 0.000000] \\
\bottomrule
\end{tabular}}
\end{table}

Tables~\ref{tab:acquisition-ablation} through~\ref{tab:multistability} (Appendix~\ref{app:extended-tables}) and Table~\ref{tab:continuation-control} isolate four mechanisms that govern black-box regime mapping.

\paragraph{Score-component ablation.}
In Table~\ref{tab:acquisition-ablation}, pure uncertainty terms (\emph{Boundary margin only}, \emph{Entropy only}) and raw volume products (\emph{Volume $\times$ margin}, \emph{Volume $\times$ entropy}) stall inside small noisy pockets where random-forest trees disagree, leaving spatial-map lower bounds at $0.001$ to $0.003$.  Weighting by large unresolved boxes (\emph{Unresolved box volume}, $\Measure(C)w(C)$, combining box volume $\Measure(C)$ with unresolved weight $w(C)\in\{1,1/4\}$) lifts the map lower bound to \UnresolvedAcquisitionSpatialLower{} and boundary recall to \UnresolvedAcquisitionLocusCoverage{}.  Multiplying unresolved volume by uncertainty in the \emph{Full Atlas-gain score} keeps spatial-map coverage (\FullAcquisitionSpatialLower{}) and boundary recall (\FullAcquisitionLocusCoverage{}) balanced while doubling unconditional precision to \FullAcquisitionBoundaryPrecision{} (versus \UnresolvedAcquisitionBoundaryPrecision{} for \emph{Unresolved box volume}).

\paragraph{Verifier sensitivity to solver and horizon.}
Across the three planar autonomous oscillators in Table~\ref{tab:verifier-stability} (Van der Pol, Brusselator, and FHN), swapping Runge-Kutta integrators barely alters labels ($0.996$ to $1.000$ agreement).  Extending the horizon from $T_a$ to $4T_a$, however, drops agreement to \FHNVerifierHorizonAgreement{} on FHN, \BrusselatorVerifierHorizonAgreement{} on Brusselator, and $0.717$ on Van der Pol.  Across those three systems, $0.170$ to \BrusselatorVerifierUnresolved{} of points remain unresolved because slowly decaying oscillations near Hopf curves mimic limit cycles at $T_a$ before damping out by $4T_a$.  Flagging those horizon clashes as unresolved keeps analytical false positives near zero ($0.005$ on Brusselator, $0.000$ on Van der Pol) with zero false negatives.  Chaotic Lorenz-63 reverses this pattern: Lyapunov divergence amplifies solver ($0.849$) and tolerance ($0.777$) differences along individual orbits, yet qualitative attractor agreement between $T_a$ and $4T_a$ reaches $0.989$ because strange-attractor statistics stabilize quickly.

\paragraph{Initial-condition sensitivity and multi-attractor coexistence.}
Sweeping initial states across $[-2,2]^2$ (Table~\ref{tab:multistability}) exposes multi-attractor coexistence at $11.7\%$ of driven Duffing parameters (Figures~\ref{fig:multisystem-gallery}B and~\ref{fig:multisystem-waveforms}A; basin entropy $0.089$, measuring outcome diversity across initial states, with $0.144$ unresolved starts), where intrawell and cross-well orbits compete across fractal basin borders~\citep{duffing1918,menck2013basin}.  On the damped pendulum (Figure~\ref{fig:multisystem-gallery}A), coexistence is $0.000$ ($0.007$ unresolved).  Fixed-$z_0$ atlases are therefore global only when one attractor dominates, and otherwise form well-defined slices conditioned on $z_0$.

\paragraph{Equation-aware continuation benchmark.}
Supplying a predictor-corrector continuation solver with the Brusselator steady state $(a,b/a)$ and Hopf condition $b-1-a^2=0$ (Table~\ref{tab:continuation-control}) yields $1.000$ step acceptance and $0.000000$ 90th-percentile error in $6.7$ $[6.5, 6.9]$ evaluations per step (secant) or $7.5$ $[7.3, 7.8]$ (warm start) \citep{dhooge2003matcont,kuznetsov2023bifurcation}.  Whenever governing equations and smooth branches are known, continuation should be used first.

\subsection{Evaluating the Permanent Witness Ledger}
\label{sec:confirmatory-witness-suite}

Subsection~\ref{sec:interior-boundary-results} showed why subdividing mixed boxes erases box-level boundary memory (Figure~\ref{fig:method-overview}B).  To test whether the permanent witness ledger fixes that loss directly, we ran an \IndependentEvidenceEvaluations{}-evaluation confirmatory study combining \IndependentResponseRows{} driven-FHN grid runs, \IndependentTransitionRuns{} driven-FHN policy runs, and \IndependentBoundaryRuns{} held-out Brusselator boundary runs.  On the driven-FHN reference lattice, unanimous three-start corroboration consensus holds at \IndependentResponseConsensusCoordinates{} of \IndependentResponseCoordinates{} coordinates (\IndependentResponseConsensusFraction{}), with \IndependentResponseDistinctEdges{} of \IndependentResponseEvaluableEdges{} adjacent grid edges ($7.69\%$) separating twelve Arnold-tongue and chaotic classes (Figure~\ref{fig:linked-atlas}; complete 12-class orbit catalog in Appendix~\ref{app:systems}, Figures~\ref{fig:driven-fhn-phase-gallery-low} through~\ref{fig:driven-fhn-phase-gallery-high}).

\begin{figure*}[tp]
\centering
\includegraphics[width=\textwidth]{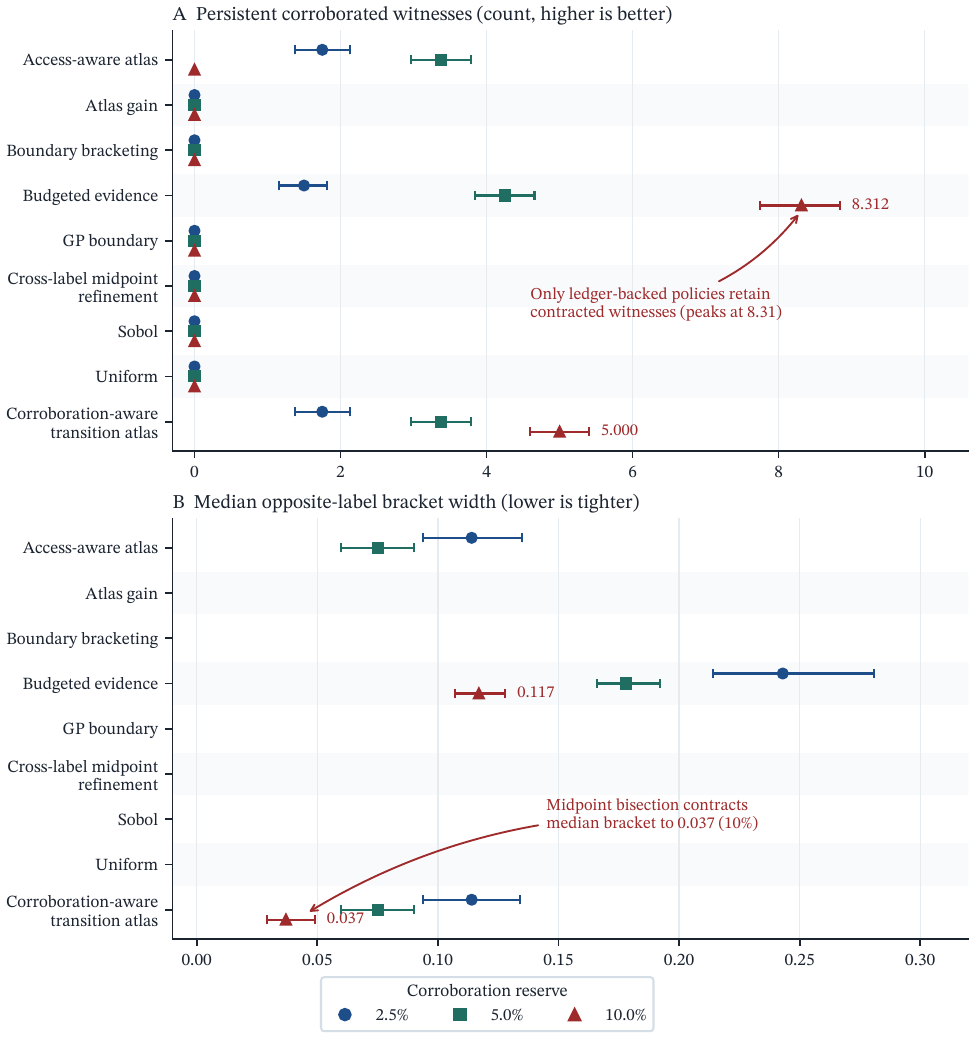}
\caption{\textbf{Only ledger-backed policies retain contracted boundary brackets on multi-tongue driven FHN, with Budgeted Evidence yielding the highest witness count \citep{chaudhuri2021mfegra}.}  Across nine policies and three corroboration reserves ($2.5\%$ navy circles, $5.0\%$ teal squares, and $10.0\%$ crimson triangles of $B=256$; 95\% seed-bootstrap bars from Table~\ref{tab:driven-fhn-transition-evidence}, omitting widths when count is zero), \textbf{Panel~A} reports permanent-ledger witness counts in $\WitnessLedger$ (higher is better) and \textbf{Panel~B} reports median normalized bracket widths (lower is tighter).  The six policies without $\WitnessLedger$ stay at $0.000$ by construction.  Budgeted Evidence scales steadily to $8.312$ witnesses at $10\%$ reserve (Panel~A), while Corroboration-aware concentrates bisections onto fewer brackets to contract median width to $0.037$ (Panel~B).}
\label{fig:independent-transition-evidence}
\end{figure*}

\begin{figure}[tp]
\centering
\includegraphics[width=\textwidth]{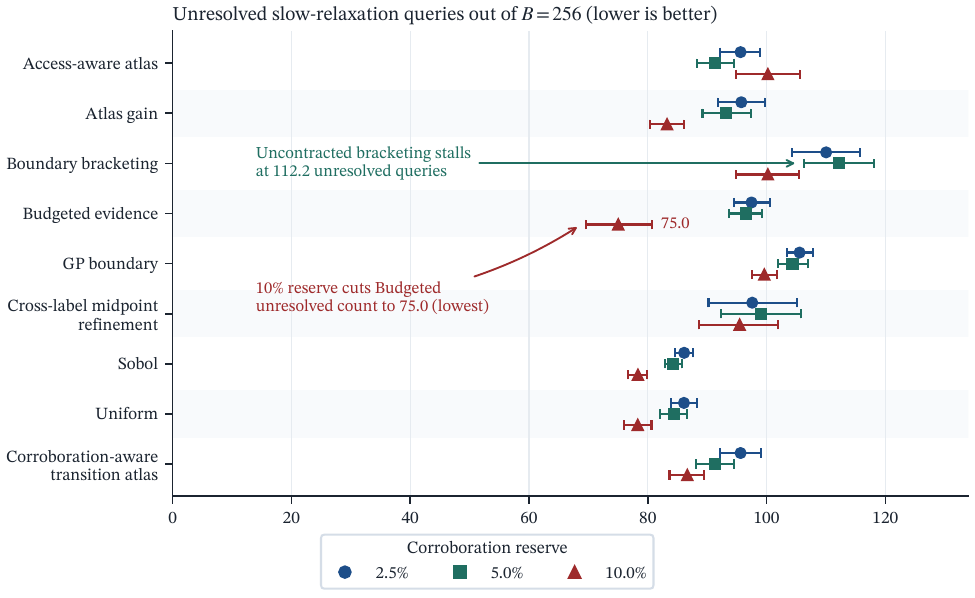}
\caption{\textbf{Budgeted Evidence avoids the unresolved-query buildup of unbudgeted boundary policies \citep{jakeman2025trustworthy}.}  Unresolved slow-relaxation counts out of $B=256$ queries (lower is better) across nine policies and three reserves ($2.5\%$ navy circles, $5.0\%$ teal squares, and $10.0\%$ crimson triangles; Table~\ref{tab:driven-fhn-transition-evidence}).  Unbudgeted Boundary bracketing stalls at $112.2$ unresolved queries at $5.0\%$ reserve (unbudgeted rules span $99.6$ to $112.2$), whereas at $10.0\%$ reserve Budgeted Evidence drops to $75.0$ ($75.031$), improving on space-filling Uniform ($78.312$) and Sobol ($78.344$).}
\label{fig:fhn-unresolved}
\end{figure}

\begin{figure*}[tp]
\centering
\includegraphics[width=\textwidth]{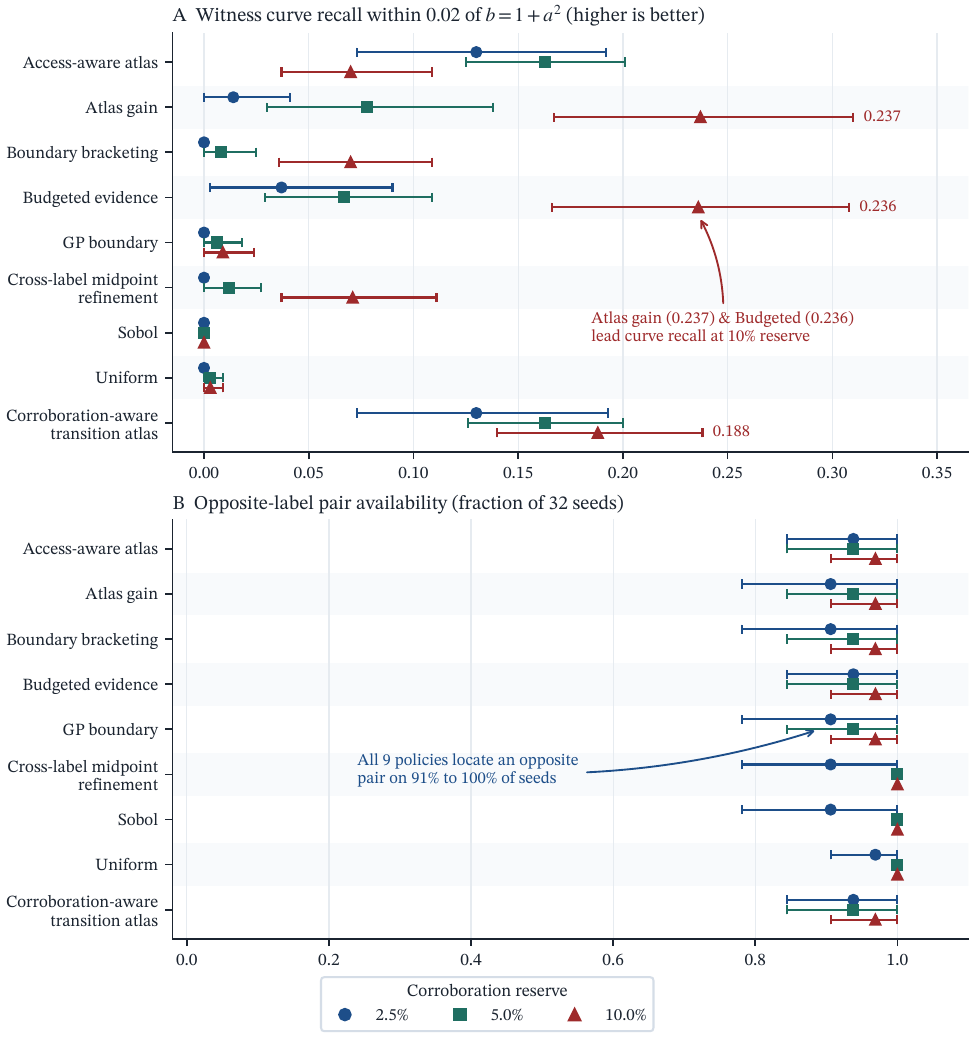}
\caption{\textbf{At $10\%$ reserve, Budgeted Evidence and Atlas gain tie for top Brusselator curve recall while space-filling rules leave pairs uncontracted \citep{deabreu2026brusselator}.}  Across nine policies and three reserves ($2.5\%$ navy circles, $5.0\%$ teal squares, and $10.0\%$ crimson triangles; 95\% seed-bootstrap bars from Table~\ref{tab:brusselator-boundary-evidence}), \textbf{Panel~A} reports witness curve recall within normalized distance $0.02$ of $b=1+a^2$ (higher is better) and \textbf{Panel~B} reports the fraction of 32 seeds finding at least one corroborated opposite-regime pair.  Although all nine policies locate an opposite pair on $91\%$ to $100\%$ of seeds (Panel~B), Sobol ($0.000$) and Uniform ($0.000$ to $0.003$) never contract them.  At $10\%$ reserve, Atlas gain ($0.237$) and Budgeted Evidence ($0.236$) lead curve recall (Panel~A).}
\label{fig:independent-boundary-evidence}
\end{figure*}

\begin{figure}[p]
\centering
\includegraphics[width=\textwidth]{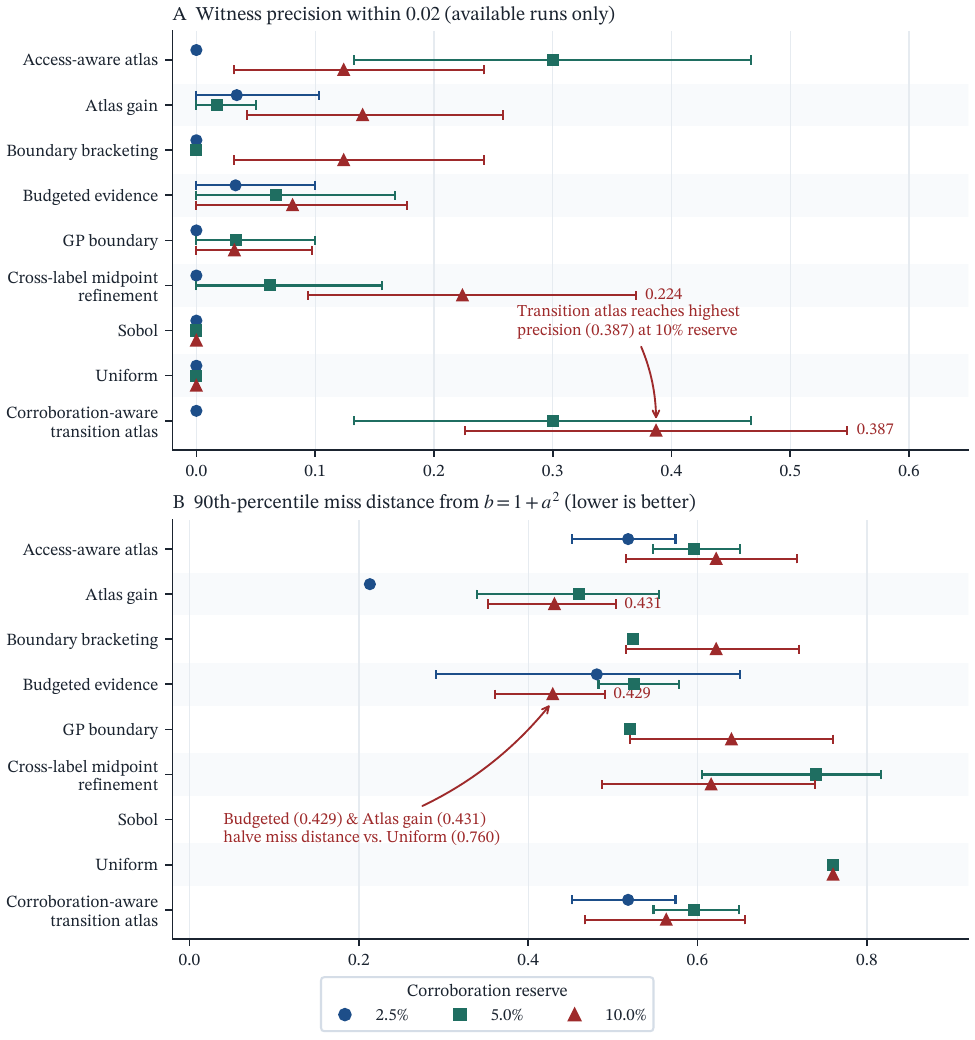}
\caption{\textbf{Precision and global curve reach trace a Pareto tradeoff on the unseen Brusselator \citep{deabreu2026brusselator,vankreveld1997contour}.}  Across three reserves ($2.5\%$ navy circles, $5.0\%$ teal squares, and $10.0\%$ crimson triangles; Table~\ref{tab:brusselator-boundary-evidence}, omitting policies with zero mixed cells across all 32 seeds), \textbf{Panel~A} reports conditional witness precision within distance $0.02$ of $b=1+a^2$ (higher is better) and \textbf{Panel~B} reports 90th-percentile miss distance from $b=1+a^2$ (lower is better).  At $10.0\%$ reserve, Corroboration-aware transition atlas reaches the highest local precision ($0.387$, Panel~A) on fewer brackets, while Budgeted Evidence ($0.429$) and Atlas gain ($0.431$) nearly halve 90th-percentile miss distance relative to Uniform ($0.760$, Panel~B).}
\label{fig:boundary-precision-distance}
\end{figure}

Comparing all seven panels across Figures~\ref{fig:independent-transition-evidence} through~\ref{fig:boundary-precision-distance} (complete 27-row numerical tables in Appendix~\ref{app:extended-tables}, Tables~\ref{tab:driven-fhn-transition-evidence} and~\ref{tab:brusselator-boundary-evidence}) highlights two distinct behaviors between multi-tongue and single-curve parameter spaces.

\paragraph{Driven FitzHugh-Nagumo with stacked Arnold tongues.}
On driven FHN (Figures~\ref{fig:independent-transition-evidence} and~\ref{fig:fhn-unresolved}; Table~\ref{tab:driven-fhn-transition-evidence}), across all three reserves ($2.5\%$, $5.0\%$, and $10.0\%$ of $B=256$, corresponding to $7$, $13$, and $26$ high-fidelity calls), the six policies lacking $\WitnessLedger$ report $0.000$ persistent witnesses by construction.  Unbudgeted Boundary bracketing and GP boundary collect $100$ to $112$ unresolved queries along slow quasi-periodic tongue borders.  Among ledger-backed methods, Corroboration-aware transition atlas dedicates its boundary share to repeated bisection, scaling witnesses ($1.750\to 5.000$) while contracting median width $3.1\times$ ($0.114\to 0.037$, matching Lemma~\ref{lem:witness-contraction}).  Budgeted Evidence balances \texttt{screen}, \texttt{corroborate}, and \texttt{contract} by gain per wall-clock second.  At $10.0\%$ reserve, it achieves both the most persistent witnesses (\BudgetedWitnessCountCurrent{}, width $0.117$) and the fewest unresolved queries (\BudgetedUnresolvedCurrent{}, outperforming Uniform at $78.312$ and Sobol at $78.344$).  Access-aware atlas confirms the value of ledger persistence: it matches Corroboration-aware while its high-fidelity corroboration cap satisfies $B_{\mathrm{HF}}<16$, then drops to $0.000$ witnesses ($100.219$ unresolved) at $10.0\%$ when its heuristic disables ledger retention (Appendix~\ref{app:algorithms}).

\paragraph{Unseen Brusselator with a single Hopf curve.}
On the withheld Brusselator (Figures~\ref{fig:independent-boundary-evidence} and~\ref{fig:boundary-precision-distance}; Table~\ref{tab:brusselator-boundary-evidence}), because $b=1+a^2$ splits the box into two large halves, every policy finds at least one corroborated opposite pair in $90.6\%$ to $100.0\%$ of seeds, whereas Sobol and Uniform leave those pairs uncontracted ($0.000$ to $0.003$ curve recall).  At \IndependentBoundaryMaxReserve{} reserve, active methods trace a clear coverage-versus-precision frontier.  \IndependentBoundaryBestLocusPolicy{} (\IndependentBoundaryBestLocusInterval{} curve recall, $0.431$ 90th-percentile miss) and Budgeted Evidence ($0.236$ recall, $0.429$ miss) tie for widest curve coverage by spreading brackets along $b=1+a^2$.  In contrast, \IndependentBoundaryBestPrecisionPolicy{} wins local precision (\IndependentBoundaryBestPrecisionInterval{} within $0.02$) by focusing bisections on fewer chords.  Even the best 90th-percentile miss ($0.429$) leaves unsampled arc gaps along $b=1+a^2$, showing why pointwise witnesses complement rather than replace tangential curve continuation.

\subsection{Comparison Against Published Phase-Mapping Baselines}
\label{sec:r2-phase-map-baselines}

Subsection~\ref{sec:confirmatory-witness-suite} compared Budgeted Evidence against our internal policy ablations on Driven FHN and Brusselator.  We next evaluate how published active-search, GP level-set, phase-diagram, piecewise-GP, and projected-quantum-kernel baselines perform head-to-head on identical trajectory pools and budgets across all five two-dimensional phase-map systems.

\begin{figure*}[tp]
\centering
\includegraphics[width=\textwidth]{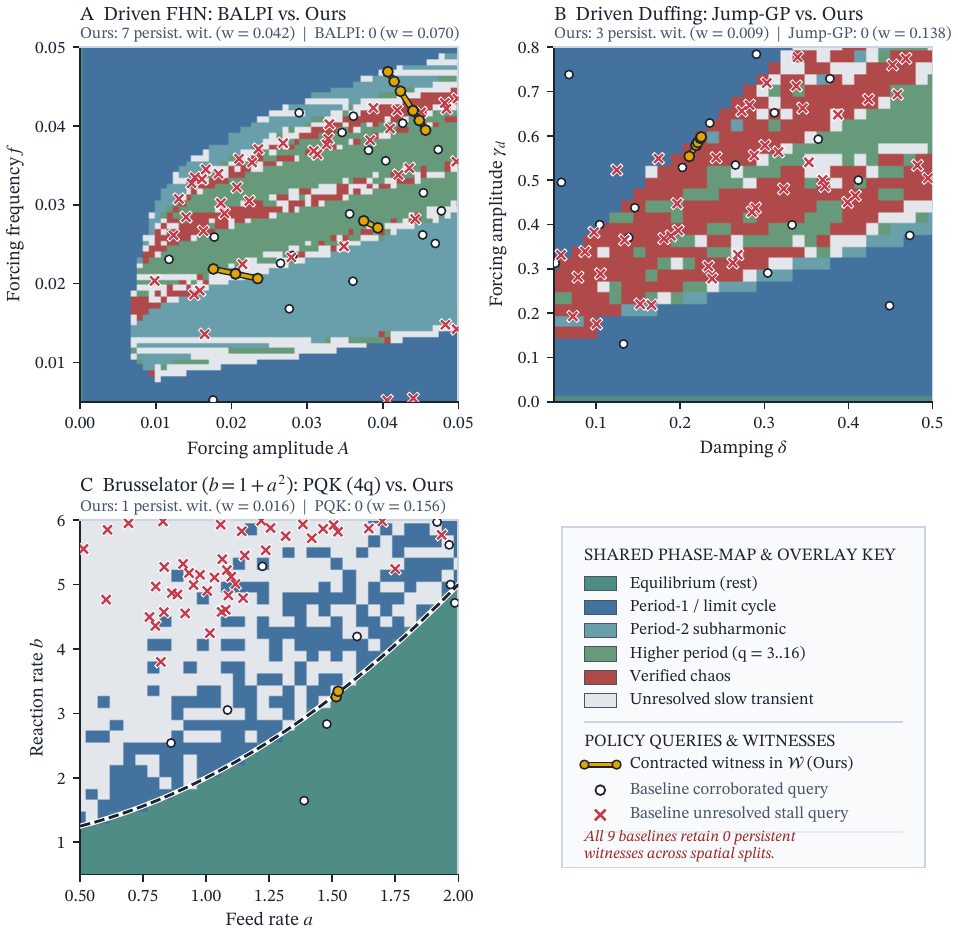}
\caption{\textbf{Spatial phase-map comparison showing why baselines lose boundary memory while Budgeted Evidence anchors contracted witness chords \citep{zhu2024phasediagrams,fan2026balpi,park2026piecewise,shaydulin2022bandwidth}.}  Seed-0 phase maps on \textbf{Panel~A} (Driven FHN: BALPI vs.\ Budgeted Evidence), \textbf{Panel~B} (Driven Duffing: Jump-GP vs.\ Budgeted Evidence), and \textbf{Panel~C} (Withheld Brusselator $b=1+a^2$: four-qubit PQK vs.\ Budgeted Evidence).  Subtitles list persistent witness counts and median bracket widths $w$.  Baseline corroborated queries (white circles) and unresolved slow-relaxation stalls (crimson crosses $\times$) scatter near transition borders with zero retained brackets across box splits, whereas Budgeted Evidence anchors contracted gold-and-charcoal witness chords in $\WitnessLedger$ directly across Arnold tongues, chaotic folds, and the Hopf parabola.  Bottom-right panel gives the shared key.}
\label{fig:r2-phase-map-baselines}
\end{figure*}

\begin{figure*}[tp]
\centering
\includegraphics[width=\textwidth]{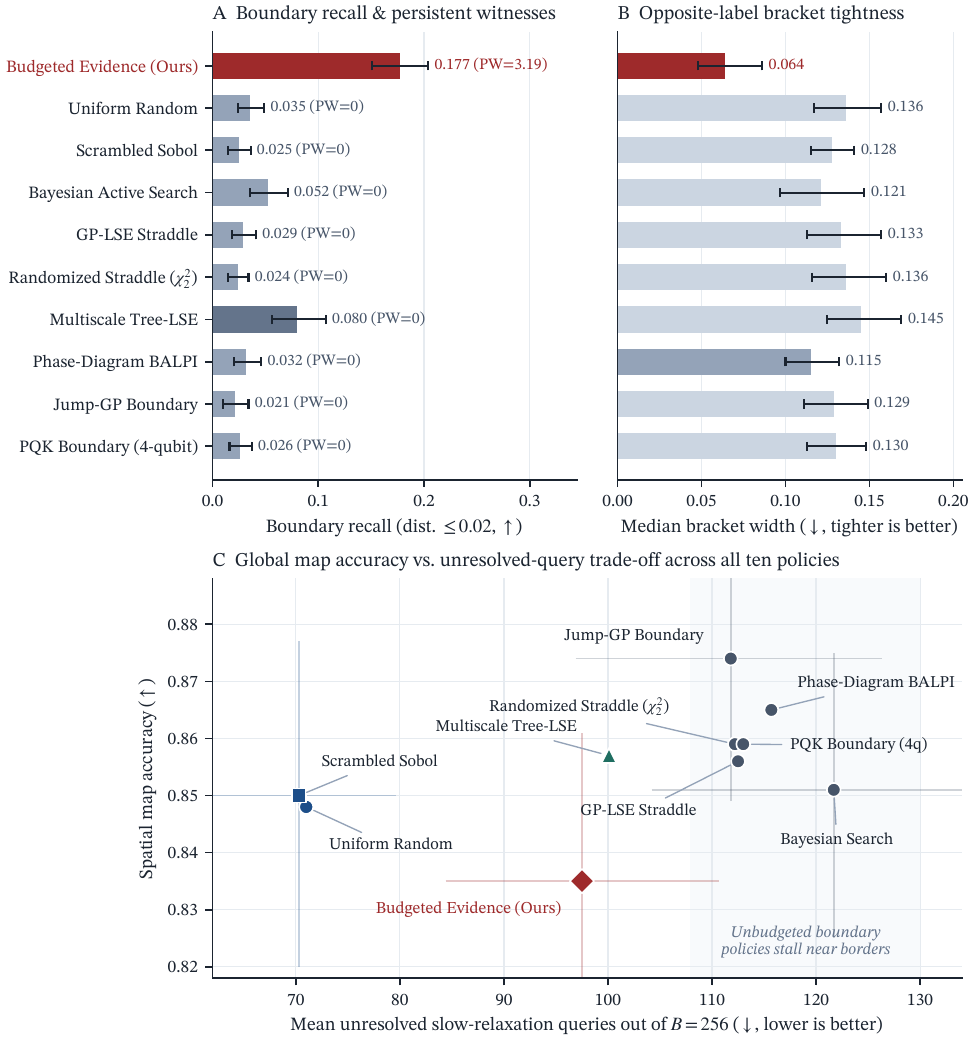}
\caption{\textbf{Quantitative ten-policy benchmark across 800 runs (5 systems $\times$ 16 seeds, $B=256$, $10\%$ reserve) \citep{gotovos2013levelset,inatsu2024randomized,zhu2024phasediagrams,fan2026balpi,park2026piecewise,shaydulin2022bandwidth}.}  Full 95\% bootstrap intervals appear in Table~\ref{tab:r2-phase-map-baselines}.  \textbf{Panel~A:} Budgeted Evidence (crimson bar) leads verified interior boundary recall within distance $0.02$ ($0.177$, $2.2\times$ the best baseline, Multiscale Tree-LSE at $0.080$) and is the sole policy with nonzero persistent witnesses ($\mathrm{PW}=3.19$ pooled across all five systems; $3.98$ across the four interior-boundary systems).  \textbf{Panel~B:} preserving opposite pairs halves median bracket width to $0.064$ (versus $0.115$ to $0.145$ across all nine baselines).  \textbf{Panel~C:} Jump-GP ($0.874$) and BALPI ($0.865$) lead global spatial accuracy over Budgeted Evidence (crimson diamond, $0.835$), while Budgeted Evidence incurs fewer unresolved queries ($97.5$) than all seven active baselines ($100.1$ to $121.7$).}
\label{fig:r2-phase-map-metrics}
\end{figure*}

\paragraph{Shared ten-policy benchmark protocol.}
We run ten policies across all five two-dimensional benchmarks (Driven Pendulum, Driven Duffing, Driven FHN, Coupled 4D FHN, and Withheld Brusselator; Figure~\ref{fig:multisystem-gallery}A--E) over 16 independent seeds ($800$ runs total).  Every run shares the same 1,024-point Sobol candidate pool, 16-point pilot, total budget $B=256$, and $10\%$ corroboration reserve (half reserved for boundary checks).  All frozen maps are scored against $32\times 32$ corroborated reference grids in Table~\ref{tab:r2-phase-map-baselines} and Figures~\ref{fig:r2-phase-map-baselines} and~\ref{fig:r2-phase-map-metrics}.  Alongside Uniform Random and scrambled Sobol~\citep{sobol1967distribution,owen1997scrambled}, we run seven published active selectors on the same trajectory verifier: Bayesian Active Search~\citep{garnett2012active,nguyen2023diverse}, GP-LSE Straddle~\citep{ranjan2008contour,gotovos2013levelset}, $\chi^2_2$ Randomized Straddle~\citep{inatsu2024randomized}, Multiscale Tree-LSE~\citep{gramacy2008treed,shekhar2019multiscale}, Phase-Diagram BALPI~\citep{zhu2024phasediagrams,fan2026balpi}, Jump-GP Boundary~\citep{park2022jumpgp,park2026piecewise}, and a bandwidth-tuned four-qubit Qiskit PQK Boundary classifier~\citep{huang2021data,shaydulin2022bandwidth,qiskit2024}.

\begin{landscape}
\begingroup
\setlength{\tabcolsep}{3.2pt}
\let\footnotesize\scriptsize
\begin{table}[t]
\centering
\caption{Head-to-head comparison of ten active phase-mapping policies across five two-dimensional dynamical systems (Driven Pendulum, Driven Duffing, Driven FHN, Coupled 4D FHN, and Withheld Brusselator; 16 seeds per system, 800 runs total, budget $B=256$, $10\%$ corroboration reserve; Figures~\ref{fig:r2-phase-map-baselines} and~\ref{fig:r2-phase-map-metrics}). Entries report across-run means and 95\% bootstrap intervals ($\uparrow$ higher is better; $\downarrow$ lower is better). \textbf{Persistent witnesses} counts active opposite-label brackets retained inside $\WitnessLedger$ across box splits ($0.00$ for all nine baselines without $\WitnessLedger$); for baselines lacking $\WitnessLedger$, \textbf{Median bracket width} and \textbf{Witness precision} are evaluated post hoc on nearest corroborated opposite-label pairs across queried points. \textbf{Boundary recall (dist.\ $\le 0.02$)} averages over the four systems with interior transition curves (on Driven Pendulum, resting equilibrium lies strictly on the zero-drive edge $A_d=0$, where all ten policies tie at $0.00$ interior witnesses and $0.969$ spatial accuracy).}
\label{tab:r2-phase-map-baselines}
\footnotesize
\begin{tabular}{@{}lccccccc@{}}
\toprule
Policy & \shortstack{Persistent\\witnesses ($\uparrow$)} & \shortstack{Verified\\boundary cells ($\uparrow$)} & \shortstack{Median bracket\\width ($\downarrow$)} & \shortstack{Boundary recall\\(dist.\ $\le 0.02$, $\uparrow$)} & \shortstack{Witness precision\\(dist.\ $\le 0.02$, $\uparrow$)} & \shortstack{Spatial map\\accuracy ($\uparrow$)} & \shortstack{Unresolved\\queries ($\downarrow$)} \\
\midrule
Uniform Random & 0.00 [0.00, 0.00] & 0.55 [0.39, 0.74] & 0.136 [0.117, 0.157] & 0.035 [0.024, 0.049] & 0.402 [0.326, 0.478] & 0.848 [0.821, 0.874] & 71.0 [61.4, 80.3] \\
Scrambled Sobol & 0.00 [0.00, 0.00] & 0.36 [0.24, 0.49] & 0.128 [0.115, 0.141] & 0.025 [0.015, 0.036] & 0.365 [0.295, 0.434] & 0.850 [0.820, 0.877] & 70.3 [60.6, 79.6] \\
Bayesian Active Search & 0.00 [0.00, 0.00] & 0.96 [0.72, 1.23] & 0.121 [0.097, 0.147] & 0.052 [0.035, 0.071] & 0.461 [0.378, 0.547] & 0.851 [0.825, 0.875] & 121.7 [104.2, 138.4] \\
GP-LSE Straddle & 0.00 [0.00, 0.00] & 0.44 [0.29, 0.60] & 0.133 [0.113, 0.157] & 0.029 [0.018, 0.041] & 0.448 [0.364, 0.535] & 0.856 [0.831, 0.881] & 112.5 [95.9, 128.7] \\
Randomized Straddle ($\chi^2_2$) & 0.00 [0.00, 0.00] & 0.49 [0.31, 0.68] & 0.136 [0.116, 0.160] & 0.024 [0.015, 0.034] & 0.452 [0.372, 0.534] & 0.859 [0.833, 0.883] & 112.2 [96.0, 127.9] \\
Multiscale Tree-LSE & 0.00 [0.00, 0.00] & 0.72 [0.53, 0.94] & 0.145 [0.125, 0.169] & 0.080 [0.056, 0.107] & 0.383 [0.310, 0.461] & 0.857 [0.833, 0.880] & 100.1 [82.6, 117.5] \\
Phase-Diagram BALPI & 0.00 [0.00, 0.00] & 0.56 [0.41, 0.71] & 0.115 [0.100, 0.132] & 0.032 [0.020, 0.046] & 0.444 [0.364, 0.522] & 0.865 [0.839, 0.889] & 115.7 [99.9, 130.8] \\
Jump-GP Boundary & 0.00 [0.00, 0.00] & 0.34 [0.20, 0.49] & 0.129 [0.111, 0.149] & 0.021 [0.010, 0.034] & 0.407 [0.337, 0.480] & 0.874 [0.849, 0.898] & 111.8 [96.9, 126.3] \\
PQK Boundary (4-qubit) & 0.00 [0.00, 0.00] & 0.40 [0.26, 0.54] & 0.130 [0.113, 0.148] & 0.026 [0.016, 0.037] & 0.439 [0.358, 0.517] & 0.859 [0.834, 0.882] & 113.0 [96.9, 128.6] \\
\textbf{Budgeted Evidence (Ours)} & 3.19 [2.66, 3.71] & 1.84 [1.49, 2.19] & 0.064 [0.048, 0.086] & 0.177 [0.151, 0.204] & 0.542 [0.460, 0.625] & 0.835 [0.808, 0.861] & 97.5 [84.4, 110.7] \\
\bottomrule
\end{tabular}
\end{table}

\endgroup
\end{landscape}

\paragraph{Witness retention and bracket tightness across all 800 runs.}
Table~\ref{tab:r2-phase-map-baselines} and Figures~\ref{fig:r2-phase-map-baselines} and~\ref{fig:r2-phase-map-metrics} expose a sharp structural divide across all 800 runs.  Every baseline built around spatial cells or surrogate uncertainty alone ends with zero persistent witnesses once mixed boxes split.  Budgeted Evidence, by contrast, retains an average of $3.19$ persistent witnesses across all five benchmarks and $3.98$ across the four systems with interior boundaries (ranging from $1.38$ on Brusselator up to $5.38$ on Driven FHN).  Figure~\ref{fig:r2-phase-map-baselines}A--C shows why this happens geometrically.  Phase-Diagram BALPI, Jump-GP, and four-qubit PQK scatter verified points and unresolved stalls near slow-relaxation borders without locking opposite regimes into paired chords.  Budgeted Evidence instead anchors contracted gold-and-charcoal brackets across Arnold tongues on Driven FHN (Panel~A), chaotic folds on Duffing (Panel~B), and the Hopf parabola $b=1+a^2$ on Brusselator (Panel~C).  As Figure~\ref{fig:r2-phase-map-metrics}A--B summarizes (with full 95\% confidence intervals in Table~\ref{tab:r2-phase-map-baselines}), preserving those pairs cuts median bracket width nearly in half to $0.064$ (compared with $0.115$ to $0.145$ for baselines).  It also leads every comparator on verified boundary cells ($1.84$), witness precision ($0.542$), and verified interior-boundary recall within distance $0.02$ ($0.177$ versus $0.021$ for Jump-GP and $0.080$ for Multiscale Tree-LSE).

\paragraph{Per-system trade-offs and interior accuracy.}
Three concrete trade-offs qualify these boundary gains and confirm our multi-objective theory.  First, on Driven Pendulum (Figure~\ref{fig:multisystem-gallery}A), resting equilibrium sits strictly on the zero-drive edge $A_d=0$.  All ten policies therefore tie at zero persistent witnesses, zero interior recall, and $0.969$ spatial accuracy, with Budgeted Evidence encountering more unresolved edge runs ($31.1$ versus $14.3$ to $16.1$).  Second, Jump-GP Boundary ($0.874$) and Phase-Diagram BALPI ($0.865$) achieve higher global spatial map accuracy than Budgeted Evidence ($0.835$; Figure~\ref{fig:r2-phase-map-metrics}C).  Because they invest their corroboration budget in wide interior regions rather than halving narrow boundary brackets, they win on global interior accuracy on Brusselator and Duffing, confirming the objective-driven rank reversal proved in Proposition~\ref{prop:noninterchangeable}.  Third, on Coupled 4D FHN, Multiscale Tree-LSE reaches higher cell-level boundary recall ($0.201$ versus $0.150$), yet leaves wider brackets ($0.086$ versus $0.049$), lower precision ($0.474$ versus $0.700$), and zero persistent witnesses (versus $4.25$).  Finally, while space-filling Sobol ($70.3$) and Uniform ($71.0$) stay clear of slow borders altogether, Budgeted Evidence ($97.5$ unresolved queries) undercuts every active boundary baseline ($100.1$ to $121.7$).

\paragraph{Relation to single-fidelity phase-diagram studies.}
Our shared-simulator numbers should be read alongside, rather than confused with, headline figures reported in prior studies that use exact single-fidelity solvers.  In magnetic spin models where every call yields an exact phase immediately, \citet{zhu2024phasediagrams} achieve under $5\%$ map error from $8\%$ of grid queries.  In computational thermodynamics over deterministic CALPHAD solvers, \citet{fan2026balpi} speed up Bayesian-error decay across ternary and quaternary alloy diagrams using non-myopic uncertainty rules.  In piecewise-smooth regression, \citet{park2026piecewise} beat variance-only GPs by modeling cross-jump bias explicitly.  When brought to black-box ODE trajectories with critical slowing down and stacked Arnold tongues, those single-fidelity acquisition rules still deliver strong interior accuracy (Figure~\ref{fig:r2-phase-map-metrics}C), yet they need a decoupled witness ledger to keep narrowed brackets intact across box splits.

\subsection{Boundary-Aware Waveform Interpolation Across Regimes}
\label{sec:boundary-interpolation}

Beyond mapping parameter space, narrow boundary brackets prevent smooth surrogates from blurring trajectories and observables across regime transitions.  We decompose the parameter domain into $C$ disjoint regime regions separated by boundary sets, $\ThetaSpace = \bigsqcup_{c=1}^{C} \mathcal R_c \sqcup \Sigma$ with $\Sigma = \bigcup_{c<c'}\Sigma_{cc'}$, where $\mathcal R_c$ denotes the region of regime $c$ and $\Sigma_{cc'}$ denotes the interface between regimes $c$ and $c'$.  Inside any single regime $\mathcal R_c$, long-time observables $y_\infty(\theta)$ vary smoothly.  Across a boundary $\Sigma_{cc'}$, smoothness breaks via step jumps or square-root kinks~\citep{kuznetsov2023bifurcation,seydel2010}, analogous to switching in piecewise-smooth systems~\citep{dibernardo2008piecewise}.

To keep mathematical objects distinct, we separate three boundary surfaces:
\begin{enumerate}
\item the analytical bifurcation curve $\Gamma_{\mathrm H}$ (such as $\operatorname{tr}J=0, \det J>0$);
\item the finite-horizon amplitude contour $\Sigma_{T,A_{\mathrm{thr}}}=\{\theta:A_{\mathrm{tail}}(\theta)=A_{\mathrm{thr}}\}$ at integration horizon $T$ and amplitude threshold $A_{\mathrm{thr}}$ (which shifts by $O(A_{\mathrm{thr}}^2)$ near supercritical $\sqrt{\lambda}$ onset and reflects finite-time decay); and
\item the multi-horizon verifier boundary $\Gamma_{\mathcal V}$.
\end{enumerate}
Integrating a smooth ODE over a finite time window produces a continuous tail amplitude $A_{\mathrm{tail}}(\theta)$ that still jumps abruptly across stability or basin switches.  All boxes, initial states, solvers, and windows for cubic Autonomous FHN, Brusselator, and cubic Driven FHN are listed in Subsection~\ref{app:interp-specs}.

These three benchmarks contrast two transition geometries.  On cubic Autonomous FHN at $(\epsilon,a,b)=(0.08,0.70,0.80)$, the large initial state $z_0=(2.0,0.5)$ switches onto sustained spiking at $I_{\mathrm{switch}}=0.32418$, slightly below the subcritical Hopf threshold $I^\star=0.33128134$.  Testing whether $I_{\mathrm{switch}}$ coincides with a saddle-node fold of limit cycles requires periodic continuation and Floquet multipliers (the eigenvalues governing orbital stability).  On the Brusselator across $b=1+a^2$, oscillation amplitude grows continuously with a $C^0$ $\alpha$-H\"older square-root kink ($\alpha=1/2$), where the observable amplitude change $\Delta y_\infty(\theta)\propto\operatorname{dist}(\theta,\Gamma_{\mathrm H})^{1/2}$ has a vertical slope right at the curve.

Across either geometry, unpartitioned interpolation fails along a straight parameter chord $\theta(s)=(1-s)\theta_A+s\theta_B$ ($s\in[0,1]$) connecting rest ($\theta_A\in\mathcal R_a$) to spiking ($\theta_B\in\mathcal R_b$).  Writing $w(\varphi;\theta)$ for the phase-registered waveform at normalized oscillation phase $\varphi\in[0,1]$, naive linear blending $\widehat w_{\mathrm{lin}}(\varphi;s)=(1-s)w(\varphi;\theta_A)+s\,w(\varphi;\theta_B)$ averages flat rest with a full spike, injecting artificial spikes into the resting region~\citep{marron2015amplitude}.  Global GPs and unpartitioned quantum kernels suffer the same blurring across $\Sigma_{T,A_{\mathrm{thr}}}$~\citep{saatci2010changepoint,park2022jumpgp,gramacy2008treed}.

\paragraph{On-chord bracketing and multi-crossing limits.}
Projecting an off-chord witness perpendicularly onto $\theta(s)$ introduces bias whenever the boundary curves, leaving chord root-mean-square error (RMSE) at $0.131$ (Table~\ref{tab:boundary-interpolation}).  Instead, we evaluate the continuous signed score $h_{\mathrm{sys}}(s)=A_{\mathrm{tail}}(\theta(s))-A_{\mathrm{thr}}$ along the chord itself ($A_{\mathrm{thr}}=0.30$ on Autonomous FHN, $0.08$ on Brusselator, and $1.25$ on Driven FHN) to bracket $\Sigma_{T,A_{\mathrm{thr}}}$ directly on the line.

\begin{proposition}[Conditional on-chord crossing localization]
\label{prop:chord-bracket}
Let $h:[0,1]\to\R$ be continuous with assumed correct opposite endpoint signs
$h(0)<0<h(1)$.  Suppose $k_{\mathrm{step}}$ midpoint bisection steps along
$\theta(s)$ each return a resolved nonzero sign (retaining the current bracket
and charging budget if a midpoint fails to resolve).  After $k_{\mathrm{step}}$
resolved steps, the retained opposite-sign bracket $[s^-,s^+]$ satisfies
\begin{equation}
 s^+ - s^- = 2^{-k_{\mathrm{step}}},\qquad
 \exists s^\star\in[s^-,s^+]:\; h(s^\star)=0,
 \label{eq:witness-anchor}
\end{equation}
so the midpoint $\widehat s_{\mathrm{cross}}=\tfrac12(s^-+s^+)$ lies within
$2^{-(k_{\mathrm{step}}+1)}$ of at least one zero crossing $s^\star\in[s^-,s^+]$
(and of the unique global crossing on $[0,1]$ whenever $h$ has no other root).
\end{proposition}

By the intermediate value theorem, each halving in Eq.~\eqref{eq:witness-anchor} brackets at least one crossing while cutting bracket width in half (converting floating-point signs into a formal proof still requires interval arithmetic~\citep{kapela2021capd}).  Guaranteeing that the outer legs $[0,s^-]$ and $[s^+,1]$ stay single-regime requires that $h$ cross zero only once on $[0,1]$.  Appendix~\ref{app:evaluation} gives two short polynomial counterexamples showing how multi-crossing chords can slip past bisection or coarse scans.  We therefore report all-48-chord errors as primary, noting that a diagnostic 65-point scan detects a single sign flip on 47/48 chords and three flips across a folded tongue on Driven-FHN chord 12 (Figure~\ref{fig:atlas-boundary-coverage}B).

When $h$ crosses zero once on $[0,1]$ ($0<s^-<s^+<1$), leaving the gap $(s^-,s^+)$ explicit defines our selective branch-aligned interpolant $\widehat y_{\mathrm{BA}}(s)$~\citep{geifman2017selective}:
\begin{equation}
 \widehat y_{\mathrm{BA}}(s) =
 \begin{cases}
  \bigl(1-\tfrac{s}{s^-}\bigr)\,y(\theta_A) + \tfrac{s}{s^-}\,y(\theta(s^-)), & 0\le s\le s^-,\\[4pt]
  \text{unresolved (abstain on selective mask)}, & s^- < s < s^+,\\[4pt]
  \bigl(1-\tfrac{s-s^+}{1-s^+}\bigr)\,y(\theta(s^+)) + \tfrac{s-s^+}{1-s^+}\,y(\theta_B), & s^+ \le s \le 1.
 \end{cases}
 \label{eq:piecewise-ba-interp}
\end{equation}
In Eq.~\eqref{eq:piecewise-ba-interp}, resting queries blend only resting points, spiking queries blend only spiking points, and $(s^-,s^+)$ abstains.  It reduces to a single leg if $s^-=0$ or $s^+=1$, and phase-aligned waveforms $w(\varphi;\cdot)$ share the same weights.  On any smooth ($C^2$) single-regime leg of length $\ell$ with second-derivative bound $|d^2y/ds^2|\le L$ and endpoint error bound $\eta$, standard linear-interpolation remainder bounds cap error at $L\ell^2/8+\eta$, or $O(\ell^\alpha)+\eta$ adjacent to an $\alpha$-H\"older kink such as $\alpha=1/2$.  Bridging linearly across $(s^-,s^+)$ serves solely as an uncertified continuous fallback.

In 2D, we evaluate held-out near-boundary collars $\{\theta:\operatorname{dist}(\theta,\Sigma)\le 0.08\}$, comprising $61$, $60$, and $39$ of $320$ test cells per system around $\Sigma$ (hidden during sampling; Subsection~\ref{app:interp-specs}).  Under a matched total query budget $B=B_{\mathrm{interior}}+B_{\mathrm{boundary}}$, our boundary-aware models split queries evenly between interior samples and midpoint witnesses.  At test time, a classifier routes each query to its regime's dedicated surrogate regressor $\widehat f_c(\theta)$.  We implement $\widehat f_c(\theta)$ either classically or with a simulated quantum kernel.  The classical regressor uses a Mat\'ern-5/2 GP (a twice-differentiable covariance kernel with an additive white-noise variance term).  The quantum-inspired regressor uses a classically simulated four-qubit, three-layer data-reuploading projected quantum kernel (PQK) circuit measuring 17 local Pauli expectations for RBF classification and kernel-ridge regression.  Full circuit, Pauli list, scaling, and 3-fold cross-validation details appear in Subsection~\ref{app:interp-specs}.  We benchmark against global GP, global PQK, local Jump GP~\citep{park2022jumpgp}, and axis-aligned Treed GP~\citep{gramacy2008treed}.

\begin{table}[tbp]
\centering
\caption[One-dimensional cross-regime chord interpolation ($B=144$)]{One-dimensional cross-regime waveform interpolation along parameter chords at matched budget $B=144$ across Autonomous FitzHugh-Nagumo (FHN, amplitude normalization scale $3.87$), Brusselator (Hopf curve $b=1+a^2$, scale $8.34$), and Driven FHN (scale $4.16$). Entries report normalized waveform root-mean-square error (RMSE; lower is better, $\downarrow$; mean $\pm$ standard deviation, SD, across 96 runs, 32 seeds per system; Figure~\ref{fig:boundary-interpolation}, Subsection~\ref{sec:boundary-interpolation}). \textbf{Part A} scores a coarse 9-point grid ($s\in\{0.1,\ldots,0.9\}$), while \textbf{Part B} scores 320 fresh odd-dyadic stations ($20$ per chord, avoiding all bisection midpoints). In \textbf{Part B}, \textbf{Same points} fits every comparator to the identical $B=144$ sample locations, and \textbf{GP} denotes Gaussian process. \textbf{All points} scores all 320 stations by bridging linearly across the narrowed chord bracket $[s^-,s^+]$, whereas \textbf{Same 99.2\% mask} excludes the $0.8\%$ of stations inside $(s^-,s^+)$ (dashes mark Part A rows). On the $47/48$ single-crossing chords, non-abstained RMSE drops to $0.027$ (branch-linear) and $0.020$ (branch GP).}
\label{tab:boundary-interpolation}
{\footnotesize\setlength{\tabcolsep}{2.8pt}\renewcommand{\arraystretch}{1.14}
\begin{tabularx}{\textwidth}{@{}>{\raggedright\arraybackslash}Xlrrrrr@{}}
\toprule
Chord method & Boundary source & \shortstack[r]{Autonomous\\FHN ($\downarrow$)} & \shortstack[r]{Brusselator\\($\downarrow$)} & \shortstack[r]{Driven\\FHN ($\downarrow$)} & \shortstack[r]{All points\\mean $\pm$ SD ($\downarrow$)} & \shortstack[r]{Same 99.2\%\\mask ($\downarrow$)} \\
\midrule
\multicolumn{7}{@{}l}{\textbf{Part A: Coarse 9-station chord test ($s\in\{0.1,\ldots,0.9\}$, $B=144$)}} \\
Naive linear & None & 0.314 & 0.082 & 0.285 & 0.227 $\pm$ 0.104 & -- \\
Ambient 2D GP & Ambient & 0.194 & 0.018 & 0.165 & 0.126 $\pm$ 0.080 & -- \\
Off-chord witness & Off-chord & 0.201 & 0.033 & 0.159 & 0.131 $\pm$ 0.078 & -- \\
On-chord bridged & On-chord & 0.015 & 0.038 & 0.037 & 0.030 $\pm$ 0.011 & -- \\
On-chord branch-linear (0.2\% abstain) & On-chord & 0.015 & 0.038 & 0.030 & 0.028 $\pm$ 0.010 & -- \\
\midrule
\multicolumn{7}{@{}l}{\textbf{Part B: Query-disjoint 320-station chord test (20 fresh test points per chord, $B=144$)}} \\
Naive linear & None & 0.295 & 0.077 & 0.276 & 0.216 $\pm$ 0.099 & 0.215 \\
Unsplit 1D GP & Same points & 0.402 & 0.045 & 0.349 & 0.265 $\pm$ 0.158 & 0.265 \\
Unsplit 2D GP & Same points & 0.134 & 0.013 & 0.102 & 0.083 $\pm$ 0.052 & 0.078 \\
Local Jump GP & Same points & 0.189 & 0.026 & 0.160 & 0.125 $\pm$ 0.071 & 0.113 \\
Uniform 1D branch-linear & 1D uniform & 0.149 & 0.022 & 0.103 & 0.091 $\pm$ 0.053 & 0.089 \\
On-chord branch-linear & On-chord & 0.042 & 0.036 & 0.060 & 0.046 $\pm$ 0.010 & 0.035 \\
Same-points branch GP & Same points & 0.041 & 0.026 & 0.058 & 0.042 $\pm$ 0.013 & 0.030 \\
\bottomrule
\end{tabularx}}
\end{table}

\begin{table}[tbp]
\centering
\caption[Held-out 2D near-boundary collar interpolation ($B=144$)]{Two-dimensional waveform interpolation inside the held-out near-boundary collar (test points within normalized distance $0.08$ of the transition curve $\Sigma$) at matched budget $B=144$ across Autonomous FitzHugh-Nagumo (FHN), Brusselator, and Driven FHN (Subsection~\ref{sec:boundary-interpolation}). Entries report normalized waveform root-mean-square error (RMSE; lower is better, $\downarrow$; mean $\pm$ standard deviation, SD, across 96 runs, 32 seeds per system; Figure~\ref{fig:boundary-interpolation}D; GP = Gaussian process, PQK = projected quantum kernel). The hidden collar contains $61$, $60$, and $39$ of the $320$ held-out grid cells per system, and the 3-system mean averages per-run errors equally across systems. Boundary-aware rows allocate half of the query budget ($B/2=72$ queries) to midpoint transition witnesses.}
\label{tab:collar-interpolation}
{\footnotesize\setlength{\tabcolsep}{3.0pt}\renewcommand{\arraystretch}{1.15}
\begin{tabularx}{\textwidth}{@{}>{\raggedright\arraybackslash}Xlrrrr@{}}
\toprule
2D collar surrogate & Boundary split & \shortstack[r]{Autonomous\\FHN ($\downarrow$)} & \shortstack[r]{Brusselator\\($\downarrow$)} & \shortstack[r]{Driven\\FHN ($\downarrow$)} & \shortstack[r]{3-system mean\\$\pm$ SD ($\downarrow$)} \\
\midrule
Global smooth GP & None & 0.297 & 0.024 & 0.256 & 0.192 $\pm$ 0.123 \\
Local Jump GP & Local plane & 0.343 & 0.018 & 0.395 & 0.252 $\pm$ 0.172 \\
Axis-aligned Treed GP & Axis tree & 0.371 & 0.031 & 0.318 & 0.240 $\pm$ 0.155 \\
Global reuploading PQK & None & 0.297 & 0.023 & 0.254 & 0.191 $\pm$ 0.123 \\
Atlas-only partitioned GP & Coarse cells & 0.249 & 0.014 & 0.238 & 0.167 $\pm$ 0.130 \\
Boundary-aware PQK & Witness ($B/2$) & 0.219 & 0.022 & 0.216 & 0.152 $\pm$ 0.104 \\
Boundary-aware GP & Witness ($B/2$) & 0.051 & 0.009 & 0.177 & 0.079 $\pm$ 0.082 \\
\bottomrule
\end{tabularx}}
\end{table}

\begin{figure*}[tp]
\centering
\includegraphics[width=\textwidth]{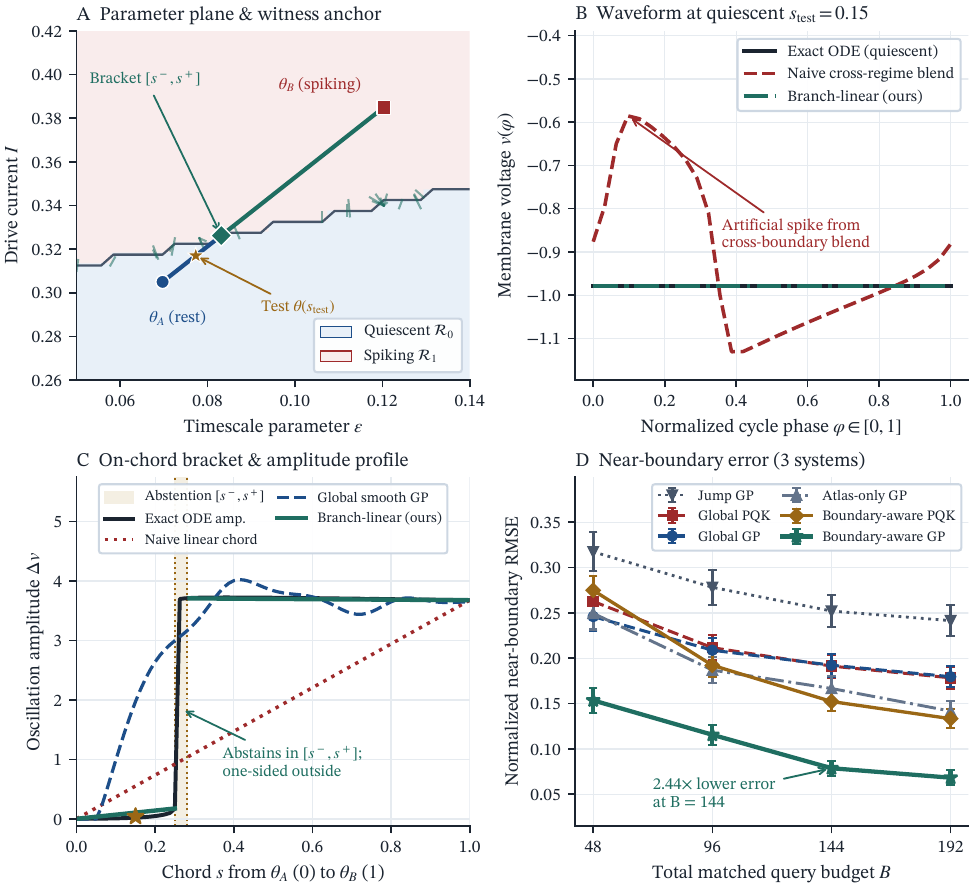}
\caption{\textbf{Splitting interpolation across narrowed transition brackets removes artificial spikes and cuts 2D collar RMSE by $2.44\times$ \citep{marron2015amplitude,geifman2017selective,park2022jumpgp,gramacy2008treed}.}  Evaluated across 1,776 cross-regime runs.  \textbf{Panel~A:} on Autonomous FHN, on-chord bisection of $h_{\mathrm{sys}}(s)=A_{\mathrm{tail}}(\theta(s))-0.30$ (Proposition~\ref{prop:chord-bracket}) brackets spiking onset inside $[s^-,s^+]$ (teal arrow) and places the amber test star on the quiescent side ($s_{\mathrm{test}}<s^-$).  \textbf{Panel~B:} Eq.~\eqref{eq:piecewise-ba-interp} (teal dash-dot) blends only resting endpoints to match the exact ODE (charcoal), avoiding the artificial spike created by naive cross-boundary blending (crimson dashed).  \textbf{Panel~C:} tail amplitude $\Delta v$ jumps steeply near $I_{\mathrm{switch}}=0.32418$; global smooth GP ringing (navy dashed) contrasts with on-chord branch-linear abstention inside the shaded amber bracket $[s^-,s^+]$ (teal).  \textbf{Panel~D (lower is better):} mean normalized 2D collar RMSE ($\operatorname{dist}(\theta,\Sigma)\le 0.08$, 96 runs per budget; Table~\ref{tab:collar-interpolation}).  Boundary-aware GP (teal squares) leads at every budget, cutting error $2.44\times$ at $B=144$ ($0.079$ versus $0.192$ Global GP and $0.252$ Jump GP).}
\label{fig:boundary-interpolation}
\end{figure*}

Across the cross-regime interpolation suite (Subsection~\ref{sec:experimental-design}; Tables~\ref{tab:boundary-interpolation} and~\ref{tab:collar-interpolation}, Figure~\ref{fig:boundary-interpolation}), on-chord bracketing reduces artificial spike leakage inside resting zones tenfold ($0.210$ to $0.020$) and halves full waveform RMSE ($0.095$ to $0.048$).  Chord runs condition on 16 opposite-label endpoint pairs per system, whereas 2D collar runs fund boundary discovery from the shared budget $B$.

\paragraph{One-dimensional cross-regime chords.}
On the coarse 9-station test (Table~\ref{tab:boundary-interpolation}, Part~A, $B=144$), on-chord bracketing cuts RMSE $7.5\times$ versus naive linear blending ($0.030$ bridged and $0.028$ abstaining vs.\ $0.227$).  Part~B evaluates 320 fresh odd-dyadic test stations placed at $\{53,155,\dots,1997\}/2048$ so test points never hit bisection midpoints (bracket width $2^{-7}\approx 0.0078$, $0.8\%$ abstention).  Fitted to the identical sample points, an unsplit 1D GP oscillates across step jumps ($0.265$ RMSE, worse than naive linear blending at $0.216$).  Splitting across $[s^-,s^+]$ lowers bridged RMSE to $0.046$ (branch-linear) and $0.042$ (branch GP).  On the same $99.2\%$ non-abstained mask, those errors drop to $0.035$ and $0.030$ (versus $0.078$ unsplit 2D GP and $0.113$ Jump GP), and excluding three-crossing Driven-FHN chord~12 lowers branch GP further to $0.020$.  Physics sets the margin: branch splitting cuts error $2\times$ to $3\times$ on steep FHN transitions, whereas smooth 2D GP edges ahead across the Brusselator's continuous square-root kink ($0.013$ vs.\ $0.026$).

\paragraph{Two-dimensional near-boundary regions.}
Inside held-out near-boundary collars ($\operatorname{dist}(\theta,\Sigma)\le 0.08$; Table~\ref{tab:collar-interpolation}, Figure~\ref{fig:boundary-interpolation}D), Local Jump GP ($0.252$) and Axis-aligned Treed GP ($0.240$) both trail Global smooth GP ($0.192$) at $B=144$ because axis splits and sparse local planes misalign with curved oblique transitions.  Allocating $B/2$ queries to midpoint witnesses in Boundary-aware GP cuts three-system collar RMSE $2.44\times$ to $0.079\pm 0.082$ (reaching $0.068$ at $B=192$), with a $5.8\times$ drop on Autonomous FHN ($0.297$ to $0.051$).  Gains remain consistent across $25/75$, $50/50$, and $75/25$ interior-to-witness splits ($0.080$, $0.079$, $0.076$).  Witness routing also improves Boundary-aware PQK over Global PQK for $B\ge 96$ ($0.152$ vs.\ $0.191$ at $B=144$), though classical Mat\'ern-5/2 GPs remain nearly twice as accurate on these smooth low-dimensional branches.

\subsection{Summary of Auxiliary Forecasting and Quantum Checks}
\label{sec:auxiliary-summary}

Two standalone auxiliary benchmarks in Appendix~\ref{app:auxiliary} test modeling assumptions outside the main mapping loop.  On corrupted-history rollout forecasting, a direct gated recurrent unit (Direct GRU) wins 174/288 held-out comparisons ($60.4\%$ across 1,152 models).  Dissipative port-Hamiltonian ($23.6\%$) and Neural ODE ($15.3\%$) follow, while conservative Hamiltonian wins only $0.7\%$ because energy conservation conflicts with damping and forcing.  A separate small-circuit Qiskit-Qulacs check evaluates planted-index Grover circuits independently of ODE mapping.

\section{Practical Guidance and Limitations}
\label{sec:scientific-interpretation}

Across Section~\ref{sec:results}, no single heuristic wins on every task: method choice depends on simulator access and whether the goal is interior coverage, boundary bracketing, or waveform prediction.  We translate these findings into an access-routing guide and summarize the main limitations.

\begin{figure*}[tp]
\centering
\includegraphics[width=\textwidth]{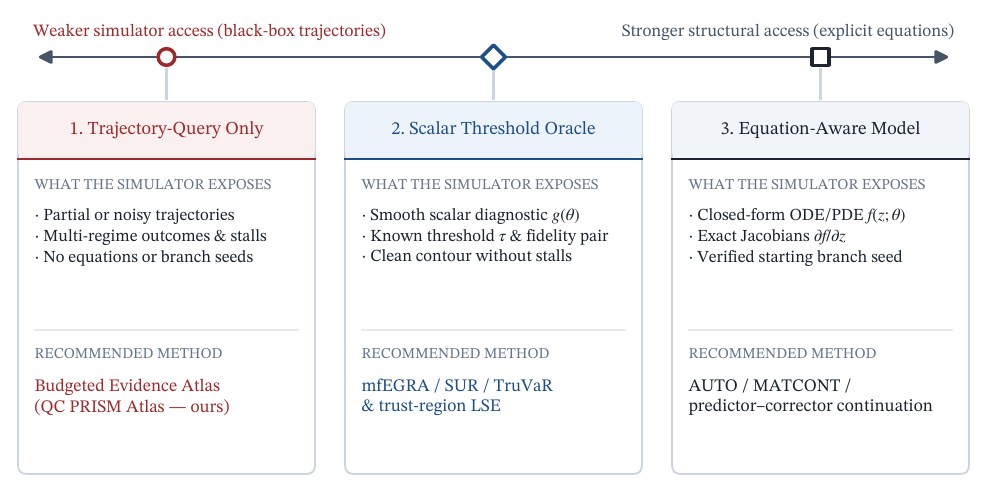}
\caption{\textbf{Select a mapping method according to the simulator structure available \citep{chaudhuri2021mfegra,ngo2026trlse,dhooge2003matcont}.}  Simulator access strengthens from left to right.  Budgeted Evidence Atlas (left) handles noisy multiclass black-box trajectories, while multifidelity level-set estimation (LSE) rules such as mfEGRA or trust-region LSE (middle) handle smooth scalar thresholds.  Root-corrected continuation such as AUTO or MatCont (right) applies whenever explicit equations, Jacobians, and branch seeds are known.}
\label{fig:access-routing}
\end{figure*}

\subsection{Choosing a Mapping Method by Simulator Access}

Figure~\ref{fig:access-routing} turns Section~\ref{sec:results} into a practical access-routing guide.  Use numerical continuation whenever equations, Jacobians, and branch seeds are available (Table~\ref{tab:continuation-control}), and use multifidelity level-set rules for smooth scalar thresholds~\citep{chaudhuri2021mfegra,ngo2026trlse}.  Apply Budgeted Evidence Atlas when a black-box simulator returns partial or noisy multiclass trajectories under a tight verification budget (Figures~\ref{fig:observation-stress} and~\ref{fig:verification-budget}):
\begin{enumerate}
    \item Fix the parameter box, sampling measure $\Measure$, regime hierarchy, and corroboration schedule before querying (Section~\ref{sec:problem-formulation}).
    \item Specify the primary scientific priority, choosing among interior coverage, rare discovery, boundary bracketing, or cost-weighted balance.
    \item Use fast screening solely to rank candidate queries, reserving high-fidelity corroboration for novel, conflicting, unresolved, and scheduled points (Subsection~\ref{sec:evidence-rules}).
    \item Report discovery mass, spatial risk, abstention, ambiguity, witness geometry, and wall time together as one evaluation vector (Subsection~\ref{sec:mass-bounds}).
    \item Freeze $(\Atlas,\WitnessLedger)$ before running the held-out reference evaluation.
    \item Fit separate per-regime branches across narrowed brackets for near-boundary prediction, and check chords for multiple crossings (Subsection~\ref{sec:boundary-interpolation}).
\end{enumerate}

\subsection{Limitations and Open Challenges}
\label{sec:limitations}

\paragraph{Parameter dimension, abstention, and curve coverage.}
Every atlas here is finite, axis-aligned, and resolution-specific over 1D and 2D parameter boxes, with one unseen analytical test system (Brusselator).  Rotated coordinates, nuisance dimensions, and higher-dimensional manifolds remain open.  Conservative cell-resolution rules yield Brusselator abstention rates of \HoldoutRejectionRange{} (Figures~\ref{fig:holdout-prediction-sets} and~\ref{fig:discovery-map-curves}), and slow-relaxation strips cap $R_{\mathrm{discovery}}$ at $0.547$.  Even active pointwise witnesses leave unsampled arc gaps along $b=1+a^2$ ($0.429$ best 90th-percentile miss; Figures~\ref{fig:independent-boundary-evidence} and~\ref{fig:boundary-precision-distance}, Table~\ref{tab:brusselator-boundary-evidence}) unless paired with tangential continuation.

\paragraph{Curved boundaries, multi-crossing tongues, and finite horizons.}
Projecting off-chord witnesses degrades along curved boundaries ($0.131$ RMSE; Table~\ref{tab:boundary-interpolation}), while Proposition~\ref{prop:chord-bracket} guarantees pure exterior legs only under a single crossing.  Thin folded tongues such as Driven-FHN chord~12 cross three times (Figure~\ref{fig:atlas-boundary-coverage}B) and lift branch-linear RMSE to $0.203$.  Finite windows certify chaos persistence only up to $T_{\max}$, and our fixed $0\text{--}1$ sensor uses heuristic sample-variance subtraction rather than asymptotic drift subtraction~\citep{gottwald2009implementation,gottwald2016review} (Appendix~\ref{app:diagnostics}).  Likewise, floating-point corroboration does not replace interval-enclosure proofs (Section~\ref{sec:related-work}), and all benchmarks integrate nondimensional ODEs with no clinical or PDE claims.

\paragraph{Cross-physics pilot transfer and quantum scope.}
Sixteen-query pilot features trained on oscillators do not transfer reliably to the unseen chemical Brusselator ($0.110$ ridge regret vs.\ $0.070$ fixed; Table~\ref{tab:selector-controls}), and conservative Hamiltonian priors clash with damped, forced dynamics ($2/288$ wins; Table~\ref{tab:latent-models}).  Because partition boxes split state-dependently, our contextual router carries no adversarial master-bandit regret guarantee (Subsection~\ref{sec:diagnostic-policies}), and our fixed-kernel GP comparator does not replace specialized level-set software.  Finally, all auxiliary circuit runs (Appendix~\ref{app:auxiliary}) and classically simulated PQK maps omit coherent ODE oracles and QRAM and make no quantum speedup claims.

\section{Conclusion}
\label{sec:conclusion}

\qcprism{} Atlas builds black-box dynamical phase maps around one guiding design principle: confirmed transition evidence must survive spatial refinement.  By coupling an adaptive box tree to a permanent witness ledger and pricing screening, corroboration, and bracket halving per wall-clock second (Section~\ref{sec:budgeted-evidence-atlas}), our algorithm preserves boundary brackets across box splits without letting noisy screens corrupt confirmed regimes~\citep{chaudhuri2021mfegra}.

Every experimental program in Section~\ref{sec:results} reinforces the same multi-objective reality.  Policy rankings reverse cleanly between interior-coverage leaders (Uniform, Sobol, Jump-GP, and BALPI; Tables~\ref{tab:brusselator-holdout} and~\ref{tab:r2-phase-map-baselines}) and boundary-tracking leaders (Budgeted Evidence, Atlas gain, and Corroboration-aware transition atlas; Tables~\ref{tab:driven-fhn-transition-evidence}, \ref{tab:brusselator-boundary-evidence}, and~\ref{tab:r2-phase-map-baselines}).  Active regime mapping therefore demands a multi-metric evaluation vector rather than a single scalar score~\citep{sadinle2019setvalued,clopper1934confidence}.  On multi-tongue driven FHN, Budgeted Evidence retains the most persistent witnesses (\BudgetedWitnessCountCurrent{}; Figure~\ref{fig:independent-transition-evidence}) while cutting unresolved runs below both space-filling and unbudgeted boundary baselines (\BudgetedUnresolvedCurrent{}; Figure~\ref{fig:fhn-unresolved}, Table~\ref{tab:driven-fhn-transition-evidence}).  In our 800-run comparison across five two-dimensional systems, it is the only policy that preserves persistent witnesses across splits ($3.19$ overall; $3.98$ on interior-boundary systems), nearly halving median bracket width to $0.064$ and lifting verified boundary recall within distance $0.02$ to $0.177$ while trading modest global interior accuracy against Jump-GP ($0.874$) and BALPI ($0.865$) (Table~\ref{tab:r2-phase-map-baselines}).  Downstream, routing separate smooth branches across narrowed brackets removes artificial spikes along 1D chords~\citep{marron2015amplitude,geifman2017selective} and cuts 2D near-boundary RMSE at $B=144$ by $2.44\times$ relative to global GP and $3.19\times$ relative to local Jump GP~\citep{park2022jumpgp} (Tables~\ref{tab:boundary-interpolation} and~\ref{tab:collar-interpolation}).

Together with \qcprism{} Search~\citep{tirhekar2026qcphastsearch}, these findings point toward a wider frontier in computational dynamics and topology.  The next open challenge is to uncover every connected transition component, certify global phase-map and attractor homology via Betti numbers $(\beta_0,\beta_1,\dots)$~\citep{cohensteiner2007stability,niyogi2008homology}, and trace full transition manifolds to geometric tolerance at measured cost.

\paragraph{Code availability.}
Source code, benchmark setups, numerical verifiers, and evaluation scripts reside at \url{https://github.com/CVC-Lab/QC-PHAST-ML-AAAI} and \url{https://github.com/Phantom-Harsh/Thesis-MSCS} (currently access-controlled while companion submissions are under review; archives and run records are available from the authors upon request).

\appendix

\section{Definitions, Evidence Tiers, and Comparison with QC PRISM Search}
\label{app:evidence-semantics}

\qcprism{} Atlas builds a finite, protocol-relative map of confirmed evidence over \emph{parameter space}.  Fixing one parameter vector $\theta\in\ThetaSpace$ initiates a five-stage mapping chain:
\[
  \theta
  \longmapsto \Phi_\theta
  \longmapsto Y_{0:T}(\theta)
  \longmapsto D_T(\theta)
  \longmapsto \Atlas(\theta).
\]
Starting from a control parameter vector $\theta\in\ThetaSpace$, the first map $\theta\mapsto\Phi_\theta$ specifies the state-space dynamical system governed by Eq.~\eqref{eq:simulator}, and $\Phi_\theta\mapsto Y_{0:T}(\theta)$ simulates a finite-horizon observed trace over $[0,T]$ from baseline initial state $z_0$ (or from perturbed state $z_0'$ during corroboration).  Next, $Y_{0:T}(\theta)\mapsto D_T(\theta)$ extracts the eight-field regime descriptor of Subsection~\ref{sec:virtual-sensors} from that trace, and $D_T(\theta)\mapsto\Atlas(\theta)$ stores the resulting cell assignment in the adaptive box partition $\Atlas$ (alongside any opposite-label bracket added to $\WitnessLedger$).

\begin{figure}[t]
\centering
\includegraphics[width=\linewidth]{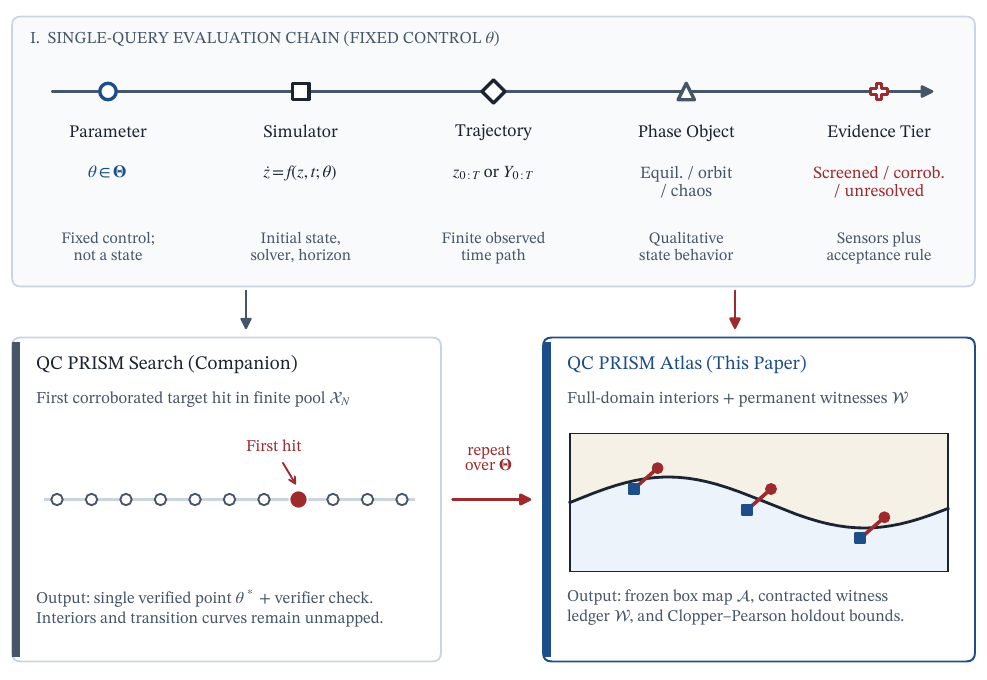}
\caption{\textbf{One parameter query samples a finite-time state-space trajectory; repeating that chain across $\ThetaSpace$ builds an evidence-backed parameter atlas \citep{tirhekar2026qcphastsearch,jakeman2025trustworthy}.}  Along the top row (left to right), fixing a parameter vector $\theta\in\ThetaSpace$ specifies the simulator $\dot z=f(z,t;\theta)$, observed trajectory trace $Y_{0:T}(\theta)$, phase-space invariant object, and evidence status (screened, corroborated, or unresolved, encoded by $D_T(\theta)$).  The bottom row shows how actively repeating this evaluation across $\ThetaSpace$ extends first-hit \emph{\qcprism{} Search} into full-domain \qcprism{} Atlas mapping, producing interior box cells $\Atlas$ and permanent opposite-label boundary witnesses $\WitnessLedger$.}
\label{fig:scientific-object-ladder}
\end{figure}

Holding $\theta$ fixed while varying initial states yields a state-space \emph{phase portrait} containing equilibria, limit cycles, invariant tori, chaotic attractors, and initial-condition \emph{basins of attraction} (in extended space $\R^{d_z}\times S^1$ for periodically forced flows).  Varying $\theta$ across $\ThetaSpace$ at fixed $z_0$ instead yields a \emph{parameter-space regime map} (Figure~\ref{fig:linked-atlas}), whose subsets we call \emph{parameter regions} or \emph{regime interiors} rather than basins.  Figure~\ref{fig:scientific-object-ladder} and Table~\ref{tab:qcphast-evolution} show how repeating this evaluation chain across $\ThetaSpace$ extends first-hit \emph{\qcprism{} Search}~\citep{tirhekar2026qcphastsearch} into full-domain mapping.

\begin{table}[t]
\centering
\small
\caption{Task-level comparison of first-hit \emph{\qcprism{} Search}
\citep{tirhekar2026qcphastsearch} and full-domain \qcprism{} Atlas across the
shared nonlinear oscillator suite (related figures: Figures~\ref{fig:linked-atlas},
\ref{fig:method-overview}, and~\ref{fig:scientific-object-ladder}).}
\label{tab:qcphast-evolution}
\begin{tabularx}{\linewidth}{@{}L{0.17\linewidth}Y Y@{}}
\toprule
Aspect & \emph{\qcprism{} Search} & \qcprism{} Atlas \\
\midrule
Scientific output & Finite-pool guide for finding the first verified target parameter,
paired with boundary, reversible-oracle, and hardware checks & Finite
parameter-space regime map ($\Atlas$) with permanent opposite-label witnesses ($\WitnessLedger$) and
transition-bracketed cross-regime interpolation \\
Primary decision & Select a first-hit search policy matching the observable feedback
and pre-search validity checks & Allocate measured simulator runtime among fast
screening, high-precision corroboration, and witness bisection \\
Evidence model & Fixed criticality score, cutoff threshold, and verified binary target predicate &
Provisional trajectory descriptors, corroborated exact labels, unresolved states ($\bot$),
conditional chord brackets, and held-out reference bounds \\
Evaluation & Verified queries to first hit and sensitivity to score calibration,
label noise, and reversible gate cost & Discovered-family mass, spatial map
risk, abstention, ambiguity, transition geometry, near-boundary RMSE, and measured wall time \\
Quantum scope & Boyer-Brassard-H\o yer-Tapp (BBHT) query reference, fault-tolerant reversible gate ledger, and
planted-string hardware circuits & Standalone auxiliary circuit benchmark and
classically simulated projected quantum kernel (PQK) surrogate baselines \\
\bottomrule
\end{tabularx}
\end{table}

\paragraph{Four separate evidence tiers.}
All four experimental programs in Subsection~\ref{sec:experimental-design} separate four distinct evidence tiers.  \textbf{Screened} labels are fast provisional estimates used solely for surrogate ranking, whereas \textbf{accepted} (or \textbf{corroborated}, as used throughout the main text) labels pass full residual, recurrence, variational Lyapunov, extended-horizon ($4T_a$), and perturbed-start consensus checks.  \textbf{Reference-evaluated} metrics score a frozen atlas once on fresh uniform holdout draws, sitting below \textbf{rigorously verified} formal interval-arithmetic or Conley-index proofs~\citep{arai2009database,bush2012framework,matsue2011rigorous,chen2013flowstar}.

\section{Benchmark Equations, Domains, and Numerical Protocols}
\label{app:systems}

This appendix documents the governing equations, parameter domains, initial conditions, and numerical integration schedules used across our primary, confirmatory, and cross-regime interpolation benchmarks.

\subsection{Shared ODE Notation and Integration Rules}

For state $z(t)\in\R^{d_z}$ and parameter $\theta\in\ThetaSpace$, every simulator integrates
\[
  \dot z(t)=f(t,z(t);\theta),\qquad z(0)=z_0,
\]
in dimensionless state and time coordinates.  When measuring Euclidean distances, box widths, or boundary tolerances, we rescale searched parameters affinely onto the unit hypercube $[0,1]^{d_\theta}$.  All ODE integrations run directly in the original unrescaled model coordinates.

For periodically forced oscillators, the forcing period $T_f$ follows each model's convention.  We use $T_f=2\pi/\Omega$ for the driven pendulum and Duffing oscillator under angular frequency $\Omega$, and $T_f=2\pi/\omega$ for the cubic forced FHN model in Subsection~\ref{app:interp-specs}.  By contrast, the polynomial driven and coupled FHN models use cyclic frequency $\nu$ inside $\cos(2\pi\nu t)$, giving $T_f=1/\nu$.  At low forcing frequencies where $T_f$ is large, integration windows expand automatically to span at least $N_r$ full cycles:
\[
  T_r=\max\{T_{r,0},N_rT_f\},\qquad
  n_r=\left\lceil n_{r,0}\frac{T_r}{T_{r,0}}\right\rceil,
  \quad r\in\{\mathrm{screen},\mathrm{accept}\},
\]
where $(T_{r,0},n_{r,0})$ are the baseline horizon and sample count in Table~\ref{tab:numerical-schedules} and $N_r$ is the minimum forcing-cycle floor.

\subsection{Driven Pendulum}

With unwrapped angle $\vartheta\in\R$ and angular velocity $\omega\in\R$, the forced damped pendulum obeys
\begin{align}
  \dot\vartheta &= \omega,\\
  \dot\omega &= -\frac{g}{\ell}\sin\vartheta-c\omega
  +A\cos(\Omega t).
\end{align}
We fix gravitational acceleration $g=9.81$, pendulum length $\ell=1$, and forcing angular frequency $\Omega=1$, while sweeping damping $c\in[0,0.8]$ and forcing amplitude $A\in[0,2]$ (written $\gamma$ and $A_d$ in Section~\ref{sec:benchmarks} and Figure~\ref{fig:multisystem-gallery}A).  Baseline runs start from initial condition $(\vartheta_0,\omega_0)=(0.7,0)$, and multistart draws cover $[-\pi,\pi]\times[-2,2]$.  We evaluate stroboscopic recurrence on unwrapped trajectory samples over the post-burn-in tail $[T_0,T]$, where $T_0=\tau T$ and $\tau\in(0,1)$ is the burn-in fraction from Table~\ref{tab:numerical-schedules}.  The average rotation rate (mean angular velocity) on this tail is
\[
  r_\vartheta=\frac{\vartheta(T)-\vartheta(T_0)}{T-T_0}.
\]
Periodic orbits with $|r_\vartheta|>0.05$ are classified as rotational (unbounded angular progression), and otherwise as librational (bounded oscillation).  Under the frozen parameter box $c\in[0,0.8]$ and $A\in[0,2]$, trajectories either decay to equilibrium on the $A=0$ edge or settle into bounded libration across the damped interior ($0$ rotational cells), leaving an edge-only transition boundary.

\subsection{Duffing Oscillator}

For position $q$ and velocity $p$, the driven double-well Duffing oscillator~\citep{duffing1918} evolves as
\begin{align}
  \dot q &= p,\\
  \dot p &= F\cos(\Omega t)-cp-\alpha q-\beta q^3.
\end{align}
We fix linear stiffness $\alpha=-1$, cubic stiffness $\beta=1$, and forcing angular frequency $\Omega=1.2$, and sweep damping $c\in[0.05,0.5]$ and forcing amplitude $F\in[0,0.8]$ from $(0.1,0)$ (with position $q$, damping $c$, and forcing $F$ written $x$, $\delta$, and $\gamma_d$ in Figures~\ref{fig:multisystem-gallery}B and~\ref{fig:multisystem-waveforms}A; multistart sweeps cover $[-2,2]^2$).  Forcing a double well generates period locks, well-to-well jumps, multistable coexistence, and finite-horizon chaos.  Whenever different starting states disagree in the multistart check, the record logs explicit ambiguity.

\subsection{Van der Pol Oscillator}

The autonomous planar Van der Pol oscillator~\citep{vanderpol1926} evolves position $q$ and velocity $p$ as
\begin{align}
  \dot q &= p,\\
  \dot p &= \mu(1-q^2)p-q,
\end{align}
swept across the nonlinear damping parameter $\mu\in[-3,3]$ (distinct from the sampling probability measure $\Measure$ in the main text) from initial state $(q_0,p_0)=(1,0)$.  Here $\mu<0$ collapses to a stable origin, $\mu>0$ settles onto one global limit cycle, and $\mu=0$ is a conservative linear center.  This benchmark provides a 1D mapping control and tests our planar Poincar\'e-Bendixson chaos guard.

\subsection{FitzHugh-Nagumo Family}

Across the primary and confirmatory atlas suites, single-unit FHN uses the polynomial model~\citep{fitzhugh1961,nagumo1962}:
\begin{align}
  \dot v &= (1-v)v(v-a)-w+I+A\cos(2\pi\nu t),\label{eq:appendix-fhn-v}\\
  \dot w &= \epsilon(v-bw).\label{eq:appendix-fhn}
\end{align}
Here $v$ is membrane voltage, $w$ is the slow recovery variable, $(a,b)$ are recovery constants, $\epsilon$ is the timescale ratio, $I$ is input current, $A$ is forcing amplitude, and $\nu$ is cyclic forcing frequency.  The autonomous 1D suite fixes $(a,b,\epsilon,A,\nu)=(0.25,1,0.01,0,0.02)$ and varies $I\in[-0.1,0.5]$ from $(0,0)$.  Its Jacobian trace vanishes near $I\approx 0.1355$ inside the search interval (and near $I\approx 0.6168$ outside it).  The driven 2D suite fixes $(a,b,\epsilon,I)=(0.25,1,0.01,0.1)$ and sweeps $A\in[0,0.05]$ and $\nu\in[0.005,0.05]$ from $(0,0)$, where $f\equiv\nu$ in the main text.  This domain examines a sub-box of the forcing plane studied by \citet{hellen2025drivenfhn}, while our verifier computes every label independently.

For two diffusively coupled, anti-phase-driven neurons,
\begin{align}
  \dot v_1 &= (1-v_1)v_1(v_1-a)-w_1+I
    +A\cos(2\pi\nu t)+\kappa(v_2-v_1),\\
  \dot w_1 &= \epsilon(v_1-bw_1),\\
  \dot v_2 &= (1-v_2)v_2(v_2-a)-w_2+I
    +A\cos(2\pi\nu t+\pi)+\kappa(v_1-v_2),\\
  \dot w_2 &= \epsilon(v_2-bw_2),
\end{align}
we fix $(a,b,\epsilon,I,\nu)=(0.25,1,0.01,0.1,0.02)$ with anti-phase drive offset $\phi=\pi$ on the second unit (Table~\ref{tab:system-domains}), and sweep forcing amplitude $A\in[0,0.05]$ and coupling strength $\kappa\in[0,0.5]$ from $z_0=(0,0,0.02,0)$.  Because the two drives sit half a cycle out of phase when $A>0$, exact synchronization $(v_1,w_1)=(v_2,w_2)$ is invariant only at $A=0$.  For $A>0$, we measure approximate in-phase closeness over the post-burn-in tail index set $\mathcal T=\{i:t_i\ge \tau T\}$ via the normalized root-mean-square (RMS) gap
\[
  e_{\mathrm{sync}}=
  \frac{\left[|\mathcal T|^{-1}\sum_{i\in\mathcal T}
  \|(v_{1,i},w_{1,i})-(v_{2,i},w_{2,i})\|_2^2\right]^{1/2}}
  {\max\{1,\max_j\operatorname{range}_{\mathcal T}z_j\}},
\]
where $z_j$ denotes the $j$-th state coordinate.  We label $e_{\mathrm{sync}}\le 0.05$ as synchronized, $e_{\mathrm{sync}}\ge 0.2$ as desynchronized, and intermediate values as partially synchronized.

\subsection{Lorenz-63}

The three-dimensional Lorenz-63 convective flow~\citep{lorenz1963} obeys
\begin{align}
  \dot x &= \sigma(y-x),\\
  \dot y &= x(\rho-z)-y,\\
  \dot z &= xy-\beta z,
\end{align}
fixing Prandtl and geometric parameters $(\sigma,\beta)=(10,8/3)$ and sweeping the Rayleigh parameter $\rho\in[0,50]$ from $(1,1,1)$.  It tests equilibria, temporary chaotic transients, chaos persisting through $T_{\max}=4T_a$, and horizon-consensus checks.

\subsection{Withheld Brusselator}

The unseen chemical Brusselator~\citep{prigogine1968brusselator} evolves dimensionless reactant concentrations $(x,y)$ under feed and rate parameters $(a,b)$ as
\begin{align}
  \dot x &= a-(b+1)x+x^2y,\\
  \dot y &= bx-x^2y,
\end{align}
over $a\in[0.5,2]$ and $b\in[0.5,6]$ from $(1.2,2.4)$.  Its unique steady state $(x^\star,y^\star)=(a,b/a)$ has Jacobian trace $b-1-a^2$ and determinant $a^2>0$, defining the exact Hopf parabola
\[
  \Gamma_{\mathrm H}=\{(a,b):b=1+a^2\}.
\]
This curve stays hidden during mapping and policy selection and serves solely to evaluate frozen boundary accuracy~\citep{deabreu2026brusselator}.

\subsection{Parameter Domains and Initial States}

\begin{longtable}{@{}L{0.15\textwidth}L{0.27\textwidth}L{0.32\textwidth}L{0.18\textwidth}@{}}
\caption{Searched parameter domains, fixed structural parameters, and baseline
initial conditions across the eight primary and confirmatory atlas benchmarks.
The suite comprises three 1D parameter domains (Van der Pol, autonomous FHN, and
Lorenz-63) and five 2D domains (four forced or coupled oscillators plus the
withheld Brusselator, with $\phi=\pi$ denoting the anti-phase drive offset on
coupled FHN).  Related figures: Figures~\ref{fig:linked-atlas},
\ref{fig:multisystem-gallery}--\ref{fig:multisystem-waveforms},
\ref{fig:fhn-verified-regimes}, and~\ref{fig:brusselator-discovery}.}\label{tab:system-domains}\\
\toprule
System & Swept parameters & Fixed parameters & Initial state \\
\midrule
\endfirsthead
\toprule
System & Swept parameters & Fixed parameters & Initial state \\
\midrule
\endhead
Pendulum & $c\in[0,0.8]$, $A\in[0,2]$ & $g=9.81$, $\ell=1$, $\Omega=1$ & $(0.7,0)$ \\
Duffing & $c\in[0.05,0.5]$, $F\in[0,0.8]$ & $\alpha=-1$, $\beta=1$, $\Omega=1.2$ & $(0.1,0)$ \\
Van der Pol & $\mu\in[-3,3]$ & none & $(1,0)$ \\
FHN & $I\in[-0.1,0.5]$ & $a=0.25$, $b=1$, $\epsilon=0.01$, $A=0$, $\nu=0.02$ & $(0,0)$ \\
Driven FHN & $A\in[0,0.05]$, $\nu\in[0.005,0.05]$ & $a=0.25$, $b=1$, $\epsilon=0.01$, $I=0.1$ & $(0,0)$ \\
Coupled FHN & $A\in[0,0.05]$, $\kappa\in[0,0.5]$ & $a=0.25$, $b=1$, $\epsilon=0.01$, $I=0.1$, $\nu=0.02$, $\phi=\pi$ & $(0,0,0.02,0)$ \\
Lorenz-63 & $\rho\in[0,50]$ & $\sigma=10$, $\beta=8/3$ & $(1,1,1)$ \\
Brusselator & $a\in[0.5,2]$, $b\in[0.5,6]$ & none & $(1.2,2.4)$ \\
\bottomrule
\end{longtable}

\subsection{Screening and Corroboration Schedules}

Table~\ref{tab:numerical-schedules} contrasts fast screening runs $(T_s,n_s)$ with high-fidelity corroboration runs $(T_a,n_a)$ across all eight benchmarks.  Corroboration extends baseline integration horizons by $2.7\times$ to $3.3\times$ (prior to the extra $4T_a$ non-equilibrium consensus rerun) and increases sample counts by $3\times$ to $4\times$.  Minimum forcing-cycle floors increase by $2.5\times$ to $3\times$ ($20\to 60$ on pendulum and driven FHN, $30\to 80$ on coupled FHN, and $40\to 100$ on Duffing).  These stricter horizons filter out slowly decaying transients prior to label acceptance.

\begin{longtable}{@{}L{0.15\textwidth}rrrrrr@{}}
\caption{Baseline screening and corroboration schedules across the eight atlas
benchmarks.  We list the screening horizon and sample count $(T_s,n_s)$,
corroboration horizon and sample count $(T_a,n_a)$, minimum forcing-cycle floors
($s/a$ for screen and corroborate), and burn-in fraction $\tau$ (retaining tail
fraction $1-\tau$).  Non-equilibrium corroborations also require consensus at
$4T_a$, and Table~\ref{tab:verifier-stability} quantifies solver and horizon
sensitivity.  Related figures: Figures~\ref{fig:linked-responses}
and~\ref{fig:verification-budget}.}\label{tab:numerical-schedules}\\
\toprule
System & \shortstack[r]{Screen\\$T_s$} & \shortstack[r]{Screen\\$n_s$} & \shortstack[r]{Confirm\\$T_a$} & \shortstack[r]{Confirm\\$n_a$} & \shortstack[r]{Min cycles\\($s/a$)} & \shortstack[r]{Burn-in\\$\tau$} \\
\midrule
\endfirsthead
\toprule
System & \shortstack[r]{Screen\\$T_s$} & \shortstack[r]{Screen\\$n_s$} & \shortstack[r]{Confirm\\$T_a$} & \shortstack[r]{Confirm\\$n_a$} & \shortstack[r]{Min cycles\\($s/a$)} & \shortstack[r]{Burn-in\\$\tau$} \\
\midrule
\endhead
Pendulum & 200 & 2,048 & 600 & 8,192 & 20/60 & 0.50 \\
Duffing & 300 & 4,096 & 900 & 12,288 & 40/100 & 0.50 \\
Van der Pol & 150 & 2,048 & 500 & 8,192 & N/A & 0.60 \\
FHN & 2,000 & 4,096 & 6,000 & 12,288 & N/A & 0.60 \\
Driven FHN & 3,000 & 8,192 & 8,000 & 24,576 & 20/60 & 0.60 \\
Coupled FHN & 3,000 & 8,192 & 8,000 & 24,576 & 30/80 & 0.60 \\
Lorenz-63 & 80 & 4,096 & 240 & 16,384 & N/A & 0.50 \\
Brusselator & 120 & 2,048 & 400 & 8,192 & N/A & 0.60 \\
\bottomrule
\end{longtable}

Equilibrium cutoffs are $\epsilon_A=10^{-3}$ for tail amplitude and $\epsilon_v=10^{-4}$ for speed.  Lyapunov chaos thresholds $\epsilon_\lambda$ are $10^{-3}$ (pendulum, Duffing, Van der Pol, and Brusselator), $10^{-4}$ (FHN family), and $10^{-2}$ (Lorenz-63).  The $0\text{--}1$ chaos test uses cutoffs $0.3$ (regular) and $0.7$ (chaotic), flagging $(0.3,0.7)$ as unresolved.  Autonomous periodic orbits must show at least five returns, return error and period coefficient of variation ($\mathrm{CV}_P$) at most $0.05$, late-to-early amplitude ratio $r_A\in[0.8,1.25]$, and consensus at $4T_a$.

\subsection{Waveform Interpolation and Projected Quantum Kernel Setup}
\label{app:interp-specs}

Subsection~\ref{sec:boundary-interpolation} evaluates 1D chord and 2D collar interpolation across three 2D oscillators using the continuous signed amplitude score $h_{\mathrm{sys}}(\theta)=A_{\mathrm{tail}}(\theta)-A_{\mathrm{thr}}$ and binary regime tag $r(\theta)=\mathbf 1\{h_{\mathrm{sys}}(\theta)>0\}$.  Here $A_{\mathrm{thr}}$ is a system-specific amplitude threshold separating rest from oscillation, and $r(\theta)\in\{0,1\}$ marks whether the trajectory oscillates above that threshold:
\begin{itemize}
  \item \textbf{Autonomous FitzHugh-Nagumo (standard cubic form):} $\dot v = v - v^3/3 - w + I$, $\dot w = \epsilon(v + a - bw)$ with $(a,b)=(0.70,0.80)$, domain $(\epsilon,I)\in[0.05,0.14]\times[0.26,0.42]$, and large start $z_0=(2.0,0.5)$.  We integrate via \textrm{DOP853} ($10^{-7}$ relative, $10^{-9}$ absolute, max step $1.0$) over $t\in[0,520]$ with 401-point tail $[320,520]$, amplitude scale $3.87$, and cutoff $A_{\mathrm{thr}}=0.30$.  Along $\epsilon=0.08$, normal-form reduction places the Hopf crossing at $I^\star=0.33128134$ with eigenvalue crossing speed $d\operatorname{Re}\lambda/dI=0.815743$ and positive first Lyapunov coefficient $a_H=(2b-1-\epsilon b^2)/[8(1-\epsilon b^2)]=+0.07230185>0$~\citep{kuznetsov2006hopf,kuznetsov2023bifurcation}.  This positive coefficient confirms a subcritical transition whose outer spiking switch occurs at $I_{\mathrm{switch}}=0.32418$.
  \item \textbf{Brusselator (interpolation sub-box):} domain $(a,b)\in[0.70,1.80]\times[1.20,4.60]$ across $b=1+a^2$, starting at $z_0=(a+0.15,\,b/a-0.10)$.  We integrate via \textrm{Radau} ($10^{-6}$ relative, $10^{-8}$ absolute) over $t\in[0,260]$ with 401-point tail $[180,260]$, amplitude scale $8.34$, and cutoff $A_{\mathrm{thr}}=0.08$.
  \item \textbf{Periodically driven FitzHugh-Nagumo (cubic forced form):} $\dot v = v - v^3/3 - w + I + A\sin(\omega t)$, $\dot w = \epsilon(v+a-bw)$ with $(\epsilon,a,b)=(0.08,0.70,0.80)$, angular forcing frequency $\omega=0.18$ ($T_f=2\pi/\omega$), domain $(I,A)\in[-0.20,0.50]\times[0.00,0.65]$, and start $z_0=(0.05,-0.05)$.  We integrate via \textrm{DOP853} ($10^{-6}$ relative, $10^{-8}$ absolute, max step $1.0$) over $28T_f$ with 401-point tail $[18T_f,28T_f]$, scale $4.16$, and cutoff $A_{\mathrm{thr}}=1.25$.
\end{itemize}
For waveform interpolation, every parameter yields a 32-sample normalized cycle waveform $w(\varphi)$ over phase $\varphi\in[0,1]$.  Resting trajectories ($r(\theta)=0$ or tail range $<10^{-4}$) return their flat tail mean.  Oscillating tails are resampled linearly onto 32 points between the last two upward midpoint crossings (or a 64-sample peak-centered window if fewer than two crossings occur), following standard phase registration~\citep{marron2015amplitude}.  On each unit box $[0,1]^2$, a $33\times 33=1{,}089$ grid reserves $320$ held-out test cells and $769$ pool cells.  Midpoints between 4-neighbor cells with differing tags $r\ne r'$ discretize $\Sigma$, defining the hidden collar $\{\theta:\operatorname{dist}(\theta,\Sigma)\le 0.08\}$ ($61, 60, 39$ test cells per system).

\paragraph{Projected quantum kernel (PQK) comparator.}
Normalized 2D parameter coordinates $(u,v)\in[0,1]^2$ are shifted to centered coordinates $(u_c,v_c)=(u-0.5,v-0.5)$ and encoded into a classically simulated 4-qubit, three-layer data-reuploading circuit.  The circuit starts in $|0\rangle^{\otimes 4}$ and uses layer frequencies $s_\ell\in\{0.95,1.90,3.60\}$ with qubits indexed by $q\in\{0,1,2,3\}$.  Writing $R_Y$ and $R_Z$ for single-qubit Pauli-$Y$ and Pauli-$Z$ rotations, each layer applies $R_Y(s_\ell u_c)$ on $q_0$, $R_Y(s_\ell v_c)$ on $q_1$, $R_Y(s_\ell(u_c+v_c)/\sqrt{2})$ on $q_2$, and $R_Y(s_\ell(u_c-v_c)/\sqrt{2})$ on $q_3$.  It then applies $R_Z(1.35 s_\ell u_c v_c)$ on $q_0$ and $R_Z(s_\ell(u_c^2-v_c^2))$ on $q_2$, followed by a ring of two-qubit controlled-$Z$ ($\mathrm{CZ}$) gates on $(0,1),(1,2),(2,3),(3,0)$.

Exact statevector simulation evaluates $17$ Pauli expectations $F(u,v)\in[-1,1]^{17}$: all $12$ single-qubit $X_q,Y_q,Z_q$ terms ($q\in\{0,1,2,3\}$), $3$ nearest-neighbor correlators $Z_q Z_{q+1}$ ($q\in\{0,1,2\}$), and $2$ next-nearest pairs $X_0 X_2, X_1 X_3$, all measurable in the global $\{X^{\otimes 4},Y^{\otimes 4},Z^{\otimes 4}\}$ bases.  Standardized features $Z=(F-\mu_F)/(\sigma_F+10^{-6})$, where $\mu_F$ and $\sigma_F$ are the training-fold feature mean and standard deviation vectors, define an RBF kernel $k_{\mathrm{PQK}}(u,u')=\exp(-\gamma\|Z(u)-Z(u')\|_2^2)$.  Kernel ridge regression selects the kernel bandwidth $\gamma\in\{0.02,0.08,0.25\}$ and $\ell_2$ ridge penalty $\alpha\in\{10^{-3},10^{-2},10^{-1}\}$ via 3-fold cross-validation, while RBF support-vector classifier (RBF-SVC) branch routing selects $\gamma\in\{0.04,0.12,0.30\}$ and soft-margin penalty $C\in\{4,16,64\}$.

\subsection{Benchmark Roles and the Twelve-Class Driven-FHN Orbit Gallery}

\begin{figure*}[tp]
\centering
\includegraphics[width=\textwidth]{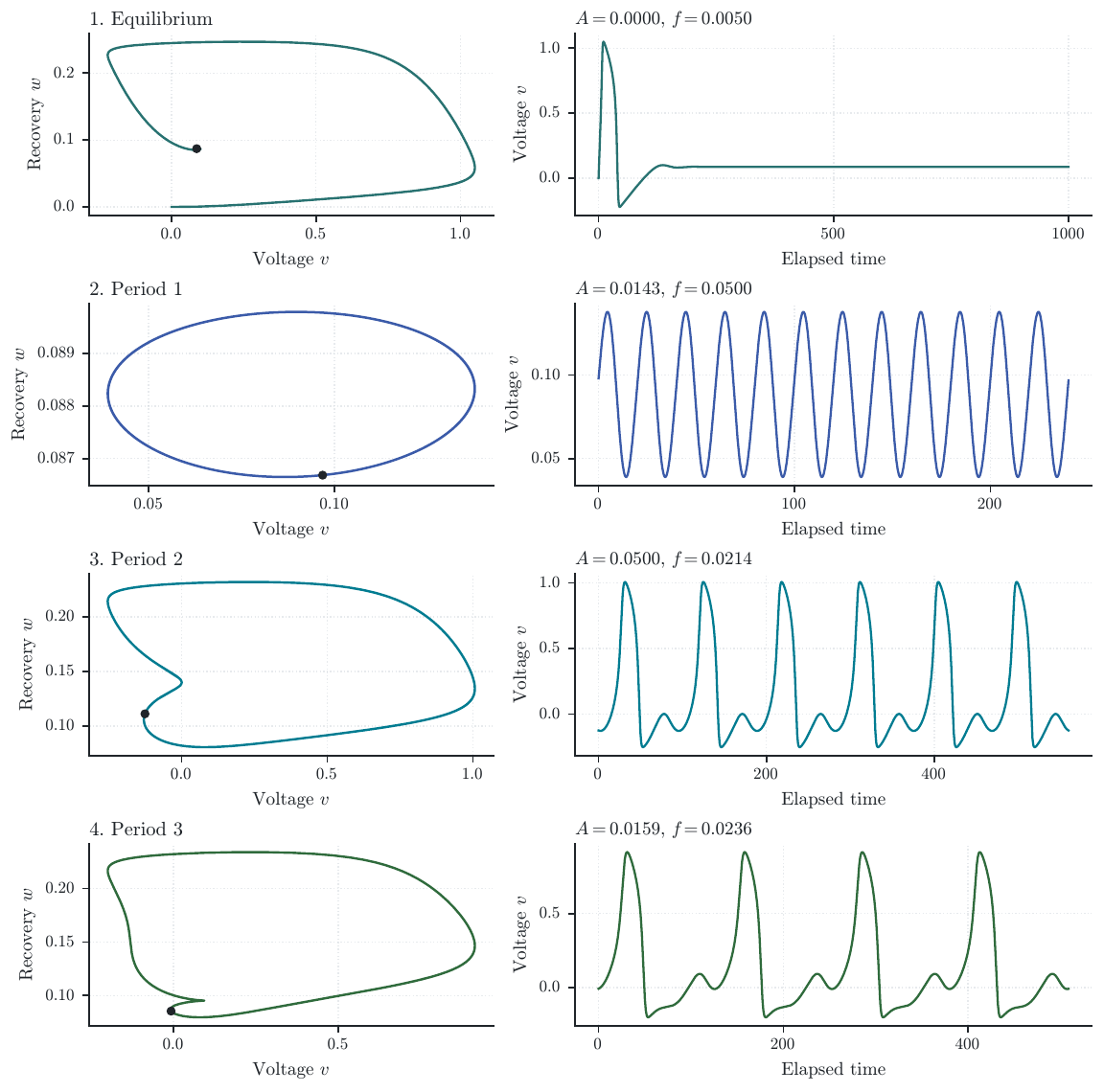}
\caption{\textbf{Driven-FHN classes 1 to 4 step from quiet rest through low-order $1{:}1$, $2{:}1$, and $3{:}1$ phase locks \citep{hellen2025drivenfhn}.}  Left panels show deterministically chosen $(v,w)$ state projections, and right panels show steady-state voltage traces $v(t)$ over five forcing cycles, matching the layout of Figure~\ref{fig:linked-responses}.  Here $1{:}1$, $2{:}1$, and $3{:}1$ denote period-1, period-2, and period-3 phase locks, where the oscillator completes one spike cycle every $q\in\{1,2,3\}$ forcing periods.  Each periodic lock forms a single closed loop $S^1$ in extended space $(v,w,\phi\in S^1)$, where $\phi$ is the forcing phase.}
\label{fig:driven-fhn-phase-gallery-low}
\end{figure*}

\begin{figure}[p]
\centering
\includegraphics[width=\linewidth]{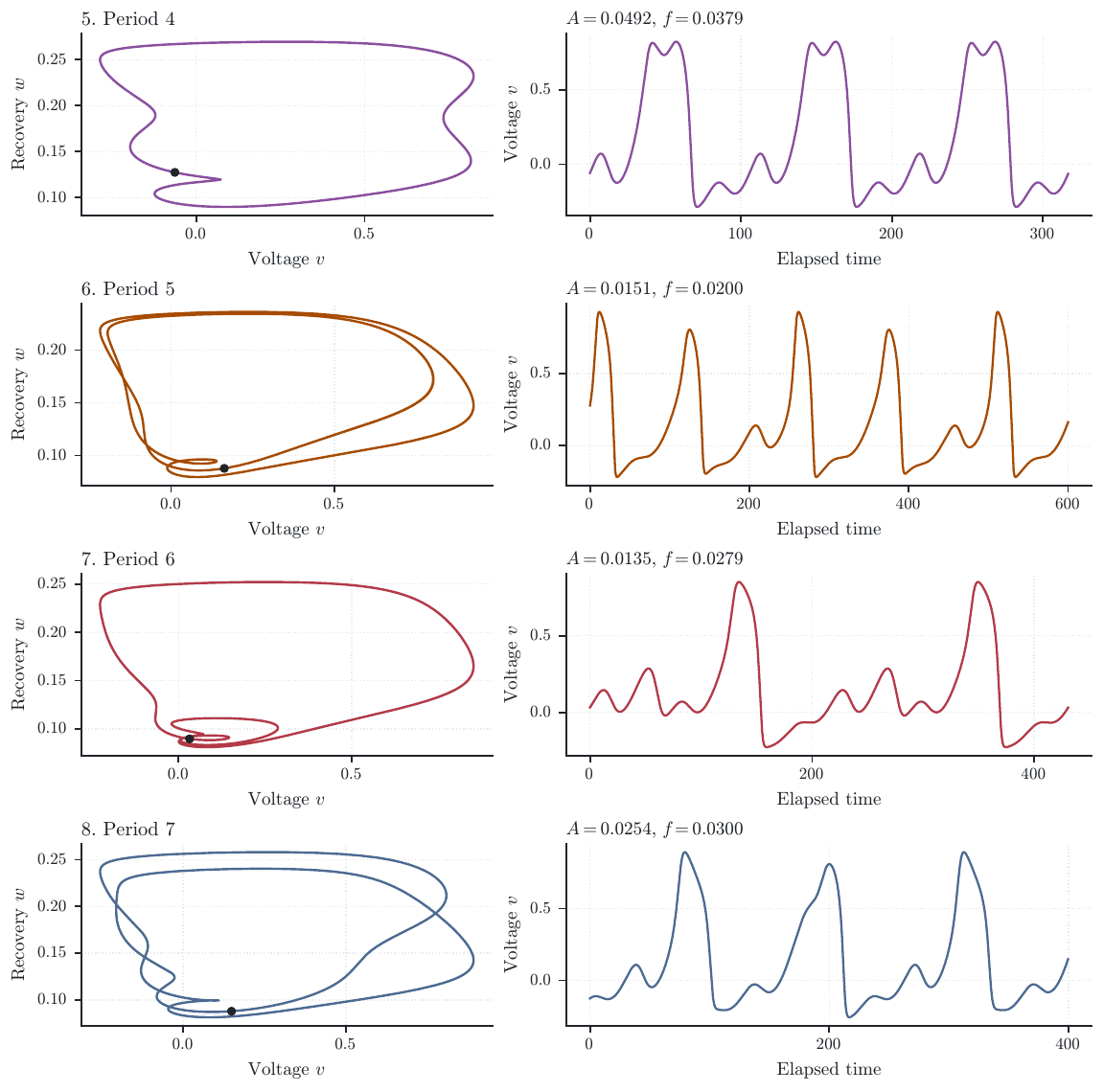}
\caption{\textbf{Intermediate subharmonic locks (classes 5 to 8, periods 4 to 7) weave nested small ripples with full spikes inside narrow Arnold tongues \citep{hellen2025drivenfhn}.}  These $4{:}1$ through $7{:}1$ phase locks complete one full cycle every $q\in\{4,5,6,7\}$ forcing periods.  Each orbit remains a single closed loop $S^1$ in extended space $(v,w,\phi\in S^1)$, while its planar $(v,w)$ projection alternates small subthreshold loops and full action potentials.}
\label{fig:driven-fhn-phase-gallery-middle}
\end{figure}

\begin{figure*}[tp]
\centering
\includegraphics[width=\textwidth]{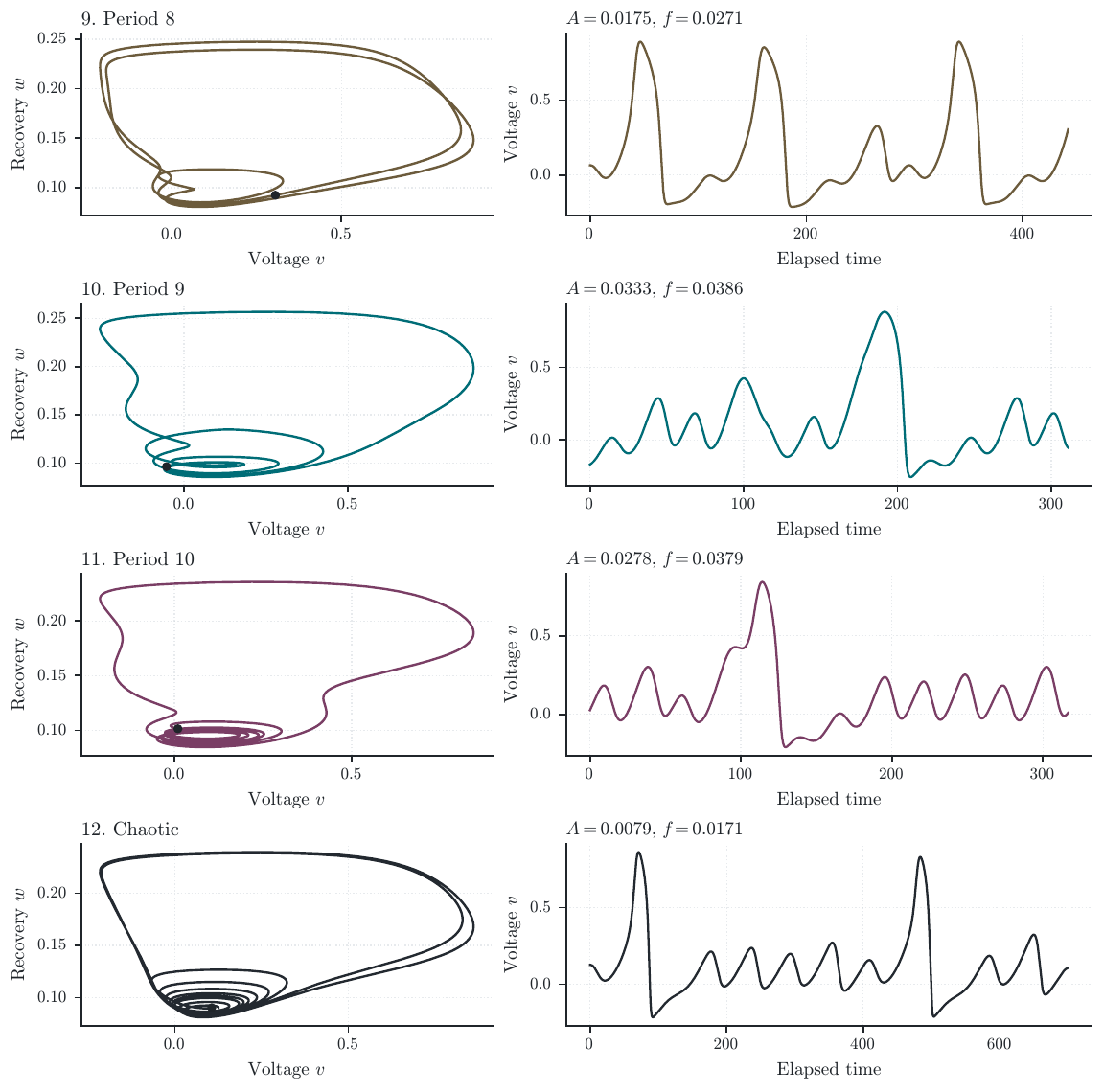}
\caption{\textbf{High-order locks (classes 9 to 11, periods 8 to 10) sit beside folded finite-horizon chaotic bursting (class 12) \citep{hellen2025drivenfhn,gottwald2016review}.}  Closed period-8, period-9, and period-10 $(v,w)$ orbits in rows 9 to 11 contrast with row 12, whose non-repeating folded chaotic band exhibits positive variational Lyapunov growth ($\widehat\lambda_{\max}>\epsilon_\lambda$) and $0\text{--}1$ chaos scores $\ge 0.7$.}
\label{fig:driven-fhn-phase-gallery-high}
\end{figure*}

These eight dynamical systems test complementary mapping challenges across Section~\ref{sec:results}.  One- and two-dimensional parameter boxes test geometric scaling, periodically forced oscillators test stroboscopic phase locking, and autonomous planar versus higher-dimensional or forced flows exercise the Poincar\'e-Bendixson chaos guard.  Coupled FHN tests synchronization diagnostics, and the withheld Brusselator tests out-of-distribution generalization on an unseen exact Hopf curve.  Figures~\ref{fig:driven-fhn-phase-gallery-low}, \ref{fig:driven-fhn-phase-gallery-middle}, and~\ref{fig:driven-fhn-phase-gallery-high} document all twelve corroborated regime classes appearing in the driven-FHN reference map of Figure~\ref{fig:linked-atlas}.

\section{Observation Noise, Regime Diagnostics, and Verification Rules}
\label{app:diagnostics}

Tentative screening tags and corroborated numerical labels are stored as separate records in \qcprism{} Atlas.  This appendix specifies the observation model, virtual sensors, acceptance cutoffs, extended-horizon state machine, and perturbed-start rules that maintain this separation.

\subsection{Observation Operator and Corruption Model}

Given a simulated state $z_i=z(t_i;\theta)\in\R^{d_z}$ on an even time grid and observed channel subset $J\subseteq\{1,\ldots,d_z\}$, the screened trace is
\[
  y_{ij}=m_{ij}\{z_{i,J_j}+\varepsilon_{ij}\},\qquad
  \varepsilon_{ij}\stackrel{\mathrm{iid}}{\sim}\mathcal N(0,\sigma^2),
  \qquad
  m_{ij}\stackrel{\mathrm{iid}}{\sim}\mathrm{Bernoulli}(1-p_{\mathrm{miss}}).
\]
We keep the binary mask $m$ alongside $y$ so missing entries filled with zero are never mistaken for true zeros.  Before evaluating screening sensors, each channel is interpolated linearly across its observed timestamps; if fewer than two samples survive, the run raises an explicit unresolved flag.

Three observation modes test increasing measurement difficulty:
\begin{description}
  \item[Full state.] All state channels observed with $(\sigma,p_{\mathrm{miss}})=(0,0)$.
  \item[Primary only.] Only channel $J=(1)$ observed with $(\sigma,p_{\mathrm{miss}})=(0,0)$.
  \item[Partial, noisy, missing.] All state channels $J=(1,\ldots,d_z)$ suffer Gaussian noise and random dropouts ($\sigma=0.02, p_{\mathrm{miss}}=0.2$ in the primary suite, and swept over a grid in the observation-stress experiment).
\end{description}
High-fidelity corroboration always runs a clean, full-state simulation at $(T_a,n_a)$ so noisy screening data guide exploration without contaminating confirmed evidence.

\subsection{Tail Extraction and Common Features}

Dropping the initial burn-in fraction $\tau\in(0,1)$ (listed in Table~\ref{tab:numerical-schedules}) leaves the post-burn-in tail indices $\mathcal T=\{i:t_i\ge \tau T\}$.  On $\mathcal T$, every run computes
\begin{align}
  A_{\mathrm{tail}} &:= \max_j\left(\max_{i\in\mathcal T}z_{ij}
                       -\min_{i\in\mathcal T}z_{ij}\right),\\
  v_{\mathrm{tail}} &:= \operatorname{median}_{i\in\mathcal I_{64}}
                       \|f(t_i,z_i;\theta)\|_2,\\
  r_A &:= \frac{A_{\mathrm{late}}}
                   {\max(A_{\mathrm{early}},\epsilon_{\mathrm{mach}})},
\end{align}
where $\mathcal I_{64}$ contains at most 64 uniformly spaced tail indices, $\epsilon_{\mathrm{mach}}$ is a machine-precision floor preventing division by zero, and $A_{\mathrm{early}}, A_{\mathrm{late}}$ denote tail amplitudes over the first and second halves of $\mathcal T$.  Corroboration and reference runs evaluate the direct right-hand-side (RHS) speed $\|f(t_i,z_i;\theta)\|_2$ on $\mathcal I_{64}$, whereas all three screening modes estimate $v_{\mathrm{tail}}$ via finite differences across tail points.  Let $s_i$ denote the linearly detrended primary state channel $z_{i,1}$ (distinct from the Poincar\'e crossing state $s_r$ defined below).  From its $K$ positive-frequency periodogram power values $S_k$, excluding the zero-frequency (DC) component, we compute the normalized spectral entropy
\[
  H_{\mathrm{spec}}(s)=
  -\frac{\sum_{k:p_k>0}p_k\log p_k}{\log K},\qquad
  p_k=\frac{S_k}{\sum_{r=1}^{K}S_r},
\]
where $p_k$ is the normalized spectral power at frequency index $k$ and $H_{\mathrm{spec}}(s)=0$ for a constant trajectory ($\sum_{r=1}^{K}S_r=0$).

\subsection{Equilibrium Detection}

Screening proposes an equilibrium only on unforced flows satisfying $A_{\mathrm{tail}}\le\epsilon_A$ and $v_{\mathrm{tail}}\le\epsilon_v$, using the cutoffs $\epsilon_A=10^{-3}$ and $\epsilon_v=10^{-4}$ from Appendix~\ref{app:systems}.  Corroboration averages the final $\max\{16,\lfloor n_{\mathrm{tail}}/100\rfloor\}$ tail points ($n_{\mathrm{tail}}=|\mathcal T|$) to obtain $(\bar t_T,\bar z_T)$, evaluates the residual $r_T=\|f(\bar t_T,\bar z_T;\theta)\|_2$, and builds the Jacobian $J_T$ via centered finite differences with step $h_j=10^{-6}\max\{1,|\bar z_{T,j}|\}$.  An equilibrium is accepted only when $r_T\le\epsilon_v$ and $\alpha_T=\max\operatorname{Re}\lambda(J_T)<0$.  Asymptotically stable hyperbolic equilibria ($\alpha_T<0$, such as stable nodes and foci) pass acceptance.  Saddles, unstable equilibria, and non-hyperbolic cases ($\alpha_T\ge 0$) fail acceptance and record their linearized stability classification solely as metadata.

\subsection{Periodic Orbit Detection in Autonomous Systems}

On autonomous non-equilibrium runs, we place an upward-crossing Poincar\'e section at the median of the widest-range coordinate.  Interpolating the final 16 crossings gives
\begin{align}
  \widehat P &= \operatorname{median}_r(t_{r+1}-t_r),\\
  \mathrm{CV}_P &= \frac{\operatorname{sd}_r(t_{r+1}-t_r)}{\widehat P},\\
  e_{\mathrm{return}} &= Q_{0.9}\!\left(
  \frac{\|(s_{r+1}-s_r)\oslash \Delta_z\|_2}{\sqrt{d_z}}
  \right),
\end{align}
where $t_r$ is the $r$-th crossing time and $s_r$ is the interpolated state at the $r$-th Poincar\'e crossing (distinct from the detrended scalar series $s_i$ above).  Here $\operatorname{sd}_r$ denotes the sample standard deviation across the final 16 crossing intervals, $\oslash$ denotes elementwise division by each coordinate's tail range $\Delta_{z,j}$ (with a machine-precision floor), and $Q_{0.9}$ is the 90th percentile.  Accepting a limit cycle requires at least five returns, $e_{\mathrm{return}}\le 0.05$, $\mathrm{CV}_P\le 0.05$, and amplitude ratio $r_A\in[0.8,1.25]$.  It also requires a regular $0\text{--}1$ chaos score ($\le 0.3$) and $\widehat\lambda_{\max}\le\epsilon_\lambda$, where $\epsilon_\lambda$ is the system-specific Lyapunov cutoff from Appendix~\ref{app:systems}~\citep{marwan2007recurrence}.

\subsection{Phase Locking in Periodically Forced Systems}

For forcing period $T_f$, let $z_r=z(t_0+rT_f)$ denote the stroboscopic state snapshot at forcing cycle $r$, where $t_0$ is the first post-burn-in snapshot time.  We accept the smallest lock period $q\in\{1,\ldots,16\}$ (requiring at least $4q$ tail cycles to test period $q$) satisfying
\[
  Q_{0.9}\bigl(\|z_{r+q}-z_r\|_2\bigr)
  \le 0.02\max\{1,\max_j\operatorname{range}(z_{r,j})\}.
\]
Acceptance also requires a regular $0\text{--}1$ chaos score ($\le 0.3$), steady tail amplitude, and $\widehat\lambda_{\max}\le\epsilon_\lambda$ under the system-specific Lyapunov cutoff $\epsilon_\lambda$ (plus rotation versus libration on the driven pendulum; Appendix~\ref{app:systems}).

\subsection{The $0\text{--}1$ Chaos Test}

The $0\text{--}1$ test separates regular motion from chaos directly from a scalar time series by projecting it onto random oscillatory coordinates.  Bounded growth scores near $0$ (regular), whereas diffusive growth scores near $1$ (chaotic).  Because fine continuous-time sampling can bias raw $0\text{--}1$ tests, we first compute
\[
  R_{\mathrm{over}}=
  \frac{\operatorname{range}(s)}
       {\max\{\operatorname{mean}|s_{i+1}-s_i|,
       \epsilon_{\mathrm{mach}}\max(1,\operatorname{range}(s))\}}
\]
and halve the sampling rate repeatedly while $R_{\mathrm{over}}>10$ and at least 200 samples remain, recording all decimation factors.  Centering $s$ and drawing random test angles $c\sim\mathrm{Uniform}(\pi/5,4\pi/5)$ drives the 2D translation coordinates
\begin{align}
  p_c(n)&=\sum_{j=1}^{n}s_j\cos(jc),&
  q_c(n)&=\sum_{j=1}^{n}s_j\sin(jc).
\end{align}
At lag $k$, our fixed implementation subtracts the sample-variance oscillatory term $\widehat{\operatorname{Var}}(s)(1-\cos(kc))/(1-\cos c)$ from the mean-square displacement.  This is a heuristic variance-subtracted $0\text{--}1$ variant distinct from the asymptotic squared-mean drift subtraction $\E[s]^2(1-\cos(kc))/(1-\cos c)$ of Gottwald and Melbourne~\citep{gottwald2009implementation,gottwald2016review}, so all labels reflect this fixed sensor.  We take the median lag-displacement correlation across the random test angles $c$ (8 test angles and lags $\le 0.05n$ in screening; 32 test angles and lags $\le 0.1n$ in corroboration).  Scores $\le 0.3$ indicate regular motion, scores $\ge 0.7$ indicate chaos, and values in $(0.3,0.7)$ remain unresolved.  Pairing this statistic with variational Lyapunov growth prevents single-test errors~\citep{toker2020detectingchaos}.

\subsection{Finite-Time Lyapunov Exponents and the Planar No-Chaos Guard}

To measure whether nearby trajectories diverge exponentially in the sense of \citet{lyapunov1892general}, corroboration integrates an evolving tangent perturbation vector $u(t)$ alongside the state ($\dot z=f(t,z;\theta)$ and $\dot u=J_f(t,z;\theta)u$, where $J_f$ is the vector-field Jacobian) following the variational QR/renormalization algorithm of \citet{benettin1980lyapunov}.  Here $u(t)$ is distinct from the unit random initial-state perturbation direction $u=g/\|g\|_2$ defined below.  We renormalize $\|u\|_2=1$ every $\Delta_r=\max\{0.25,T_f/4\}$ (forced) or $1.0$ (autonomous) across the first half of the tail, starting at $\tau T$ for duration $T_L=\max\{0.5(1-\tau)T,1.0\}$:
\[
  \widehat\lambda_{\max}=
  \frac{1}{T_L}\sum_r\log\|u(t_r+\Delta_r)\|_2.
\]
Accepting chaos requires both $\widehat\lambda_{\max}>\epsilon_\lambda$ and a $0\text{--}1$ score $\ge 0.7$, whereas periodic regimes require $\widehat\lambda_{\max}\le\epsilon_\lambda$.  By the Poincar\'e-Bendixson theorem, bounded trajectories of smooth autonomous 2D flows on $\R^2$ (Van der Pol, autonomous FHN, and Brusselator) cannot exhibit chaos.  If chaos criteria trigger while periodic checks fail on an autonomous 2D system, the verifier outputs \texttt{unresolved\_planar\_aperiodic}; periodically forced planar flows evolve in $\R^2\times S^1$, where chaos is permitted.  We verified the narrow chaotic band at Driven-FHN marker~4 ($A=0.0079365$, $\nu=0.0171429$ in Figures~\ref{fig:linked-atlas} and~\ref{fig:linked-responses}) independently across three integrators: explicit eighth-order Dormand-Prince (\textrm{DOP853}: $\widehat\lambda_{\max}=6.28\times 10^{-3}$, $0\text{--}1$ score $0.9518$), explicit fifth-order Runge-Kutta (\textrm{RK45}: $\widehat\lambda_{\max}=5.43\times 10^{-3}$, $0\text{--}1$ score $0.9709$), and implicit stiff \textrm{Radau} ($\widehat\lambda_{\max}=5.37\times 10^{-3}$, $0\text{--}1$ score $0.9736$).  All three exceed $\epsilon_\lambda=10^{-4}$ by more than fiftyfold with zero stroboscopic lock up to period $16$ and $3/3$ perturbed-start consensus.

\subsection{Extended-Horizon and Perturbed-Start Consensus}

Accepted equilibria return after $T_a$, whereas every non-equilibrium run is rechecked at $4T_a$.  Let $(L_1,a_1)$ and $(L_4,a_4)$ denote the candidate regime labels and binary acceptance flags ($1$ if accepted, $0$ if unresolved) at horizons $T_a$ and $4T_a$, respectively:
\begin{enumerate}
  \item if $a_1=a_4=1$ and $L_1=L_4\ne\texttt{chaotic}$, accept $L_4$;
  \item if $a_1=a_4=1$ and both are chaotic, log \texttt{persistent\_chaotic\_within\_tmax};
  \item if $L_1=\texttt{chaotic}$ while $4T_a$ accepts a regular regime $L_4$, log \texttt{transient\_chaotic\_to\_}\(L_4\);
  \item if $T_a$ is unresolved and $4T_a$ accepts $L_4$, accept $L_4$ with an extended-horizon tag; and
  \item otherwise log \texttt{unresolved\_horizon\_dependence}.
\end{enumerate}
This state machine scopes chaos persistence to $T_{\max}=4T_a$ because chaotic transients can decay later~\citep{valle2025transientchaos}.

Every corroboration also runs two trajectories from baseline start $z_0$ and perturbed start $z_0'=z_0+10^{-6}u$, where $g\sim\mathcal N(0,I)$ and $u=g/\|g\|_2$ is the unit random initial-state perturbation direction (distinct from the tangent vector $u(t)$ above).  We accept a label only when both runs pass and match identically.  This check tests local sensitivity around $z_0$, while our separate multistart study sweeps wide initial boxes on the pendulum and Duffing systems to detect coexistence without claiming full basin fractions~\citep{menck2013basin}.

\subsection{Hierarchical Regime Labels and Unresolved Outcomes}

Each accepted run records a canonical regime string $\widetilde\ell\in\Labels_{\mathrm{exact}}$ alongside two auxiliary descriptor fields (equilibrium topology and synchronization state).  In the eight-field descriptor $D(\theta)$ of Eq.~\eqref{eq:descriptor}, $\ell_\mathrm{core}$ and $\ell_\mathrm{attractor}$ fold into the attractor family, while the lock period $q$ combines with $\ell_\mathrm{lock}$ into the forcing lock, yielding the six-part projection
\[
  (\text{attractor family},\text{persistence},\text{equilibrium topology},
  \text{forcing lock},\text{synchronization},\text{transient origin}).
\]
Here the canonical regime string $\widetilde\ell$ encodes attractor family, persistence, forcing lock, and transient origin, and a fixed family map $\phi:\Labels_{\mathrm{exact}}\to\Labels_{\mathrm{family}}$ groups tags into broad families (equilibrium, periodic or period-$q$ class, and finite-horizon chaos).  Corroboration checks exact equality of $\widetilde\ell$ across $(z_0,z_0')$ and $(T_a,4T_a)$.  Held-out discovery risk, map risk, and family witnesses operate under $\phi$, while driven-FHN grids retain distinct period-$q$ classes.  Solver crashes, nonfinite numbers, sparse masks, singular tangents, conflicting chaos tests, or horizon and start mismatches all write explicit unresolved records ($\bot$) that count as misses in Subsection~\ref{sec:mass-bounds}.

\section{Algorithm Details, Baselines, and Witness Updates}
\label{app:algorithms}

This appendix specifies candidate-pool generation, adaptive box partitioning, surrogate models, acquisition scores, corroboration reserves, and the permanent witness ledger behind \qcprism{} Atlas.

\subsection{Simulator Access Across Competing Methods}

We group every policy by the simulator information it can access:
\begin{itemize}
  \item \textbf{Black-box trajectory policies} (Sobol, Uniform, Atlas gain, Rare regime, GP boundary, Contextual router, Cross-label midpoint refinement, Direct boundary bracketing, Access-aware atlas, Corroboration-aware transition atlas, Budgeted Evidence, plus the seven published 2D active-learning baselines summarized below) observe only finite candidate pools, simulated trajectories, and the screening and corroboration schedules.
  \item \textbf{Equation-aware continuation controls} access the governing ODEs, analytical Jacobians, a starting branch, and an explicit event function such as $b-1-a^2=0$, enabling MatCont-style curve tracing~\citep{dhooge2003matcont}.
  \item \textbf{Rigorous enclosure methods} rely on interval arithmetic, flowpipes, or Conley-Morse homology~\citep{arai2009database,bush2012framework,matsue2011rigorous,chen2013flowstar}, placing them in the formal proof tier above empirical corroboration.
  \item \textbf{Explicit marked-index circuits} assume a pre-compiled binary phase oracle over $\{0,\ldots,N-1\}$ and appear solely in the standalone benchmark of Appendix~\ref{app:auxiliary}.
\end{itemize}

Before adaptive sampling begins, an admissibility rule routes each problem according to available simulator access.  Problems with known governing equations and a named bifurcation event function route to numerical continuation, and unbounded parameter domains route to continuous search.  On finite pools equipped with an independent corroborator, the \emph{Access-aware atlas} policy switches its boundary mechanism with the corroboration cap $B_{\mathrm{HF}}$: it uses the permanent witness ledger when $B_{\mathrm{HF}}<16$ and switches to direct boundary bracketing without ledger retention when $B_{\mathrm{HF}}\ge 16$.  By contrast, \emph{Corroboration-aware transition atlas} and \emph{Budgeted Evidence} retain the permanent witness ledger across every reserve.

\subsection{Candidate Point Pool}

Given decision budget $B_\mathrm{dec}$ in parameter dimension $d_\theta$, each run generates a scrambled Sobol sequence~\citep{owen1997scrambled} of size $N_{\mathrm{design}}=\max\{16{,}384,8B_\mathrm{dec}\}$ on $[0,1]^{d_\theta}$ and rescales it onto the parameter domain $\ThetaSpace$.  At step $t$, the next 512 unvisited Sobol points form the active pool for pool-based policies.  By contrast, Uniform draws continuously from $\ThetaSpace$ while rejecting any candidate whose coordinates match a visited point after rounding to 14 decimal places.  In the primary campaign, every policy executes the same 16-point Sobol pilot, fits surrogates immediately after query 16, and refits every 32 steps so pilot features remain independent of the active policy.

\subsection{Adaptive Box Partition}

Starting from the root box $\ThetaSpace$, each axis-aligned leaf cell $C=[\ell_C,u_C]$ (with lower corner $\ell_C$ and upper corner $u_C$) tracks its depth, provisional and corroborated label sets, uncertainty, sample count, status, and evidence IDs (Section~\ref{sec:problem-formulation}, Subsection~\ref{sec:adaptive-partition}).  Once a cell holds at least four points and at least two distinct resolved (screened or corroborated) labels ($|L_C^{\mathrm{res}}|\ge 2$), it bisects across its widest coordinate axis up to depth 10.  Points move into the two child boxes while total volume stays conserved, keeping each leaf in its \emph{predicted interior}, \emph{mixed-label}, or \emph{unresolved} state.

\subsection{Surrogate Models}

Our main surrogate is a 128-tree random forest (minimum leaf size 2, balanced-subsample class weights, fixed random seed) fitted to at most 512 resolved screened points, using stratified subsampling above 512.  Its vote shares are used solely to rank candidate queries.  Writing $\widehat p(\ell\mid\theta)$ for class vote fractions with descending order statistics $\widehat p_{(1)}(\theta)\ge\widehat p_{(2)}(\theta)$ gives Shannon entropy $H(\theta)$ and top-two boundary margin $\widehat p_\partial(\theta)$:
\[
  H(\theta)=-\sum_{\ell}\widehat p(\ell\mid\theta)\log \widehat p(\ell\mid\theta),
  \qquad
  \widehat p_\partial(\theta)=1-\widehat p_{(1)}(\theta)+\widehat p_{(2)}(\theta).
\]
Point uncertainty equals the larger of across-tree probability variance and $1-\widehat p_{(1)}(\theta)$.

Our smooth GP boundary comparator fits one GP regressor per one-hot class indicator (up to 256 points, standardized targets, and $10^{-6}$ diagonal jitter for numerical stability) with fixed radial-basis-function (RBF) length scale $\ell=0.2$ and observation-noise variance $10^{-4}\delta_{\theta=\theta'}$:
\[
  k(\theta,\theta')=\operatorname{RBF}_{\ell=0.2}(\theta,\theta')+10^{-4}\delta_{\theta=\theta'},
\]
where $\delta_{\theta=\theta'}$ is the Kronecker indicator equal to $1$ if $\theta=\theta'$ and $0$ otherwise.  It selects the candidate maximizing the sum of mean predictive standard deviation across classes and softmax boundary margin, serving as a smooth baseline alongside specialized level-set methods~\citep{bryan2005threshold,bect2012failure,chaudhuri2021mfegra,ngo2026trlse}.

\subsection{Atlas-Gain Score, Component Ablations, and Internal Baselines}

Using the scalarized Atlas-gain score $a_{\mathrm{atlas}}(\theta)$ in Eq.~\eqref{eq:atlas-gain-score} (with box volume $\Measure(C)$, unresolved weight $w(C)\in\{1,0.25\}$, and unit candidate cost $\widehat c(\theta)=1$), our component ablation in Table~\ref{tab:acquisition-ablation} tests $H$, $\widehat p_\partial$, $\Measure(C)$, $\Measure(C)H$, $\Measure(C)\widehat p_\partial$, and $\Measure(C)w(C)$ individually.  The full comparator portfolio consists of:
\begin{description}
  \item[Coverage.] Selects the next unused scrambled Sobol point from the pre-generated pool.
  \item[Uniform.] Draws an independent uniform sample on $\ThetaSpace$.
  \item[Rare regime.] Selects the candidate maximizing the vote share of the least frequently seen modeled class plus $0.25\widehat p_\partial$.
  \item[Cross-label midpoint refinement.] Selects the pool candidate closest to the midpoint of the nearest opposite-label pair among the 128 newest resolved screens (restricted inside the contextual router to 1D and 2D domains, $d_\theta\le 2$).
  \item[Direct boundary bracketing.] Selects the candidate closest to the midpoint of the widest opposite-label nearest-neighbor pair, falling back to maximin coverage (picking the candidate farthest from all previously sampled points) if no opposite-label pair exists.
  \item[Corroboration-aware transition atlas.] Applies midpoint bisection solely to confirmed opposite-label pairs stored in $\WitnessLedger$.
  \item[GP boundary.] Selects the candidate maximizing the fixed-kernel GP uncertainty plus softmax boundary margin.
\end{description}

\subsection{Contextual Router}

At each step, the contextual router chooses which sampling policy arm to invoke using a linear upper-confidence-bound (LinUCB) score over a seven-feature vector $\psi_t\in\R^7$ summarizing the live atlas state:
\[
  \psi_t=\left[
  \frac{t}{B_\mathrm{dec}},
  \widehat\Measure(\text{unresolved}),
  H(\text{observed labels}),
  \overline U_{\mathrm{forest}},
  \overline p_\partial,
  q_{\mathrm{obs}},
  \min\{1,d_\theta/4\}
  \right].
\]
Here $t/B_\mathrm{dec}$ is the spent budget fraction, $\widehat\Measure(\text{unresolved})$ is the fraction of domain volume currently in unresolved leaf cells, and $H(\text{observed labels})$ is the Shannon entropy of the observed resolved class distribution.  The remaining entries are the pool-mean random-forest uncertainty $\overline U_{\mathrm{forest}}$, pool-mean boundary margin $\overline p_\partial$, observation-quality indicator $q_{\mathrm{obs}}\in\{1,2/3,1/3\}$ (encoding full-state, primary-only, and noisy-missing observations), and scaled dimension $\min\{1,d_\theta/4\}$.

Arm $k$ is scored using a ridge precision matrix $A_{t,k}\in\R^{7\times 7}$ and cumulative reward-weighted feature vector $b_{t,k}\in\R^7$, giving ridge weight estimate $\widehat\beta_{t,k}=A_{t,k}^{-1}b_{t,k}$ and exploration weight $\alpha=0.75$:
\[
  U_{t,k}(\psi_t)=\frac{\psi_t^\top A_{t,k}^{-1}b_{t,k}+
  0.75\sqrt{\psi_t^\top A_{t,k}^{-1}\psi_t}}{\widehat c_{t,k}}.
\]
Here $\widehat c_{t,k}$ is the rolling median wall time of arm $k$.  Before sampling starts, $A_{t,k}$ is initialized to a positive-definite diagonal ridge prior so $A_{t,k}^{-1}$ stays well conditioned, and $b_{t,k}$ is initialized to zero.  After each step, we update $A_{t,k}\leftarrow A_{t,k}+\psi_t\psi_t^\top$ and $b_{t,k}\leftarrow b_{t,k}+g_t\psi_t$ using the measured runtime $\widehat c_{t,k}$ and nonnegative gain
\[
  g_t=\mathbf{1}\{\text{new accepted exact label}\}
  +\Delta\widehat\Measure(\text{accepted boundary cells})
  +\Delta\widehat\Measure(\text{resolved cells}),
\]
where $\Delta\widehat\Measure(\text{accepted boundary cells})$ and $\Delta\widehat\Measure(\text{resolved cells})$ measure the step's increases in domain volume covered by corroborated mixed-label cells and by resolved cells.  During an atlas run, boxes split state-dependently and arm availability changes over time: midpoint and GP arms require at least two observed classes, and the marked-search arm stays inactive in classical runs.  Standard fixed-arm master-bandit guarantees such as CORRAL~\citep{agarwal2017corral} therefore do not apply, so we evaluate the router empirically.

\subsection{Corroboration Reserves and Evaluated Policies}

Under high-fidelity reserve fraction $\rho_\mathrm{HF}$, at most $B_\mathrm{HF}=\max\{1,\lceil \rho_\mathrm{HF}B_\mathrm{dec}\rceil\}$ corroboration reruns may execute.  During the first three quarters of the run ($t\le\lfloor 0.75B_\mathrm{dec}\rfloor$), we protect at least $B_\mathrm{novel}=\min\{B_\mathrm{HF},\max(1,\lceil B_\mathrm{HF}/4\rceil)\}$ slots for points carrying novel provisional classes.  For witness-ledger policies, half of the remaining quota, $B_\mathrm{bnd}=\lceil 0.5\max(0,B_\mathrm{HF}-B_\mathrm{novel})\rceil$, is reserved for witness midpoints.  Any unused quota opens up in the final quarter alongside conflict, unresolved-screen, boundary, and scheduled triggers (the last firing every $\max\{1,\lfloor B_\mathrm{dec}/B_\mathrm{HF}\rfloor\}$ steps).

Three confirmatory policy names denote distinct corroboration rules:
\begin{description}
  \item[Access-aware atlas.] Uses the permanent witness ledger when $B_\mathrm{HF}<16$ ($7$ and $13$ calls at $2.5\%$ and $5\%$ of $B_\mathrm{dec}=256$) and switches to direct boundary bracketing without ledger retention when $B_\mathrm{HF}\ge 16$ ($26$ calls at $10\%$).
  \item[Corroboration-aware transition atlas.] Uses its boundary reserve exclusively for bisection of corroborated witnesses in $\WitnessLedger$, without runtime-normalized three-action scoring.
  \item[Budgeted Evidence.] Ranks \texttt{screen}, \texttt{corroborate}, and \texttt{contract} by expected gain per rolling median runtime second under the same $B_\mathrm{HF}$ quota.
\end{description}

\subsection{Gain-per-Second Formulas and Witness Ledger Updates}

To compare fast screening against slower corroboration and witness contraction on a common scale, Budgeted Evidence computes the action gains $\widehat g_t(\mathrm{screen})=\max_\theta G_s(\theta)$, $\widehat g_t(\mathrm{corroborate})=\max_\theta G_{\mathrm{cor}}(\theta)$, and $\widehat g_t(\mathrm{contract})=\max_w G_c(w)$ on $[0,1]$ (Eq.~\eqref{eq:three-action-choice}) and divides each by its rolling 32-evaluation median wall-clock duration.  Those medians are initialized from baseline integration horizons, and \texttt{contract} sums both screening and corroboration durations:
\begin{itemize}
\item \textbf{Screen:} $G_s(\theta)=\operatorname{diam}(C(\theta))\mathbf{1}\{C(\theta)\text{ unresolved}\}\frac{\widetilde H(\theta)+\widetilde p_\partial(\theta)}{2}$, where $\operatorname{diam}(C(\theta))$ is the box Euclidean diameter divided by $\sqrt{d_\theta}$ (lying in $[0,1]$) and $\widetilde H(\theta),\widetilde p_\partial(\theta)\in[0,1]$ are normalized entropy and top-two margin.
\item \textbf{Corroborate:} scores pending screened points by
\[
  G_{\mathrm{cor}}(\theta)=\max\bigl\{\widetilde U(\theta),\,\mathbf{1}\{\text{novel family}\},\,0.9\,\mathbf{1}\{\text{neighbor conflict}\},\,0.75\,\mathbf{1}\{C(\theta)\text{ unresolved}\}\bigr\},
\]
taking the maximum across normalized surrogate uncertainty $\widetilde U(\theta)\in[0,1]$, a provisional novel-family indicator, a $0.9$-weighted neighbor-conflict indicator, and a $0.75$-weighted unresolved-box indicator.
\item \textbf{Contract:} scores each active witness $w\in\WitnessLedger$ (with normalized width $h_w$, confirmed endpoint labels $\ell^-$ and $\ell^+$, and midpoint $m_w$) by
\[
  G_c(w)=\frac12\frac{h_w}{\sqrt{d_\theta}}
  \{\widehat p(\ell^-\mid m_w)+\widehat p(\ell^+\mid m_w)\}\in[0,1/2],
\]
which stays bounded by $1/2$ because $h_w\le\sqrt{d_\theta}$ on $[0,1]^{d_\theta}$ and $\widehat p(\ell^-\mid m_w)+\widehat p(\ell^+\mid m_w)\le 1$.
\end{itemize}

Once two distinct corroborated classes exist, nearest opposite-class pairs seed root brackets into $\WitnessLedger$ without duplicates and update under the three-case bisection rule of Subsection~\ref{sec:witness-ledger} and Lemma~\ref{lem:witness-contraction}.  At completion, an automated consistency check verifies every parent-child step, endpoint tag, exact midpoint, and width halving before aggregation, matching Algorithm~\ref{alg:atlas} (with scope boundaries summarized in Subsection~\ref{sec:limitations}).

\subsection{Ten-Policy Two-Dimensional Benchmark Protocol}

The 800-run comparison in Subsection~\ref{sec:r2-phase-map-baselines} (Table~\ref{tab:r2-phase-map-baselines}, Figures~\ref{fig:r2-phase-map-baselines} and~\ref{fig:r2-phase-map-metrics}) evaluates ten policies under one shared black-box trajectory interface across all five two-dimensional benchmarks (16 seeds each).  Every run receives the same 1,024-point scrambled Sobol candidate pool, 16-point Sobol pilot, total decision budget $B=256$, and $10\%$ corroboration reserve (half reserved for boundary verification), and every frozen map is scored against the same $32\times 32$ corroborated reference grid.  Alongside Uniform Random, scrambled Sobol~\citep{sobol1967distribution,owen1997scrambled}, and Budgeted Evidence, we run seven published active-selection rules on identical trajectory labels.  These span Bayesian Active Search~\citep{garnett2012active,nguyen2023diverse} (prioritizing underrepresented classes), GP-LSE Straddle~\citep{ranjan2008contour,gotovos2013levelset} and $\chi^2_2$ Randomized Straddle~\citep{inatsu2024randomized} (targeting maximum GP uncertainty along class transitions), and Multiscale Tree-LSE~\citep{gramacy2008treed,shekhar2019multiscale} (adaptive spatial splitting around boundary candidates).  They also include Phase-Diagram BALPI~\citep{zhu2024phasediagrams,fan2026balpi} (uncertainty-driven multi-phase sampling), Jump-GP Boundary~\citep{park2022jumpgp,park2026piecewise} (local discontinuous boundary classification), and a bandwidth-tuned four-qubit Qiskit PQK Boundary classifier~\citep{huang2021data,shaydulin2022bandwidth,qiskit2024}.  Because none of those nine baselines maintains a decoupled witness ledger outside spatial box splits, their persistent witness count $\mathrm{PW}$ stays at $0.00$ while Budgeted Evidence retains split-invariant brackets across all four interior-boundary systems.

\section{Evaluation Metrics and Statistical Protocol}
\label{app:evaluation}

Because family discovery, spatial accuracy, abstention, wall time, and boundary geometry pull sampling budgets in different directions, we fix every evaluation metric before reading any results.  This appendix specifies our reference events, binomial bounds, geometric boundary metrics, bootstrap clustering units, and complete experimental record.

\subsection{Reference Notation for Frozen Atlases}

Following Subsection~\ref{sec:mass-bounds}, once $(\Atlas,\WitnessLedger)$ is frozen, each seed evaluates $n=4{,}096$ fresh uniform holdout draws $X_1,\ldots,X_n\stackrel{\mathrm{iid}}{\sim}\Measure$ partitioned into $64$ deterministic shards ($64$ points per shard).  Each draw yields a high-fidelity corroborated tag $\widetilde\ell_i\in\Labels_{\mathrm{exact}}\cup\{\bot\}$, a canonical regime family $R(X_i)=\phi(\widetilde\ell_i)\in\Labels_{\mathrm{family}}\cup\{\bot\}$, and a frozen leaf-cell prediction set $P_{\Atlas}(X_i)$ given by Eq.~\eqref{eq:pred-set}.  Any unresolved reference draw ($R(X_i)=\bot$) counts conservatively as a miss in both discovery and spatial-map risk.

\subsection{Regime Discovery and Spatial Prediction Metrics}

Let $D_{\Atlas}\subseteq\Labels_{\mathrm{family}}$ denote the set of corroborated families present in the frozen atlas.  Discovery failure indicators and failure probability are defined as
\[
  Z_i^{\mathrm{novel}}=
  \mathbf{1}\{R(X_i)=\bot
  \text{ or }R(X_i)\notin D_{\Atlas}\},
  \qquad
  q_{\mathrm{novel}}=\Prob_{X\sim\Measure}
  \{R(X)=\bot\text{ or }
    R(X)\notin D_{\Atlas}\}.
\]
From $F=\sum_i Z_i^{\mathrm{novel}}$ failures across $n$ uniform holdouts, Eqs.~\eqref{eq:mass-cp} and~\eqref{eq:zero-failure} compute each frozen seed's one-sided Clopper-Pearson upper bound $U_\delta(F,n)$ on failure risk $q_{\mathrm{novel}}$ and lower bound $1-U_\delta(F,n)$ on discovered mass $1-q_{\mathrm{novel}}$ at confidence $1-\delta$ ($\delta=0.05$)~\citep{clopper1934confidence}.  Multi-seed tables report the mean and cluster-bootstrap interval of these seed-level bounds rather than one pooled interval.  Because repeated testing on a fixed holdout would break these fixed-sample bounds, intermediate checkpoints would require fresh draws or time-uniform confidence sequences~\citep{howard2021confidence}.

Spatial map misses $Z_i^{\mathrm{map}}=\mathbf{1}\{R(X_i)=\bot\text{ or }R(X_i)\notin P_{\Atlas}(X_i)\}$ with risk $q_{\mathrm{map}}=\E Z_i^{\mathrm{map}}$ receive the matching Clopper-Pearson bound $U_\delta$ computed from $\sum_i Z_i^{\mathrm{map}}$.  Because $P_{\Atlas}$ outputs sets~\citep{sadinle2019setvalued}, we report empirical set coverage $\widehat C_{\mathrm{set}}$, singleton accuracy $\widehat A_{\mathrm{singleton}}$, ambiguity share $\widehat m_{\mathrm{amb}}$, and abstention (rejection) share $\widehat m_{\mathrm{reject}}$ alongside mean and median set size:
\begin{align}
  \widehat C_{\mathrm{set}}
    &=\frac1n\sum_i\mathbf{1}\{R(X_i)\in P_{\Atlas}(X_i)\},\\
  \widehat A_{\mathrm{singleton}}
    &=\frac{\sum_i\mathbf{1}\{|P_{\Atlas}(X_i)|=1,
             R(X_i)\in P_{\Atlas}(X_i)\}}
            {\sum_i\mathbf{1}\{|P_{\Atlas}(X_i)|=1\}},\\
  \widehat m_{\mathrm{amb}}
    &=\frac1n\sum_i\mathbf{1}\{|P_{\Atlas}(X_i)|>1\},\\
  \widehat m_{\mathrm{reject}}
    &=\frac1n\sum_i\mathbf{1}\{|P_{\Atlas}(X_i)|=0\}.
\end{align}
Whenever no singleton cells exist in the holdout sample, $\widehat A_{\mathrm{singleton}}$ is logged as missing.  Separately, resolved-test agreement restricts evaluation to resolved references ($\widetilde\ell_i\ne\bot$) and computes exact-label containment $|\{i:\widetilde\ell_i\ne\bot\}|^{-1}\sum_{i:\widetilde\ell_i\ne\bot}\mathbf{1}\{\widetilde\ell_i\in L_{C(X_i)}^{\mathrm{acc}}\}$, where $L_{C(X_i)}^{\mathrm{acc}}$ holds the corroborated exact labels inside leaf cell $C(X_i)$, paired with $\widehat m_{\mathrm{amb}}$.

\subsection{Geometric Boundary Metrics}

All geometric boundary distances use unit-rescaled coordinates $\widetilde\theta_j=(\theta_j-\theta_j^{\min})/(\theta_j^{\max}-\theta_j^{\min})$ evaluated at tolerances $\varepsilon\in\{0,0.005,0.01,0.02,0.05\}$.  Consider a discretized analytical curve $\Gamma_s=\{\gamma_j\}_{j=1}^{m}$ of $m$ grid points (Eq.~\eqref{eq:boundary-metrics}), together with the union of mixed-label cells $B_{\Atlas}$ having centers $c_k$.  Using point-to-box distance $d_{\Gamma\to B}(\gamma)=\min_{C\in B_{\Atlas}}d(\widetilde\gamma,\widetilde C)$ between normalized curve point $\widetilde\gamma$ and normalized box $\widetilde C$, we compute boundary recall $\mathrm{LC}_\varepsilon$ and conditional precision $\mathrm{BP}_\varepsilon$ via Eq.~\eqref{eq:boundary-metrics}.  We log both metrics alongside median and 90th-percentile directed distances, cell widths, cell counts, and total mixed-cell volume, and we compute symmetric Hausdorff distance only when $B_{\Atlas}$ is nonempty.

For corroborated witness brackets in $\WitnessLedger=\{[\theta^-_r,\theta^+_r]\}$, point-to-segment distance $d_{\Gamma\to \WitnessLedger}(\gamma)=\min_r d(\widetilde\gamma,[\widetilde\theta^-_r,\widetilde\theta^+_r])$ and midpoint-to-curve distance give the matching witness metrics.  In Table~\ref{tab:brusselator-boundary-evidence} (Appendix~\ref{app:extended-tables}), every policy is evaluated on the same analytical curve $b=1+a^2$:
\begin{itemize}
\item \emph{Curve recall within $0.02$} scores the fraction of $b=1+a^2$ within normalized distance $0.02$ of each policy's corroborated boundary estimate (retained brackets in $\WitnessLedger$ for ledger-backed policies, or mixed-label boundary cells $B_{\Atlas}$ for policies without $\WitnessLedger$).
\item \emph{Opposite pair found} gives the fraction of seeds locating at least one corroborated opposite-label pair anywhere in the parameter box (yielding $0.906$ to $1.000$ across policies).
\item \emph{Precision within $0.02$} conditions on those seeds that find an opposite pair, taking the value $0.000$ if no boundary estimate center sits within $0.02$ of $\Gamma_s$.
\item \emph{90th-pct.\ miss distance} gives the 90th-percentile directed distance from $\Gamma_s$ to mixed-label cells $B_{\Atlas}$, marked not measurable (\textit{n.m.}) whenever $B_{\Atlas}=\varnothing$ across all 32 seeds.
\end{itemize}
When no analytical curve is available, opposite-label edges in an eight-nearest-neighbor graph over normalized holdout points supply a boundary proxy, which is marked missing if zero cross-label edges exist.  For Proposition~\ref{prop:chord-bracket}, two synthetic polynomials show how multi-crossing chords can evade bisection or coarse scans.  First, $h_1(s)=(s-0.2)(s-0.4)(s-0.8)$ confines seven bisections to $[0.796875,0.8046875]$ around its rightmost root while flipping sign unobserved at $s=0.3$.  Second, $h_2(s)=(s-0.8)[(s-20.5/64)^2-(0.002)^2]$ has three roots ($0.3183125$, $0.3223125$, and $0.8$) yet exhibits only one sign flip on a 65-point grid of spacing $1/64$.

\subsection{Runtime Accounting and Campaign Summary}

Every step records selection, screening, and corroboration wall times separately and sums them into total runtime, never converting quantum query counts into ODE seconds and excluding one-time job scheduling.  Our experimental record spans four programs:
\begin{itemize}
\item \textbf{Primary suite (\TotalDeclaredConfigurations{} runs):} \AtlasEvidenceConfigurations{} core atlas runs cover seven-system training (\AtlasTrainingRuns{} runs), reference grids (\ReferenceRuns{}), observation stress (\ObservationStressRuns{}), corroboration reserves (\VerificationAblationRuns{}), Brusselator holdouts (\BrusselatorAtlasRuns{} plus \BrusselatorReferenceRuns{} reference grids), component ablations (\AcquisitionComponentAblationRuns{} plus \AcquisitionComponentReferenceRuns{} reference runs), verifier sensitivity (\VerifierStabilityRuns{}), multistart (\MultistabilityRuns{}), and continuation (\ContinuationRuns{}).  An additional \AuxiliaryConfigurations{} auxiliary runs test latent models (\LatentRuns{}), Aer checks (\QuantumRuns{}), Qiskit-Qulacs checks (\CrossSimulatorRuns{}), and hardware-snapshot runs (\HardwareSnapshotRuns{}, forming 540 ideal-vs-noisy pairs).
\item \textbf{Confirmatory witness suite (\IndependentEvidenceEvaluations{} evaluations):} \IndependentResponseRows{} driven-FHN grid rows (\IndependentResponseCoordinates{} points $\times$ \IndependentResponseReplicates{} starts), \IndependentTransitionRuns{} driven-FHN policy runs, and \IndependentBoundaryRuns{} Brusselator boundary runs.
\item \textbf{Head-to-head 2D phase-map baseline suite (800 runs):} 10 active-mapping policies across all 5 two-dimensional dynamical benchmarks and 16 independent seeds ($B=256$, 16-point Sobol pilot, $10\%$ corroboration reserve), scored against $32\times 32$ corroborated reference grids.
\item \textbf{Cross-regime interpolation suite (1,776 runs):} 912 baseline, 720 chord/split, and 144 identical-mask controls across Autonomous FHN, Brusselator, and Driven FHN ($B\in\{48,96,144,192\}$ queries, 32 seeds) on odd-dyadic chords and $\operatorname{dist}(\theta,\Sigma)\le 0.08$ collars.
\end{itemize}

\subsection{Bootstrap Resampling and Leakage Prevention}

Bootstrap confidence intervals always cluster at the true independent design unit rather than sub-seed cells, time windows, or circuit shots:
\begin{itemize}
  \item Cross-system means pair policies inside each system-seed and resample over systems (providing descriptive summaries across the seven training models).
  \item Brusselator summaries resample the eight unseen atlas seeds, while observation-stress summaries cluster noise and missingness grids inside each system-seed.
  \item Confirmatory tables take paired differences per seed and draw 10,000 deterministic seed-level bootstrap resamples.
  \item Head-to-head 2D baseline summaries resample across the 16 independent design seeds per system, and cross-regime interpolation summaries average across the 32 design seeds per system.
  \item Latent-model intervals resample the three trajectory-disjoint design seeds, whereas circuit runs pair per-circuit binomial bounds with seed-level summaries.
\end{itemize}

For the 16-point pilot selector, ridge, decision-tree, and random-forest models fit inside outer leave-one-system-out (LOSO) folds using 14 pilot features covering dimension, observation mode, screen and acceptance rates, entropy, uncertainty, neighbor conflict, neighbor spacing, and log wall times.  External Brusselator scoring fits and scales solely on the seven training systems alongside fixed training-best, uniform-arm, and hindsight-oracle controls.  Separate deterministic random-number generator (RNG) streams govern Sobol pools, observation masks, $z_0'$ perturbations, surrogates, bootstraps, neural weights, and circuit shots so results never depend on worker count.  One-dimensional FHN examples (Figure~\ref{fig:fhn-verified-regimes}) display median-current coordinates per class, whereas two-dimensional driven-FHN phase galleries select the deterministic strict-consensus coordinate maximizing Euclidean distance to the nearest unlike or unresolved cell.  Throughout every experiment, undefined conditional statistics remain marked missing rather than zero, systems without analytical transition curves never enter locus metrics, and regime hierarchies stay fixed prior to analysis.

\section{Auxiliary Forecasting and Quantum Circuit Benchmarks}
\label{app:auxiliary}

Two standalone auxiliary studies accompany the main mapping study: a latent-dynamics benchmark testing short-horizon trajectory forecasting under corrupted observations, and a marked-search circuit benchmark testing explicit finite-pool Grover oracles.  Neither study updates $(\Atlas,\WitnessLedger)$ or ranks atlas policies; we summarize their setups, splits, and findings below.

\subsection{Latent Forecasting Setup and Data Splits}

Given a noisy, partially masked state history and parameter vector, we compare four compact neural models on eight-step forecasting across four systems, four masks, three noise levels, two history lengths, and three seeds (\LatentRuns{} fitted models).  Inside each system and seed, whole trajectories are partitioned into 128 train, 32 validation, 32 calibration, and 64 test trajectories (eight post-transient windows per trajectory; Table~\ref{tab:latent-schedules}).  No trajectory ever crosses splits, and the three design seeds serve as our resampling unit.

\begin{longtable}{@{}L{0.18\textwidth}r r r r L{0.28\textwidth}@{}}
\caption{Integration horizons, sample counts, burn-in fractions, and
post-transient evaluation windows across the four dissipative or forced
latent-dynamics benchmarks.  Integrations use relative tolerance $10^{-9}$ and
absolute tolerance $10^{-11}$, and each trajectory is assigned wholly to train,
validation, calibration, or test (related figure: Figure~\ref{fig:latent-winners}).}
\label{tab:latent-schedules}\\
\toprule
System & Horizon & Steps & Burn-in & Windows & Dynamical behavior tested \\
\midrule
\endfirsthead
\toprule
System & Horizon & Steps & Burn-in & Windows & Dynamical behavior tested \\
\midrule
\endhead
Driven pendulum & 100 & 512 & 0.25 & 8 & Forced low-dimensional pendulum \\
Duffing & 150 & 768 & 0.25 & 8 & Forced double-well oscillator \\
Driven FHN & 1,200 & 1,024 & 0.25 & 8 & Forced excitable spiking neuron \\
Lorenz-63 & 60 & 768 & 0.25 & 8 & Autonomous 3D chaotic attractor \\
\bottomrule
\end{longtable}

Every run uses latent width 8, hidden width 64, and an eight-step forecast window.  Models train for up to 50 epochs (early-stopping patience 7, batch size 128) under AdamW with learning rate $10^{-3}$, weight decay $10^{-6}$, and gradient clip $1.0$, selecting the best validation mean squared error (MSE) checkpoint before test evaluation.

\subsection{Observation Masks, Model Architectures, and Uncertainty Calibration}

For history $z_{1:h_{\mathrm{hist}}}\in\R^{h_{\mathrm{hist}}\times d_z}$ ($h_{\mathrm{hist}}\in\{16,32\}$), the encoder reads standardized values $v$ (zero-filled on hidden entries), binary observation mask $m$, and context vector $c$.  Here $c$ concatenates the normalized parameter vector with forcing phase $(\sin\phi,\cos\phi)$ on forced systems, or $(0,0)$ otherwise, where $\phi$ denotes forcing phase (distinct from the family map $\phi$ in the main text).  Four masks are crossed with Gaussian noise $\sigma\in\{0,0.02,0.05\}$: \emph{Full state}, \emph{Primary only} (channel 1), \emph{Alternating} (one seeded channel per step), and \emph{Burst missing} (one hidden block of length $\max(1,\lfloor h_{\mathrm{hist}}/3\rfloor)$).

All four models share a conditional gated recurrent unit (GRU) encoder~\citep{cho2014gru} reading $[v_s,m_s,c]$ at each history step $s\in\{1,\ldots,h_{\mathrm{hist}}\}$, where $v_s$ and $m_s$ are the standardized observation vector and binary mask at step $s$:
\begin{itemize}
  \item \textbf{Direct GRU:} predicts all $h_{\mathrm{out}}=8$ future states at once via a two-layer multilayer perceptron (MLP) from the final hidden state and $c$.
  \item \textbf{Neural ODE:} evolves $\dot z=f_\psi(z,c,t)$ with fixed-step fourth-order Runge-Kutta (RK4) and a two-layer sigmoid linear unit (SiLU) network~\citep{chen2018neuralode}, decoding $[z_t,c]$.
  \item \textbf{Hamiltonian:} evolves $\dot z=J\nabla_zH_\psi(z,c)$ with skew matrix $J=\bigl[\begin{smallmatrix}0&I\\-I&0\end{smallmatrix}\bigr]$ on even latent coordinates~\citep{greydanus2019hamiltonian}.
  \item \textbf{Port-Hamiltonian:} adds dissipation $R_\psi=BB^\top$ (with learnable matrix $B$) and external forcing $g_\psi(c,t)$ to skew matrix $J_\psi=A-A^\top$ (where $A$ is a learnable square matrix), evolving $\dot z=(J_\psi-R_\psi)\nabla_zH_\psi(z,c)+g_\psi(c,t)$ for learned Hamiltonian $H_\psi$~\citep{desai2021porthamiltonian}.
\end{itemize}

Test rollouts over $N$ windows and $h_{\mathrm{out}}=8$ steps compare predicted standardized coordinates $\widehat y_{i,t,k}$ against ground truth $y_{i,t,k}$ via normalized RMSE
\[
  \operatorname{NRMSE}=
  \left(\frac{1}{Nh_{\mathrm{out}}d_z}\sum_{i=1}^{N}\sum_{t=1}^{h_{\mathrm{out}}}\sum_{k=1}^{d_z}
    (\widehat y_{i,t,k}-y_{i,t,k})^2\right)^{1/2},
\]
alongside physical RMSE, endpoint RMSE, vector-field error, and stability agreement (nonfinite training runs log as failures).  To construct distribution-free uncertainty bands, we apply split-conformal calibration on the $n_{\mathrm{cal}}=32$ held-out calibration trajectories using each trajectory's worst normalized error $s_1,\ldots,s_{n_{\mathrm{cal}}}$.  Ordering these calibration errors as $s_{(1)}\le\cdots\le s_{(n_{\mathrm{cal}})}$ gives the empirical quantile radius $\widehat q_{1-\alpha}=s_{(r)}$ ($r=\min\{n_{\mathrm{cal}},\lceil(n_{\mathrm{cal}}+1)(1-\alpha)\rceil\}=30$) at conformal miscoverage level $\alpha=0.1$ ($1-\alpha=90\%$ target coverage), which we then evaluate on the 64 test trajectories.

\subsection{Latent Forecasting Results}

\begin{table}[tbp]
\centering
\caption{Descriptive winner counts across 288 matched combinations of dynamical system, observation mask, noise level, history length, and seed (1,152 fitted models; higher is better, $\uparrow$; Table~\ref{tab:latent-schedules}, Figure~\ref{fig:latent-winners}). Each architecture (including gated recurrent unit, GRU, and neural ordinary differential equation, ODE, baselines) selects its best validation checkpoint and is ranked by eight-step normalized rollout error on unseen test trajectories.}
\label{tab:latent-models}
{\small
\begin{tabular}{@{}lrr@{}}
\toprule
Forecasting model & Matched wins ($\uparrow$) & Win share ($\uparrow$) \\
\midrule
Direct GRU & 174 & 60.4\% \\
Port-Hamiltonian & 68 & 23.6\% \\
Neural ODE & 44 & 15.3\% \\
Hamiltonian & 2 & 0.7\% \\
\bottomrule
\end{tabular}}
\end{table}

\begin{figure}[t]
\centering
\includegraphics[width=0.96\textwidth]{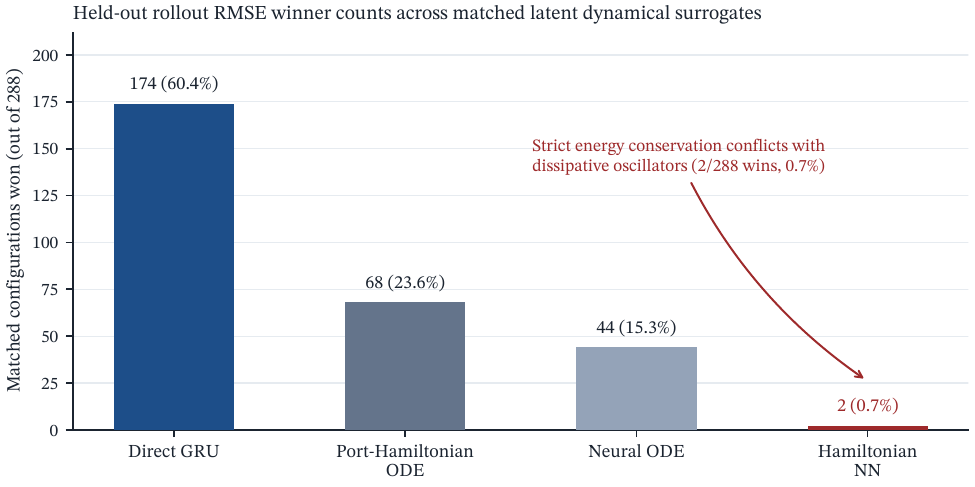}
\caption{\textbf{Direct GRU leads short-horizon noisy rollouts while strict energy-conserving Hamiltonian nets conflict with damped, forced physics \citep{cho2014gru,desai2021porthamiltonian,chen2018neuralode,greydanus2019hamiltonian}.}  We report descriptive winner counts across 288 matched system, mask, noise, history, and seed tuples (1,152 fitted models in Table~\ref{tab:latent-models}), which serve as paired rank summaries rather than independent trials.  Unconstrained Direct GRU (navy) wins $174/288$ comparisons ($60.4\%$), whereas conservative Hamiltonian networks (crimson bar) win only $2/288$ ($0.7\%$).  Adding explicit dissipation and external drive lifts port-Hamiltonian models (dark slate) to $68/288$ ($23.6\%$), ahead of Neural ODEs (light slate, $44/288$, $15.3\%$).}
\label{fig:latent-winners}
\end{figure}

Across 288 matched tuples (1,152 fitted models; Table~\ref{tab:latent-models}, Figure~\ref{fig:latent-winners}), Direct GRU wins 174/288 comparisons ($60.4\%$), port-Hamiltonian wins 68/288 ($23.6\%$), Neural ODE wins 44/288 ($15.3\%$), and conservative Hamiltonian wins only 2/288 ($0.7\%$).  Because tuples share four dynamical systems and three seeds, these counts are descriptive paired summaries rather than 288 independent trials.  Two physical reasons explain the gap.  First, every benchmark in Table~\ref{tab:latent-schedules} either loses energy or receives external forcing, including damped forced pendulum and Duffing, fast-slow driven FHN, and Lorenz-63 (whose phase-space volume contraction rate is the divergence $-(\sigma+1+\beta)=-13.67<0$).  Enforcing exact energy conservation ($\dot H_\psi=0$)~\citep{greydanus2019hamiltonian} contradicts that physics unless dissipation $R_\psi$ and drive $g_\psi$ are added, which lifts port-Hamiltonian from $2$ wins to $68$~\citep{desai2021porthamiltonian,bhardwaj2026phast}.  Second, over short eight-step noisy windows, direct MLP decoding from a GRU~\citep{cho2014gru} avoids compounding ODE integration drift~\citep{chen2018neuralode} from an uncertain initial latent state.

\subsection{Standalone Grover Circuit and Hardware Noise Checks}

Consider a finite index pool $\{0,\ldots,N-1\}$ with marked subset $S$ ($M=|S|>0$) and initial overlap angle $\vartheta=\arcsin\sqrt{M/N}$ (each Grover iterate rotates by $2\vartheta$).  An ideal $r$-step Grover circuit hits a marked state with probability $p_r=\sin^2((2r+1)\vartheta)$.  When $M$ is known, we select the integer $r$ closest to $\pi/(4\vartheta)-1/2$~\citep{grover1997}; when $M$ is unknown, Boyer-Brassard-H\o yer-Tapp (BBHT) search expands its random step window by factor $6/5$ across 256 trials~\citep{boyer1998,brassard2002}.

Three circuit checks test explicit bit-string phase oracles:
\begin{itemize}
  \item \textbf{Qiskit Aer depolarizing-noise sweep:} 5 to 10 qubits, $M\in\{1,2,4\}$, contiguous, fragmented, and pseudorandom target shapes, six noise levels ($\eta$ on single-qubit $\mathrm{X}/\sqrt{\mathrm{X}}$ gates, $\min(1-10^{-12},10\eta)$ on two-qubit controlled-NOT, or $\mathrm{CX}$, gates), and four seeds (4,096 shots, transpiler level 3).
  \item \textbf{Qiskit-Qulacs cross-simulator check:} \CrossSimulatorRuns{} exact statevector checks over 3 to 10 qubits, $M\in\{1,2\}$, three geometries, step offsets $\{-1,0,1\}$, and five seeds~\citep{qiskit2024,qulacs2021}.  Each check verifies agreement against tolerances $10^{-10}$ (probability) and $10^{-9}$ (pure-state infidelity $1-|\langle\psi_1|\psi_2\rangle|^2$, which is invariant to global phase, where $\psi_1$ and $\psi_2$ are the Qiskit and Qulacs output statevectors).
  \item \textbf{Hardware-snapshot grid:} calibrated Qiskit mock backends \texttt{FakeBrisbane}, \texttt{FakeFez}, and \texttt{FakeTorino} in ideal native instruction-set architecture (ideal-ISA) versus noisy modes across 3 to 8 qubits, $M\in\{1,2\}$, three shapes, and five seeds (transpiler level 1, 512 shots), kept separate from our single live-device check below.
\end{itemize}

\begin{table}[tbp]
\centering
\caption{Standalone marked-index Grover circuit checks across ideal, noisy, cross-simulator, and live hardware runs (Figure~\ref{fig:quantum-noise}, Appendix~\ref{app:auxiliary}). All runs evaluate explicit bit-string phase oracles without coherent ordinary differential equation (ODE) integration or quantum speedup claims. The top three rows count run groups, whereas the bottom three report maximum probability discrepancy, pure-state infidelity $1-|\langle\psi_1|\psi_2\rangle|^2$ between Qiskit ($\psi_1$) and Qulacs ($\psi_2$) output statevectors, and 3-qubit target-hit probability.}
\label{tab:quantum-benchmarks}
{\small
\begin{tabular}{@{}lrl@{}}
\toprule
Circuit check & Measured value & Scope \\
\midrule
Aer ideal groups & 54 & Noiseless finite-shot Qiskit Aer statevector checks \\
Aer noisy groups & 270 & Depolarizing gate-noise sweep in Aer \\
Snapshot pairs & 540 & Noise-model replays from hardware calibration snapshots \\
Max probability error & $3.49\times 10^{-12}$ & Qiskit vs.\ Qulacs statevector agreement \\
Max state infidelity & $7.24\times 10^{-14}$ & Global-phase-invariant state overlap \\
Live \texttt{ibm\_fez} (hit rate) & 0.740 [0.713, 0.766] & 3-qubit marked-index hardware run (1,024 shots) \\
\bottomrule
\end{tabular}}
\end{table}

\begin{figure}[t]
\centering
\includegraphics[width=\textwidth]{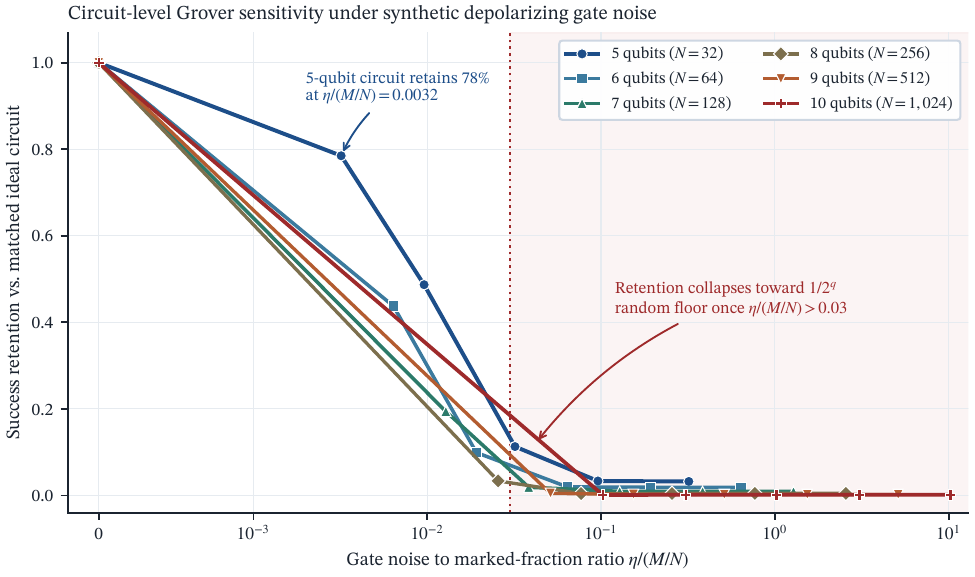}
\caption{\textbf{Accumulated two-qubit gate noise quickly erases Grover amplification as circuit depth grows \citep{grover1997,shenvi2003noisyoracle,regev2012faultyoracle}.}  We plot Qiskit Aer target-hit retention on fragmented single-target ($M=1$) pools across 5 to 10 qubits ($N=32$ to $1{,}024$) against the noise-to-rarity ratio $\eta/(M/N)$, where $\eta$ is the per-gate single-qubit depolarizing noise rate (Table~\ref{tab:quantum-benchmarks}).  At small ratios, the 5-qubit circuit (navy curve) retains $78\%$ of ideal hit probability at $\eta/(M/N)=0.0032$.  Once $\eta/(M/N)>0.03$ (vertical dotted line and shaded crimson zone), two-qubit gate errors ($10\eta$ per CX gate) compound across $\Theta(\sqrt{N/M})$ Grover iterates and collapse retention toward the $1/2^q$ uniform random floor.}
\label{fig:quantum-noise}
\end{figure}

Table~\ref{tab:quantum-benchmarks} and Figure~\ref{fig:quantum-noise} separate software verification from hardware reality.  Across \CrossSimulatorRuns{} exact statevector comparisons, Qiskit and Qulacs match to maximum probability error $3.49\times 10^{-12}$ and maximum pure-state infidelity $7.24\times 10^{-14}$.  Across 54 ideal and 270 noisy Aer groups plus 540 hardware-snapshot pairs, hit rates drop toward $M/N$ as $\eta/(M/N)$ grows (with total circuit error scaling as per-iterate two-qubit gate count times $\eta\sqrt{N/M}$).  One standalone \LiveQPUQubits{}-qubit hardware check on IBM Fez (\texttt{\LiveQPUBackend{}}, \LiveQPUShots{} shots, depth \LiveQPUCircuitDepth{}, \LiveQPUTwoQubitGates{} two-qubit gates) hits \LiveQPUSuccessProbability{} \LiveQPUSuccessInterval{}, which is $5.9\times$ above the random baseline $1/8=0.125$ on an explicit 3-qubit bit-string oracle (distinct from the classically simulated 17-Pauli PQK maps in Subsection~\ref{sec:boundary-interpolation}).

\paragraph{Implications for active regime mapping.}
Although Qiskit and Qulacs match to machine precision and a shallow 3-qubit circuit amplifies target probabilities on live hardware, two-qubit errors quickly collapse deeper Grover circuits as $N$ grows (Figure~\ref{fig:quantum-noise}).  Because coherent reversible ODE oracles and QRAM remain well beyond current devices (Section~\ref{sec:related-work}, Subsection~\ref{sec:limitations}), active regime mapping relies entirely on our classical Budgeted Evidence Atlas algorithm.

\section{Full Diagnostic and Ablation Tables}
\label{app:extended-tables}

To keep Section~\ref{sec:results} focused alongside its headline plots, this appendix collects the complete diagnostic, ablation, control, and 27-row confirmatory breakdown tables referenced in the main text.  These tables cover Brusselator holdout diagnostics, selector controls, acquisition ablations, verifier stability, multistability sweeps, driven-FHN transition evidence, and Brusselator boundary evidence.  Every table reports across-seed means and 95\% cluster-bootstrap intervals computed from the same frozen experimental logs (Appendix~\ref{app:evaluation}), with $\uparrow$ marking metrics where higher values are better and $\downarrow$ marking metrics where lower values are better.

\begin{table}[tbp]
\centering
\caption{Full abstention, ambiguity, and mixed-box diagnostics for the frozen unseen Brusselator holdout in Table~\ref{tab:brusselator-holdout} (means and 95\% seed-clustered bootstrap intervals in unit-rescaled box coordinates; Figure~\ref{fig:holdout-prediction-sets}). \textbf{Ambiguity share} ($\downarrow$, $|P_{\Atlas}(\theta)|>1$) and \textbf{Abstention share} ($\downarrow$, $|P_{\Atlas}(\theta)|=0$) give the domain fractions carrying multiple predicted labels or no prediction. \textbf{Boundary found} ($\uparrow$) gives the fraction of runs forming at least one mixed-label box. Conditioned on runs forming a mixed box, \textbf{Precision within $0.02$} ($\uparrow$) scores mixed-box centers within distance $0.02$ of $b=1+a^2$, and \textbf{Max box width} ($\downarrow$) reports maximum mixed-box diameter. Entries marked \textit{n.m.}\ are not measurable because zero mixed boxes formed across all seeds.}
\label{tab:brusselator-holdout-diagnostics}
{\scriptsize\setlength{\tabcolsep}{2.6pt}\renewcommand{\arraystretch}{1.14}
\begin{tabularx}{\linewidth}{@{}l*{5}{>{\centering\arraybackslash}X}@{}}
\toprule
Policy & \shortstack[c]{Ambiguity\\share ($\downarrow$)} & \shortstack[c]{Abstention\\share ($\downarrow$)} & \shortstack[c]{Boundary\\found ($\uparrow$)} & \shortstack[c]{Precision within\\$0.02$ ($\uparrow$)} & \shortstack[c]{Max box\\width ($\downarrow$)} \\
\midrule
Adaptive router & 0.001 [0.000, 0.003] & 0.839 [0.821, 0.862] & 0.167 [0.000, 0.417] & 0.750 [0.500, 1.000] & 0.129 [0.129, 0.129] \\
Atlas gain & 0.010 [0.004, 0.018] & 0.934 [0.909, 0.961] & 0.375 [0.125, 0.667] & 0.333 [0.000, 0.733] & 0.332 [0.265, 0.429] \\
GP boundary & 0.000 [0.000, 0.000] & 0.850 [0.840, 0.859] & 0.000 [0.000, 0.000] & \textit{n.m.} & \textit{n.m.} \\
Sobol & 0.000 [0.000, 0.000] & 0.832 [0.819, 0.844] & 0.000 [0.000, 0.000] & \textit{n.m.} & \textit{n.m.} \\
Uniform & 0.000 [0.000, 0.000] & 0.826 [0.812, 0.842] & 0.000 [0.000, 0.000] & \textit{n.m.} & \textit{n.m.} \\
\bottomrule
\end{tabularx}}
\end{table}

\begin{figure}[tp]
\centering
\includegraphics[width=\linewidth]{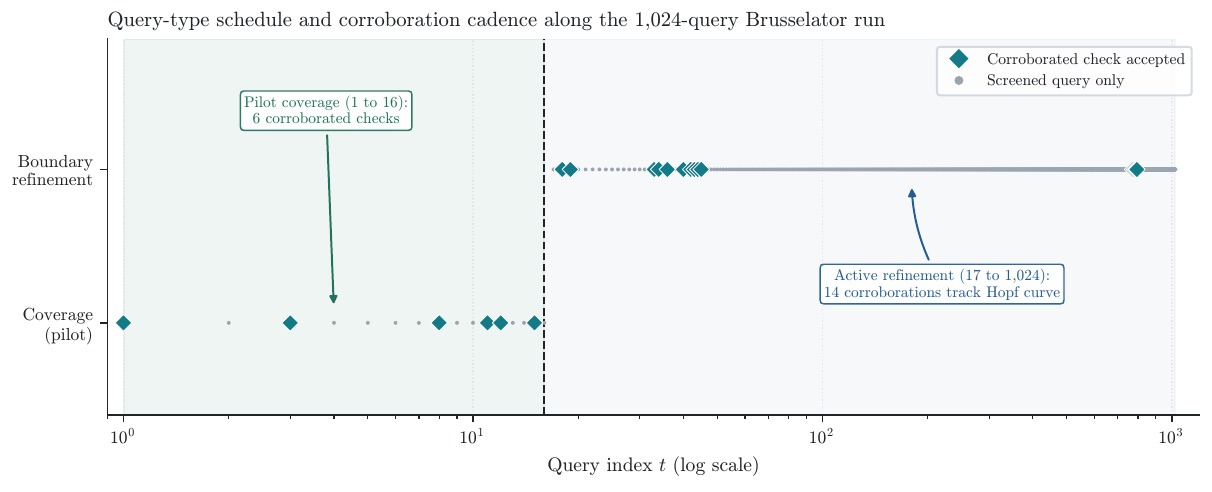}
\caption{\textbf{After the 16-query pilot, every remaining Atlas-gain query shifts to boundary refinement \citep{owen1997scrambled}.}  Log-scale query schedule for the 1,024-query Brusselator run shown in Figure~\ref{fig:brusselator-discovery}.  Left of the dashed divider at query 16 (shaded green band and callout), the shared scrambled Sobol pilot executes 6 accepted corroborated checks (teal diamonds) alongside screened points (gray dots).  Right of query 16 (shaded blue band and callout), queries 17 to 1,024 run boundary refinement exclusively, pacing 14 additional corroborated checks along the Hopf curve $b=1+a^2$.}
\label{fig:sampling-timeline}
\end{figure}
\begin{table}[tbp]
\centering
\caption{Policy selection from the shared 16-query Sobol pilot, scored by regret in resolved-test agreement (lower is better, $\downarrow$; Subsection~\ref{sec:interior-boundary-results}, Appendix~\ref{app:evaluation}). Regret measures how far a selector trails the single best policy on the test system, making the hindsight oracle $0.000$ by definition. \textbf{Leave-one-system-out} cross-validation fits each selector on six training systems using 14 pilot features and tests on the seventh, while \textbf{Unseen Brusselator regret} tests transfer to the withheld chemical system.}
\label{tab:selector-controls}
{\small
\begin{tabular}{@{}lcc@{}}
\toprule
Pilot selector & \shortstack[c]{Leave-one-system-out\\regret ($\downarrow$)} & \shortstack[c]{Unseen Brusselator\\regret ($\downarrow$)} \\
\midrule
Fixed training best & 0.024 & 0.070 \\
Ridge regression & 0.023 & 0.110 \\
Decision tree & 0.027 & 0.068 \\
Random forest & 0.029 & 0.085 \\
Uniform random arm & 0.038 & 0.099 \\
Hindsight oracle & 0.000 & 0.000 \\
\bottomrule
\end{tabular}}
\end{table}

\begin{table}[tbp]
\centering
\caption{Score-component ablation of Atlas gain pooled across systems, budgets, reserves, and seeds (means and 95\% bootstrap intervals; unit candidate cost $\widehat c(\theta)=1$; Subsection~\ref{sec:surrogates-scores}). \textbf{Spatial map lower bound} ($\uparrow$) and \textbf{Boundary recall within $0.02$} ($\uparrow$) measure interior and curve coverage, \textbf{Ambiguity share} ($\downarrow$) gives multi-label volume, and \textbf{Unconditional precision} ($\uparrow$) scores precision within $0.02$ while assigning zero when no mixed box forms. The \textbf{Full Atlas-gain score}, $\Measure(C)w(C)[H+\widehat p_\partial]$, multiplies box volume $\Measure(C)$ and unresolved weight $w(C)$ by forest entropy $H$ and top-two boundary margin $\widehat p_\partial$. Weighting by unresolved box volume $\Measure(C)w(C)$ prevents stalls in noisy pockets, while adding uncertainty doubles unconditional precision ($0.067$ versus $0.033$).}
\label{tab:acquisition-ablation}
{\footnotesize\setlength{\tabcolsep}{3.5pt}\renewcommand{\arraystretch}{1.14}
\begin{tabularx}{\linewidth}{@{}l*{4}{>{\centering\arraybackslash}X}@{}}
\toprule
Score term & \shortstack[c]{Spatial map\\lower bound ($\uparrow$)} & \shortstack[c]{Ambiguity\\share ($\downarrow$)} & \shortstack[c]{Boundary recall\\within $0.02$ ($\uparrow$)} & \shortstack[c]{Unconditional\\precision ($\uparrow$)} \\
\midrule
Volume $\times$ margin & 0.001 [0.000, 0.002] & 0.003 [0.001, 0.006] & 0.005 [0.000, 0.014] & 0.000 [0.000, 0.000] \\
Boundary margin only & 0.001 [0.000, 0.002] & 0.002 [0.000, 0.003] & 0.002 [0.000, 0.005] & 0.022 [0.000, 0.067] \\
Volume $\times$ entropy & 0.003 [0.002, 0.005] & 0.007 [0.004, 0.010] & 0.013 [0.000, 0.027] & 0.000 [0.000, 0.000] \\
Entropy only & 0.002 [0.000, 0.003] & 0.004 [0.001, 0.008] & 0.002 [0.000, 0.005] & 0.022 [0.000, 0.067] \\
Full Atlas-gain score & 0.024 [0.012, 0.040] & 0.043 [0.022, 0.068] & 0.078 [0.019, 0.168] & 0.067 [0.011, 0.122] \\
Box volume only & 0.056 [0.047, 0.066] & 0.011 [0.008, 0.013] & 0.027 [0.018, 0.035] & 0.022 [0.000, 0.067] \\
Unresolved box volume & 0.106 [0.086, 0.126] & 0.096 [0.070, 0.123] & 0.165 [0.075, 0.283] & 0.033 [0.000, 0.100] \\
\bottomrule
\end{tabularx}}
\end{table}

\begin{table}[tbp]
\centering
\caption{Sensitivity of high-fidelity numerical corroboration to solver family, error tolerance, extension from baseline corroboration horizon $T_a$ to $4T_a$, and a $10^{-6}$ initial-state perturbation $z_0'=z_0+10^{-6}u$ along unit random direction $u$ from baseline state $z_0$ (means and 95\% bootstrap intervals; Table~\ref{tab:numerical-schedules}). Agreement columns ($\uparrow$) give the fraction of sampled parameters receiving the identical regime label under each change. \textbf{Unresolved fraction} ($\downarrow$) records parameters failing consensus, keeping \textbf{Analytic false positives} and \textbf{Analytic false negatives} ($\downarrow$) near zero on planar systems with exact transition curves. Entries marked \textit{n.m.}\ are not measurable because no closed-form analytical boundary exists.}
\label{tab:verifier-stability}
{\footnotesize\setlength{\tabcolsep}{3.6pt}\renewcommand{\arraystretch}{1.12}
\begin{tabularx}{\linewidth}{@{}L{0.20\linewidth}*{3}{>{\centering\arraybackslash}X}@{}}
\toprule
System & \shortstack[c]{Solver\\agreement ($\uparrow$)} & \shortstack[c]{Tolerance\\agreement ($\uparrow$)} & \shortstack[c]{$T_a$ vs.\ $4T_a$\\agreement ($\uparrow$)} \\
\midrule
Brusselator & 0.996 [0.988, 1.000] & 0.898 [0.875, 0.921] & 0.685 [0.632, 0.738] \\
FHN & 0.996 [0.988, 1.000] & 0.824 [0.790, 0.857] & 0.617 [0.565, 0.671] \\
Lorenz-63 & 0.849 [0.828, 0.869] & 0.777 [0.747, 0.807] & 0.989 [0.979, 0.996] \\
Van der Pol & 1.000 [1.000, 1.000] & 0.904 [0.878, 0.928] & 0.717 [0.667, 0.767] \\
\bottomrule
\end{tabularx}
\par\medskip
\begin{tabularx}{\linewidth}{@{}L{0.20\linewidth}*{4}{>{\centering\arraybackslash}X}@{}}
\toprule
System & \shortstack[c]{Perturbed-start\\agreement ($\uparrow$)} & \shortstack[c]{Unresolved\\fraction ($\downarrow$)} & \shortstack[c]{Analytic false\\positives ($\downarrow$)} & \shortstack[c]{Analytic false\\negatives ($\downarrow$)} \\
\midrule
Brusselator & 0.931 [0.914, 0.946] & 0.422 [0.372, 0.472] & 0.005 [0.000, 0.014] & 0.000 [0.000, 0.000] \\
FHN & 0.911 [0.892, 0.929] & 0.380 [0.336, 0.423] & \textit{n.m.} & \textit{n.m.} \\
Lorenz-63 & 0.999 [0.998, 1.000] & 0.009 [0.004, 0.014] & \textit{n.m.} & \textit{n.m.} \\
Van der Pol & 0.935 [0.918, 0.950] & 0.170 [0.138, 0.203] & 0.000 [0.000, 0.000] & 0.000 [0.000, 0.000] \\
\bottomrule
\end{tabularx}
}
\end{table}

\begin{table}[tbp]
\centering
\caption{Sensitivity to initial conditions across sampled starting boxes on driven Duffing ($[-2,2]^2$) and driven pendulum ($[-\pi,\pi]\times[-2,2]$; means and 95\% bootstrap intervals; Subsection~\ref{sec:interior-boundary-results}). \textbf{Coexisting-regime fraction} gives the parameter share where different initial states reach different attractors, and \textbf{Mean distinct families} counts unique corroborated regime families per parameter. \textbf{Basin entropy} measures the Shannon entropy of attractor outcomes across initial conditions, and \textbf{Unresolved starts} ($\downarrow$) records the fraction of starting states failing horizon-and-perturbation consensus.}
\label{tab:multistability}
{\footnotesize\setlength{\tabcolsep}{3.6pt}\renewcommand{\arraystretch}{1.12}
\begin{tabularx}{\linewidth}{@{}l*{4}{>{\centering\arraybackslash}X}@{}}
\toprule
System & \shortstack[c]{Coexisting-regime\\fraction} & \shortstack[c]{Mean distinct\\families} & \shortstack[c]{Basin\\entropy} & \shortstack[c]{Unresolved\\starts ($\downarrow$)} \\
\midrule
Duffing & 0.117 [0.082, 0.148] & 1.078 [1.027, 1.121] & 0.089 [0.063, 0.116] & 0.144 [0.133, 0.152] \\
Driven pendulum & 0.000 [0.000, 0.000] & 1.000 [1.000, 1.000] & 0.000 [0.000, 0.000] & 0.007 [0.002, 0.013] \\
\bottomrule
\end{tabularx}}
\end{table}

\FloatBarrier
\begin{table}[tp]
\centering
\caption{Full confirmatory transition-witness results on multi-tongue driven FitzHugh-Nagumo (FHN) across nine policies and three corroboration reserves ($2.5\%$, $5.0\%$, and $10.0\%$ of the $B=256$ total query budget). Entries report means and 95\% seed-bootstrap intervals across 32 seeds (Figures~\ref{fig:independent-transition-evidence} and~\ref{fig:fhn-unresolved}; Subsection~\ref{sec:confirmatory-witness-suite}). \textbf{Persistent witnesses} ($\uparrow$) counts corroborated opposite-label brackets retained in the witness ledger $\WitnessLedger$. \textbf{Median bracket width} ($\downarrow$) reports median normalized parameter chord length in $[0,1]^2$ (\textit{n.m.}\ means not measurable when witness count is zero), and \textbf{Unresolved queries} ($\downarrow$) counts unresolved runs out of $256$.}
\label{tab:driven-fhn-transition-evidence}
{\footnotesize\setlength{\tabcolsep}{3.8pt}\renewcommand{\arraystretch}{1.06}
\begin{tabularx}{\linewidth}{@{}L{0.34\linewidth}*{3}{>{\centering\arraybackslash}X}@{}}
\toprule
Sampling policy & \shortstack[c]{Persistent\\witnesses ($\uparrow$)} & \shortstack[c]{Median bracket\\width ($\downarrow$)} & \shortstack[c]{Unresolved\\queries ($\downarrow$)} \\
\midrule
\multicolumn{4}{@{}l}{\textbf{Corroboration reserve: 2.5\%}} \\
Access-aware atlas & 1.750 [1.374, 2.125] & 0.114 [0.094, 0.135] & 95.625 [92.219, 98.969] \\
Atlas gain & 0.000 [0.000, 0.000] & \textit{n.m.} & 95.750 [91.812, 99.719] \\
Boundary bracketing & 0.000 [0.000, 0.000] & \textit{n.m.} & 110.031 [104.250, 115.688] \\
Budgeted Evidence & 1.500 [1.156, 1.812] & 0.243 [0.214, 0.281] & 97.469 [94.562, 100.531] \\
GP boundary & 0.000 [0.000, 0.000] & \textit{n.m.} & 105.562 [103.375, 107.750] \\
Cross-label midpoint refinement & 0.000 [0.000, 0.000] & \textit{n.m.} & 97.594 [90.219, 105.188] \\
Sobol & 0.000 [0.000, 0.000] & \textit{n.m.} & 86.125 [84.594, 87.656] \\
Uniform & 0.000 [0.000, 0.000] & \textit{n.m.} & 86.094 [83.875, 88.344] \\
Corroboration-aware transition atlas & 1.750 [1.375, 2.125] & 0.114 [0.094, 0.134] & 95.625 [92.094, 99.031] \\
\midrule
\multicolumn{4}{@{}l}{\textbf{Corroboration reserve: 5.0\%}} \\
Access-aware atlas & 3.375 [2.969, 3.781] & 0.075 [0.060, 0.090] & 91.375 [88.219, 94.531] \\
Atlas gain & 0.000 [0.000, 0.000] & \textit{n.m.} & 93.219 [89.219, 97.344] \\
Boundary bracketing & 0.000 [0.000, 0.000] & \textit{n.m.} & 112.188 [106.344, 118.062] \\
Budgeted Evidence & 4.250 [3.844, 4.656] & 0.178 [0.166, 0.192] & 96.500 [93.688, 99.281] \\
GP boundary & 0.000 [0.000, 0.000] & \textit{n.m.} & 104.375 [101.969, 106.969] \\
Cross-label midpoint refinement & 0.000 [0.000, 0.000] & \textit{n.m.} & 99.062 [92.344, 105.750] \\
Sobol & 0.000 [0.000, 0.000] & \textit{n.m.} & 84.312 [82.938, 85.750] \\
Uniform & 0.000 [0.000, 0.000] & \textit{n.m.} & 84.344 [82.062, 86.562] \\
Corroboration-aware transition atlas & 3.375 [2.969, 3.781] & 0.075 [0.060, 0.090] & 91.375 [88.156, 94.531] \\
\midrule
\multicolumn{4}{@{}l}{\textbf{Corroboration reserve: 10.0\%}} \\
Access-aware atlas & 0.000 [0.000, 0.000] & \textit{n.m.} & 100.219 [94.906, 105.594] \\
Atlas gain & 0.000 [0.000, 0.000] & \textit{n.m.} & 83.250 [80.312, 86.095] \\
Boundary bracketing & 0.000 [0.000, 0.000] & \textit{n.m.} & 100.219 [94.844, 105.531] \\
Budgeted Evidence & 8.312 [7.750, 8.844] & 0.117 [0.107, 0.128] & 75.031 [69.593, 80.688] \\
GP boundary & 0.000 [0.000, 0.000] & \textit{n.m.} & 99.625 [97.562, 101.719] \\
Cross-label midpoint refinement & 0.000 [0.000, 0.000] & \textit{n.m.} & 95.469 [88.562, 101.969] \\
Sobol & 0.000 [0.000, 0.000] & \textit{n.m.} & 78.344 [76.719, 79.938] \\
Uniform & 0.000 [0.000, 0.000] & \textit{n.m.} & 78.312 [76.031, 80.625] \\
Corroboration-aware transition atlas & 5.000 [4.594, 5.406] & 0.037 [0.029, 0.049] & 86.656 [83.656, 89.531] \\
\bottomrule
\end{tabularx}}
\end{table}

\begin{table}[tp]
\centering
\caption{Full confirmatory boundary localization on the unseen Brusselator (Hopf curve $b=1+a^2$) across nine policies and three corroboration reserves ($2.5\%$, $5.0\%$, and $10.0\%$ of the $B=256$ total query budget). Entries report means and 95\% seed-bootstrap intervals in unit-rescaled coordinates (Figures~\ref{fig:independent-boundary-evidence} and~\ref{fig:boundary-precision-distance}; Appendix~\ref{app:evaluation}). \textbf{Curve recall within $0.02$} ($\uparrow$) measures the fraction of $b=1+a^2$ within normalized parameter distance $0.02$ of each policy's corroborated boundary estimate (retained witness brackets in $\WitnessLedger$ for ledger-backed policies, or mixed-label boundary cells $B_{\Atlas}$ for policies without $\WitnessLedger$). \textbf{Opposite pair found} ($\uparrow$) gives the fraction of seeds locating at least one corroborated opposite-label pair anywhere in the parameter box. \textbf{Precision within $0.02$} ($\uparrow$) conditions on those seeds and scores boundary-estimate centers within normalized distance $0.02$ of $b=1+a^2$. \textbf{90th-pct.\ miss distance} ($\downarrow$) gives the 90th-percentile directed distance from $b=1+a^2$ to mixed-label cells $B_{\Atlas}$ (\textit{n.m.}\ means not measurable whenever $B_{\Atlas}=\varnothing$ across all 32 seeds).}
\label{tab:brusselator-boundary-evidence}
{\footnotesize\setlength{\tabcolsep}{2.8pt}\renewcommand{\arraystretch}{1.06}
\begin{tabularx}{\linewidth}{@{}L{0.23\linewidth}*{4}{>{\centering\arraybackslash}X}@{}}
\toprule
Sampling policy & \shortstack[c]{Curve recall\\within $0.02$ ($\uparrow$)} & \shortstack[c]{Opposite pair\\found ($\uparrow$)} & \shortstack[c]{Precision within\\$0.02$ ($\uparrow$)} & \shortstack[c]{90th-pct.\ miss\\distance ($\downarrow$)} \\
\midrule
\multicolumn{5}{@{}l}{\textbf{Corroboration reserve: 2.5\%}} \\
Access-aware atlas & 0.130 [0.073, 0.192] & 0.938 [0.844, 1.000] & 0.000 [0.000, 0.000] & 0.518 [0.452, 0.574] \\
Atlas gain & 0.014 [0.000, 0.041] & 0.906 [0.781, 1.000] & 0.034 [0.000, 0.103] & 0.213 [0.213, 0.213] \\
Boundary bracketing & 0.000 [0.000, 0.000] & 0.906 [0.781, 1.000] & 0.000 [0.000, 0.000] & \textit{n.m.} \\
Budgeted Evidence & 0.037 [0.003, 0.090] & 0.938 [0.844, 1.000] & 0.033 [0.000, 0.100] & 0.481 [0.291, 0.650] \\
GP boundary & 0.000 [0.000, 0.000] & 0.906 [0.781, 1.000] & 0.000 [0.000, 0.000] & \textit{n.m.} \\
Cross-label midpoint refinement & 0.000 [0.000, 0.000] & 0.906 [0.781, 1.000] & 0.000 [0.000, 0.000] & \textit{n.m.} \\
Sobol & 0.000 [0.000, 0.000] & 0.906 [0.781, 1.000] & 0.000 [0.000, 0.000] & \textit{n.m.} \\
Uniform & 0.000 [0.000, 0.000] & 0.969 [0.906, 1.000] & 0.000 [0.000, 0.000] & \textit{n.m.} \\
Corroboration-aware transition atlas & 0.130 [0.073, 0.193] & 0.938 [0.844, 1.000] & 0.000 [0.000, 0.000] & 0.518 [0.452, 0.574] \\
\midrule
\multicolumn{5}{@{}l}{\textbf{Corroboration reserve: 5.0\%}} \\
Access-aware atlas & 0.163 [0.125, 0.201] & 0.938 [0.844, 1.000] & 0.300 [0.133, 0.467] & 0.596 [0.547, 0.650] \\
Atlas gain & 0.078 [0.030, 0.138] & 0.938 [0.844, 1.000] & 0.017 [0.000, 0.050] & 0.460 [0.339, 0.554] \\
Boundary bracketing & 0.008 [0.000, 0.025] & 0.938 [0.844, 1.000] & 0.000 [0.000, 0.000] & 0.524 [0.524, 0.524] \\
Budgeted Evidence & 0.067 [0.029, 0.109] & 0.938 [0.844, 1.000] & 0.067 [0.000, 0.167] & 0.525 [0.483, 0.578] \\
GP boundary & 0.006 [0.000, 0.018] & 0.938 [0.844, 1.000] & 0.033 [0.000, 0.100] & 0.520 [0.520, 0.520] \\
Cross-label midpoint refinement & 0.012 [0.000, 0.027] & 1.000 [1.000, 1.000] & 0.062 [0.000, 0.156] & 0.740 [0.605, 0.817] \\
Sobol & 0.000 [0.000, 0.000] & 1.000 [1.000, 1.000] & 0.000 [0.000, 0.000] & \textit{n.m.} \\
Uniform & 0.003 [0.000, 0.009] & 1.000 [1.000, 1.000] & 0.000 [0.000, 0.000] & 0.760 [0.760, 0.760] \\
Corroboration-aware transition atlas & 0.163 [0.126, 0.200] & 0.938 [0.844, 1.000] & 0.300 [0.133, 0.467] & 0.596 [0.548, 0.649] \\
\midrule
\multicolumn{5}{@{}l}{\textbf{Corroboration reserve: 10.0\%}} \\
Access-aware atlas & 0.070 [0.037, 0.109] & 0.969 [0.906, 1.000] & 0.124 [0.032, 0.242] & 0.622 [0.516, 0.717] \\
Atlas gain & 0.237 [0.167, 0.310] & 0.969 [0.906, 1.000] & 0.140 [0.043, 0.258] & 0.431 [0.352, 0.504] \\
Boundary bracketing & 0.070 [0.036, 0.109] & 0.969 [0.906, 1.000] & 0.124 [0.032, 0.242] & 0.622 [0.516, 0.720] \\
Budgeted Evidence & 0.236 [0.166, 0.308] & 0.969 [0.906, 1.000] & 0.081 [0.000, 0.177] & 0.429 [0.361, 0.491] \\
GP boundary & 0.009 [0.000, 0.024] & 0.969 [0.906, 1.000] & 0.032 [0.000, 0.097] & 0.640 [0.520, 0.760] \\
Cross-label midpoint refinement & 0.071 [0.037, 0.111] & 1.000 [1.000, 1.000] & 0.224 [0.094, 0.370] & 0.616 [0.487, 0.739] \\
Sobol & 0.000 [0.000, 0.000] & 1.000 [1.000, 1.000] & 0.000 [0.000, 0.000] & \textit{n.m.} \\
Uniform & 0.003 [0.000, 0.009] & 1.000 [1.000, 1.000] & 0.000 [0.000, 0.000] & 0.760 [0.760, 0.760] \\
Corroboration-aware transition atlas & 0.188 [0.140, 0.238] & 0.969 [0.906, 1.000] & 0.387 [0.226, 0.548] & 0.563 [0.467, 0.656] \\
\bottomrule
\end{tabularx}}
\end{table}

\FloatBarrier
\clearpage
\setlength{\bibsep}{3pt plus 1pt}
\bibliographystyle{unsrtnat-hyphen}
\bibliography{references}

\end{document}